\documentclass[12pt]{article}
\usepackage[doublespacing,numericcite]{mystyle}
\usepackage{wrapfig}
\usepackage{etoc}
\usepackage{bibunits}

\newcommand{\Zsp}{\mathcal{Z}}
\newcommand{\Vsp}{\mathcal{V}}
\newcommand{\shd}{\varphi}

\title{{
Shapley Density: A Population Approach to Data Valuation}}
\newcommand{\authorfootref}[2]{\textsuperscript{\hyperlink{#1}{\textcolor{black}{#2}}}}
\newcommand{\authoraffil}[3]{\textsuperscript{\hypertarget{#1}{#2}}#3}
\addauthor{%
  {\large
  Ziqi Liu\authorfootref{fn:cmu}{1},
  Kiljae Lee\authorfootref{fn:osu}{2},
  Yuan Zhang\authorfootref{fn:osu}{2},
  Weijing Tang\authorfootref{fn:cmu}{1} \authorfootref{fn:corresponding}{*}%
  }
}{
  \normalsize
  \authoraffil{fn:cmu}{1}{Department of Statistics \& Data Science, Carnegie Mellon University.}\\
  \authoraffil{fn:osu}{2}{Department of Statistics, The Ohio State University.}%
}
\date{}

\begin{document}

\maketitle
\begingroup
\renewcommand{\thefootnote}{*}
\makeatletter\let\@footnotetext\H@@footnotetext\makeatother
\footnotetext{\hypertarget{fn:corresponding}{Corresponding author email: \texttt{weijingt@andrew.cmu.edu}.}}
\endgroup
\etocdepthtag.toc{mtmain}

\begingroup
\spacingset{1.25}
\begin{abstract}

Data Shapley values quantify the contributions of training data to a learned model, but their exact computation requires exponentially many utility evaluations, and their dependence on the specific realizations of the data complicates  interpretation and statistical inference. We develop a population perspective on Data Shapley, where we view training data as random draws from an underlying population and study the population limit of Data Shapley values.
For a broad class of learning procedures, including penalized risk minimization and gradient flow, we establish that properly rescaled Shapley values converge at rate \(n^{-1/2}\) to a non-degenerate population quantity, which we call the \textit{Shapley density}. We further connect the Shapley density to the Aumann--Shapley value for nonatomic games, providing an axiomatic foundation for population data valuation, and derive an explicit integral representation along a path of scaled population measures.
This representation motivates the \textit{SHApley density Plug-in Estimator} (SHAPE), which reduces costly repeated model retraining on data subsets. We establish the consistency and asymptotic normality of SHAPE and develop a consistent variance estimator for statistical inference on individual and group data contributions. Simulations and an application to valuing composers in a music transformer demonstrate the effectiveness of the proposed approach.
\ifanon\else Code is available at \mbox{\url{https://github.com/zqliu01/shapley-density}}.\fi  


\end{abstract}
\endgroup

\newpage

\setlength{\abovedisplayskip}{2.5pt}
\setlength{\belowdisplayskip}{2.5pt}

\section{Introduction}
\label{sec:intro}

Advances in modern artificial intelligence (AI) have been largely driven by data, and the performance and reliability of AI systems depend critically on the quantity and quality of their training data.
The central role of training data in AI also raises questions about their economic value, particularly as data markets expand \citep{pei2022survey} and there is growing interest in compensating individuals for their data contributions \citep{arrieta2018data}.
These developments motivate \textit{data valuation}, which aims to quantify the contribution of individual training examples or groups of examples to the performance of a learned model \citep{ghorbani2019data,jia2019towards,sim2022survey}.
However, assigning value to individual data contributions is challenging, because the value of training data to a learning task depends on the other data with which they are combined~\citep{agarwal2019marketplace}.

The Shapley value \citep{shapley1953value}, originating from cooperative game theory, provides a principled framework for accounting for such interactions.
It allocates the total payoff of a cooperative game among its players by averaging each player's marginal contribution across all possible coalitions, and is the unique allocation satisfying the axioms of efficiency, symmetry, linearity, and null player.
\textit{Data Shapley} \citep{ghorbani2019data,jia2019towards} applies this idea to training data, with the data points as players and model performance as the payoff.
Specifically, given $n$ data points $z_1,\ldots,z_n$, let $U_n(S)$ denote the performance of a model trained on the points indexed by $S\subseteq[n]$. The Data Shapley value of $z_i$ is
\begin{equation}
  \phi_i^{U_n}
  :=\frac1n\sum_{S\subseteq[n]\setminus\{i\}}\binom{n-1}{|S|}^{-1}\bigl\{U_n(S\cup\{i\})-U_n(S)\bigr\},
  \label{eq:data-shapley-intro}
\end{equation}
which averages the marginal contribution of $z_i$ over coalitions of different sizes and compositions.
Shapley-based data valuation methods have been applied to quantify data contributions in medical imaging \citep{tang2021medical}, guide data curation and acquisition \citep{ghorbani2019data,kwon2022beta}, and inform royalty allocation among copyright owners in generative AI \citep{wang2024economic}.

Despite its principled foundation and broad applicability, Data Shapley raises several important computational and statistical challenges:
\begin{enumerate}
  \item \emph{Computational burden.} Exact evaluation of \eqref{eq:data-shapley-intro} involves exponentially many coalitions, with each utility evaluation typically requiring model retraining on a different subset of the data. Thus, exact computation becomes infeasible even for moderately large $n$. Despite extensive efforts to develop approximation algorithms that reduce this cost to polynomially many utility evaluations \citep{castro2009polynomial,lundberg2017unified, ghorbani2019data,jia2019towards,li2024one, kolpaczki2024approximating,witter2025regression,liu2026first}, the computational burden remains substantial for large datasets and complex models. As we show below, the computational cost of approximating Data Shapley becomes particularly demanding when accounting for the statistical precision attainable with a growing sample size.
  \item \emph{Dependence on the sample.}
  In classical cooperative game theory, the players are fixed, whereas in data valuation, the players are data points. From a statistical perspective, training data are often viewed as random draws from an underlying population. Consequently, the Data Shapley value of a given point depends on the other observations in the sample and can fluctuate across realizations of the dataset, even when the underlying population distribution and learning utility remain unchanged. This raises the question of how finite-sample valuations relate to population-level contributions.
  To this end, \citet{ghorbani2020distributional} introduce the \textit{distributional Shapley value}, defined as the expected Data Shapley of a point over random datasets of a prescribed size drawn from the population.
  However, the resulting value still depends on the chosen reference sample size. This leaves open the more fundamental question of whether Data Shapley itself has a meaningful population limit, determined by the underlying population distribution and learning~utility.
  \item \emph{Uncertainty quantification.} Moreover, the Data Shapley values do not quantify the sampling uncertainty needed for statistical inference, such as testing whether a data point contributes positively or whether two data sources contribute equally. Recent work has begun to address this issue. \citet{wu2024uncertainty} establish asymptotic normality and construct confidence intervals, but their inference target depends on the sample size $n$ and vanishes as $n$ grows. In a different setting, \citet{jia2026uncertain} study the expectation and variance of Shapley allocations when data providers contribute random samples. Statistical inference for Shapley values has also been studied when the players are features \citep{williamson2020efficient,morzywolek2025inference,whitehouse2026shap}, where the players are fixed and the data are used to estimate their utilities. In Data Shapley, however, the observations themselves are the players, which requires a different treatment for inference on population data contributions.
\end{enumerate}

In this paper, we develop a population perspective on Data Shapley that addresses these three challenges. For a broad class of statistical learning problems, including penalized risk minimization and gradient flow \citep{santambrogio2017euclidean}, we establish that the rescaled Data Shapley value $n\phi_i^{U_n}$ converges at rate $n^{-1/2}$ to a population-level quantity evaluated at $z_i$, which we call the \emph{Shapley density} (see \Cref{def:shapley-density}).
Unlike finite-sample and distributional Shapley values, the Shapley density is determined by the underlying population distribution and learning utility, rather than on a particular realization of the dataset or a prescribed reference sample size.
It thus provides a natural population estimand for data valuation.
The Shapley density also naturally extends to group-level valuation through integration over subsets of the data space, yielding what we call the \emph{Shapley measure} (see \Cref{def:coalition-value}).
We  establish its connections to the faithful group Shapley value \citep{lee2025faithful} and show that the Shapley density is the Radon--Nikodym derivative of the Aumann--Shapley value for nonatomic games \citep{aumann1974values}, which provides an axiomatic foundation for population-level data valuation.

A natural consistent estimator for the Shapley density is the rescaled finite-sample Shapley values.
However, our population-limit result reveals an important statistical--computational tradeoff.
For the Monte Carlo approximation error of rescaled Data Shapley to be negligible relative to the statistical error of order $n^{-1/2}$, each unscaled Data Shapley value needs to  be approximated with error $o_p(n^{-3/2})$.
Under existing Monte Carlo approximation guarantees~\citep{wang2023note,li2024faster,li2024one}, a computational budget of  $O(n^3)$ utility evaluations, up to logarithmic factors, can attain this precision across all data points (see \Cref{rem:monte-carlo} for details).
Since each utility evaluation typically requires model retraining on a subset of the data, attaining the statistical precision afforded by a larger sample can be computationally demanding.

The population formulation, however, offers an alternative approach to estimation.
Specifically, we show that the Shapley density admits a one-dimensional integral representation, whose integrand quantifies the local effect of upweighting a data point along the path of scaled population measures, from the zero measure to the full population.
This representation connects game-theoretic valuation with influence-based data attribution
\citep{koh2017understanding,hara2019data,pruthi2020estimating,bae2024training}.
Whereas the influence-based attribution measures the local effect of a data point at the full population \citep{cook1982residuals,koh2017understanding}, the Shapley density integrates such effects over different population scales, accounting for how marginal contributions vary with  coalition size.
Importantly, this integral representation allows us to estimate the Shapley density directly, without approximating the combinatorial expression of finite-sample Data Shapley.

Based on this representation, we propose SHAPE, \emph{SHApley density Plug-in Estimator}, which directly estimates the Shapley density by replacing the population distribution with its empirical counterpart.
SHAPE involves evaluating a one-dimensional integral that can be approximated by numerical quadrature.
We develop computationally efficient algorithms for penalized risk minimization and gradient flow by exploiting their respective structures to share computations across evaluation points.
For penalized risk minimization, this reduces the computation to one model fit and one linear solve per quadrature node.
For gradient flow, we further exploit the time-rescaling property to share computations across quadrature nodes, requiring only a single training trajectory and a shared backward recursion.
We note that SHAPE is defined at every point in the data space, including points outside the observed sample, and naturally extends to group-level valuation.

Moreover, we establish that SHAPE is $\sqrt n$-consistent, asymptotically normal, and efficient.
We also develop consistent variance estimators for statistical inference on individual Shapley densities and group-level Shapley measures.
Importantly, we show that  the numerical approximations of SHAPE retain these statistical properties with modest computational budgets.
Specifically, to make the numerical error asymptotically negligible relative to the statistical error, it suffices to use a sublinear number of model fits for penalized risk minimization under finite-differentiability conditions, or $O(\log n)$ fits under stronger analyticity conditions.
For gradient flow, a sufficiently fine discretization with step size $o(n^{-1/2})$ of a single training run suffices.
Thus, by directly estimating the population quantity, SHAPE achieves the statistical precision of rescaled Data Shapley with substantially fewer model fits than those prescribed by existing Monte Carlo guarantees, while also enabling statistical inference on population data contributions.

\paragraph{Organization.}
\Cref{sec:population} introduces the Shapley density and establishes its connection to finite-sample Data Shapley. \Cref{sec:estimation} develops SHAPE and its computational algorithms. \Cref{sec:guarantees} establishes the statistical properties of SHAPE and analyzes numerical approximation errors. \Cref{sec:simulations} presents the simulation results, and \Cref{sec:application} applies SHAPE to value composers in a music transformer. All proofs are deferred to the appendix.

\section{Shapley Density for Data Valuation}
\label{sec:population}

This section establishes a population limit for Data Shapley as the sample size $n$ goes to infinity. For a dataset of size $n$, Data Shapley is defined through an $n$-player game with player set $[n]$ and utility function $U_n:2^{[n]}\to\mathbb R$. Since the player set and the corresponding game change with $n$, we first introduce a population-level counterpart of the utility.
Specifically, we consider cooperative games defined on a probability space $(\Zsp,\mathcal B,\mathbb P)$, where $\Zsp$ is the space of possible observations, $\mathcal B$ is a $\sigma$-algebra of measurable subsets of $\Zsp$, and $\mathbb P$ is the underlying data distribution.
In this formulation, coalitions are measurable sets $\mathcal S\in\mathcal B$, and $U(\mathcal S)$ represents the performance of a model learned on the restriction of $\mathbb P$ to $\mathcal S$.

To connect this population formulation to finite-sample games, we focus on \emph{vector measure games}, a class of cooperative games of which the structure allows us to construct corresponding finite-sample games by replacing the data distribution with its empirical distribution.
As we show below, this class covers common learning procedures, including penalized risk minimization and gradient flow.
We then introduce the \emph{Shapley density} and establish it as the population limit of rescaled Data Shapley, with explicit expressions for both learning procedures. Throughout, we use $S\subseteq[n]$ for subsets of sample indices and $\mathcal S\in\mathcal B$ for measurable coalitions in the population.

\subsection{Vector Measure Games on Measurable Spaces} \label{subsec:vector-measure-games}
A vector measure game is associated with an intermediate Banach space $\Vsp$, which we call the \emph{embedding space}, such that the utility of each measurable coalition depends on itself only through its \emph{embedding}~in~$\Vsp$.

\begin{definition}[Vector measure game]
  \label{def:vector-measure-game}
  Let $\Vsp$ be a real Banach space, and let $g\colon\Zsp\to\Vsp$ be strongly measurable with $\int_{\Zsp}\|g(z)\|\,d\mathbb P(z)<\infty$. Define the map $\boldsymbol\mu\colon\mathcal B\to\Vsp$ with $\boldsymbol\mu(\mathcal S)=\int_{\mathcal S}g(z)\,d\mathbb P(z)$ for $\mathcal S\in\mathcal B$ as the \emph{vector measure} generated by $g$.\footnote{The integral is a Bochner integral, the extension of the Lebesgue integral to the Banach space $\Vsp$. Strong measurability of $g$ and integrability of $\|g\|$ ensure that it exists \citep[Chapter~II]{diestel1977vector}.}
  A game $U$ is a \emph{vector measure game} if, there exists a function $\rho\colon\mathcal O\to\mathbb R$ on an open set $\mathcal O\subseteq\Vsp$ that contains the closure of the range of $\boldsymbol\mu$, such that $U(\mathcal S)=\rho(\boldsymbol\mu(\mathcal S))$ for every $\mathcal S\in\mathcal B$.
\end{definition}

A vector measure game is thus the composition of two maps.
The first map, $\boldsymbol\mu \colon\mathcal B\to\Vsp$, embeds each coalition $\mathcal S$ to $\boldsymbol\mu(\mathcal S)$ in the embedding space $\Vsp$, and it is additive in the sense that $\boldsymbol\mu(\mathcal S\cup\mathcal T)=\boldsymbol\mu(\mathcal S)+\boldsymbol\mu(\mathcal T)$ for disjoint coalitions $\mathcal S$ and $\mathcal T$.
The second map, $\rho\colon\mathcal O\to\mathbb R$, determines the utility from the coalition embedding $\boldsymbol\mu(\mathcal S)$ to the model performance and allows the nonlinear dependence of utility on the data.

This structure arises naturally in learning procedures.
Suppose a learning procedure fits a model $\theta_{\mathcal S}\in\mathbb R^d$ using data supported on coalition $\mathcal S$, and the utility evaluates the fitted model through an evaluation function $\mathcal E \colon \mathbb R^d\to\mathbb R$ such that $U(\mathcal S)=\mathcal E(\theta_{\mathcal S})$.
To illustrate, we consider two learning procedures, including penalized risk minimization and gradient flow, and show that both can be represented as vector measure games. In both, the vector measure $\boldsymbol\mu$ is generated by the gradient of the loss function, and the map $\rho$ encodes the fitting procedure and evaluation.
The vector measure representations below generally involve infinite-dimensional Banach spaces of functions as the embedding space. Their rigorous formulation requires regularity conditions on the loss function and the embedding space equipped with a appropriate choice of norm.
We defer these technical details to \Cref{app:examples}.

\begin{example}[Penalized risk minimization (PRM)]\label{exp:erm-game}
  Let $\ell(z,\theta)$ be a loss function that is convex and differentiable in  $\theta\in\mathbb R^d$. Given a penalty coefficient $\lambda>0$ and a baseline $\theta_0\in\mathbb R^d$,  risk minimization with a ridge penalty on a coalition $\mathcal S$ gives
  \begin{equation}
    \theta_{\mathcal S}
    :=\argmin_{\theta\in\mathbb R^d}\Bigl\{\int_{\mathcal S}\ell(z,\theta)\,d\mathbb P(z)+\frac{\lambda}{2}\|\theta-\theta_0\|_2^2\Bigr\}.
    \label{eq:erm-fit}
  \end{equation}
  By strong convexity, $\theta_{\mathcal S}$ is uniquely characterized by the first-order condition
  \begin{equation}
    \int_{\mathcal S}\nabla_\theta\ell(z,\theta)\,d\mathbb P(z)+\lambda(\theta-\theta_0)=0.
    \label{eq:erm-first-order}
  \end{equation}
  Although $\theta_{\mathcal S}$ generally has no closed form, \eqref{eq:erm-first-order} shows that it depends on the coalition $\mathcal S$ only through the integral of the gradient function over it, i.e.,  $\int_{\mathcal S}\nabla_\theta\ell(z,\cdot)\,d\mathbb P(z)$.

  To construct the corresponding vector measure game, let $\Theta\subset\mathbb R^d$ be a closed ball containing every fit $\theta_{\mathcal S}$ in its interior, and let $\Vsp$ be a Banach space of functions from $\Theta$ to $\mathbb R^d$.
  The two maps of the game are
  \begin{equation}
    \boldsymbol\mu(\mathcal S):=\int_{\mathcal S}\nabla_\theta\ell(z,\cdot)\,d\mathbb P(z),\ \text{for}\ \mathcal S\in\mathcal B,
    \qquad
    \rho(\nu):=\mathcal E\bigl(\mathcal A^{\mathrm{PRM}}_\lambda(\nu)\bigr),\ \text{for}\ \nu\in\Vsp,
    \label{eq:erm-maps}
  \end{equation}
  where the fitting procedure $\mathcal A^{\mathrm{PRM}}_\lambda(\nu) \in \Theta$ is the solution to
\(
  \nu(\theta)+\lambda(\theta-\theta_0)=0
\) for $\nu\in\Vsp$.
  Here, the vector measure $\boldsymbol\mu$ is generated by $g(z):=\nabla_\theta\ell(z,\cdot)$, the embedding $\boldsymbol\mu(\mathcal S)$ is a function of $\theta$,
  and the map $\rho = \mathcal E\circ\mathcal A^{\mathrm{PRM}}_\lambda$ solves the first-order condition determined by the embedding and evaluates its performance.
  By \eqref{eq:erm-first-order},
$\theta_{\mathcal S}=\mathcal A^{\mathrm{PRM}}_\lambda(\boldsymbol\mu(\mathcal S))$,
and we have $U(\mathcal S)=\mathcal E(\theta_{\mathcal S})=\rho(\boldsymbol\mu(\mathcal S))$.
\end{example}

\Cref{exp:erm-game} defines the utility through the minimizer of a convex objective. In modern AI, however, models are often trained on nonconvex losses for a finite training horizon, which makes their performance dependent on the optimization trajectory rather than the minimizer.
Gradient flow \citep{santambrogio2017euclidean}, the continuous-time analogue of gradient descent, models the optimization dynamics, and it can also be represented as a vector measure game.

\begin{example}[Gradient flow]\label{exp:gradient-flow-game}
  Let $\ell(z,\theta)$ be differentiable in $\theta$ but not necessarily convex, and let $T>0$ denote the training horizon. Starting from $\theta_0$, gradient flow on a coalition $\mathcal S$ follows the trajectory $\theta_{\mathcal S}(\tau)$ defined by the ordinary differential equation:
  \begin{equation}
    \frac{d\theta_{\mathcal S}(\tau)}{d\tau}
    =-\int_{\mathcal S}\nabla_\theta\ell\bigl(z,\theta_{\mathcal S}(\tau)\bigr)\,d\mathbb P(z),
    \qquad \theta_{\mathcal S}(0)=\theta_0,
    \qquad 0\leq \tau\leq T,
    \label{eq:coalition-gradient-flow}
  \end{equation}
with utility $U(\mathcal S)=\mathcal E(\theta_{\mathcal S}(T))$.
As in penalized risk minimization, the optimization trajectory $\theta_{\mathcal S}(\tau)$ in \eqref{eq:coalition-gradient-flow} depends on the coalition $\mathcal S$ only through the integral of the gradient function over it.
Thus, gradient flow has the same vector measure representation as in \eqref{eq:erm-maps}, but with a different fitting procedure $\mathcal A^{\mathrm{GF}}_T$.
Specifically, for $\nu\in\Vsp$, $\mathcal A^{\mathrm{GF}}_T(\nu)$ is the terminal point $\vartheta(T)$ of the trajectory satisfying $d\vartheta(\tau)/d\tau=-\nu(\vartheta(\tau))$ with $\vartheta(0)=\theta_0$.
The map $\rho$ is then $\rho=\mathcal E\circ\mathcal A^{\mathrm{GF}}_T$, and by construction,
$\theta_{\mathcal S}(T)=\mathcal A^{\mathrm{GF}}_T(\boldsymbol\mu(\mathcal S))$, so
$U(\mathcal S)=\mathcal E(\theta_{\mathcal S}(T))=\rho(\boldsymbol\mu(\mathcal S))$.
\end{example}

\subsection{Shapley Density: Population Limit of Data Shapley}
\label{subsec:shapley-density}

We next derive the population limit of Data Shapley within the framework of vector measure games. Let $U=\rho\;\circ\ \boldsymbol\mu$ be a vector measure game, and let $z_1,\ldots,z_n$ be independent draws from~$\mathbb P$.
The structure of vector measure games provides a natural finite-sample counterpart by replacing the population measure $\mathbb P$ with the empirical measure $\mathbb P_n:= \sum_{j=1}^n\delta_{z_j}/n$. Specifically, for each coalition $S\subseteq[n]$, define
\begin{equation}
  U_n(S):=\rho\bigl(\boldsymbol\mu_n(S)\bigr),
  \qquad
  \boldsymbol\mu_n(S):=\int_{\mathcal S}g(z)\,d\mathbb P_n(z) = \frac1n\sum_{j\in S}g(z_j).
  \label{eq:empirical-game}
\end{equation}
The Shapley value $\phi_i^{U_n}$ of data point $i$ in this finite-sample game is then defined~by~\eqref{eq:data-shapley-intro}.

To characterize the population limit of $\phi_i^{U_n}$, we use an equivalent integral representation of the Shapley value~\citep{owen1972multilinear}.
This representation expresses the Shapley value as the expected marginal contribution of a player to random coalitions:
\begin{equation}
  \phi_i^{U_n}
  =\int_0^1\mathbb E_{S_t}\bigl[U_n(S_t\cup\{i\})-U_n(S_t)\bigr]\,dt,
  \label{eq:owen}
\end{equation}
where $S_t\subseteq[n]\setminus\{i\}$ is a random coalition formed by including each point $j\ne i$ independently with probability $t$.
Two observations of \eqref{eq:owen} suggest the form of the limit of finite-sample Shapley.
First, adding the  $i$-th data point to a coalition $S_t$ increases its embedding by $g(z_i)/n$. A first-order expansion of $\rho$ therefore gives
\[
  U_n(S_t\cup\{i\})-U_n(S_t)
  \approx D\rho\bigl(\boldsymbol\mu_n(S_t)\bigr)[g(z_i)/n],
\]
where $D\rho(\nu)[\Delta \nu]$ denotes the Fr\'echet derivative of $\rho$ at $\nu$ in the direction $\Delta \nu$.\footnote{The map $\rho$ is Fr\'echet differentiable at $\nu$ if there exists a bounded linear map $D\rho(\nu)\colon\Vsp\to\mathbb R$ such that $\rho(\nu+\Delta\nu)-\rho(\nu)-D\rho(\nu)[\Delta\nu]=o(\|\Delta\nu\|)$ as $\|\Delta\nu\|\to0$, where $\|\cdot\|$ is the norm of $\Vsp$.}
Second, since each of the other data points is included independently with probability $t$, the points in $S_t$ are themselves about $tn$ independent draws from $\mathbb P$, thus $\boldsymbol\mu_n(S_t)$ is concentrated around $t\boldsymbol\mu(\Zsp)$ with high probability when $n$ is large.
Combining both observations into \eqref{eq:owen} suggests that
\(
  n\phi_i^{U_n}
  \approx\int_0^1D\rho\bigl(t\boldsymbol\mu(\Zsp)\bigr)[g(z_i)]\,dt .
\)
This motivates the following definition,
which we later establish as the population limit of rescaled finite-sample Shapley.

\begin{definition}[Shapley density]
  \label{def:shapley-density}
  Let $U=\rho\circ\boldsymbol\mu$ be a vector measure game, where $\rho$ is continuously Fr\'echet  differentiable on an open neighborhood of the segment $\{t\boldsymbol\mu(\Zsp):0\leq t\leq1\}$. The \emph{Shapley density} of $U$ at $z\in\Zsp$ is given by
  \begin{equation}
    \shd^U(z)
    =\int_0^1 D\rho\bigl(t\boldsymbol\mu(\Zsp)\bigr)[g(z)]\,dt.
    \label{eq:shapley-density-vmg}
  \end{equation}
\end{definition}

The Shapley density is a \textit{population-level quantity} determined by the underlying data distribution through the population embedding $\boldsymbol\mu(\Zsp)$ and  the learning procedure through the maps $\boldsymbol\mu$ and $\rho$.
Unlike finite-sample Data Shapley, the Shapley density is defined for any $z\in\Zsp$,
and does not depend on the particular realizations drawn from $\mathbb P$.

For the Shapley density to be well defined, we require $\rho$ to be continuously Fr\'echet differentiable on an open set containing the segment $\{t\boldsymbol\mu(\Zsp):0\leq t\leq1\}$. For the learning procedures in \Cref{exp:erm-game,exp:gradient-flow-game}, this requirement holds under the following regularity conditions.

\begin{assumption}[Regularity of the learning procedures]
  \label{ass:learning-regularity}
  The evaluation $\mathcal E$ is continuously differentiable. The loss $\ell(z,\theta)$ is measurable in $z$ and twice continuously differentiable in~$\theta$, with $\ell(\cdot,\theta_0)$ integrable. For every $R>0$, there is an integrable function $M_R$ such that $\max\{\|\nabla_\theta\ell(z,\theta)\|_2,\|\nabla_\theta^2\ell(z,\theta)\|_{\mathrm{op}}\}\leq M_R(z)$ whenever $\|\theta-\theta_0\|_2\leq R$. Moreover,
  \begin{enumerate}[label=(\roman*)]
    \item in \Cref{exp:erm-game}, $\ell(z,\theta)$ is convex in $\theta$;
    \item in \Cref{exp:gradient-flow-game}, $\ell(z,\theta)\geq b(z)$ for all $z$ and $\theta$, for some integrable function $b$.
  \end{enumerate}
\end{assumption}

Under \Cref{ass:learning-regularity}, the following propositions state that the Shapley density of each procedure is well defined and has an explicit expression in terms of the loss $\ell$, the evaluation~$\mathcal E$, and their derivatives.
Let $L_{\Zsp}(\theta)=\int_{\Zsp}\ell(z,\theta)\,d\mathbb P(z)$ denote the population risk.

\begin{proposition}[Shapley density of penalized risk minimization]
  \label{prop:erm-density}
  In \Cref{exp:erm-game}, suppose that \Cref{ass:learning-regularity}(i) holds. Then, the Shapley density is well defined and given by
  \begin{equation}
    \shd^U(z)
    =-\int_0^1\nabla\mathcal E(\theta_t)^\top
      \bigl(tH_t+\lambda I\bigr)^{-1}
      \nabla_\theta\ell(z,\theta_t)\,dt,
    \label{eq:erm-density}
  \end{equation}
  where $\theta_t=\argmin_{\theta}\bigl\{tL_{\Zsp}(\theta)+\frac\lambda2\|\theta-\theta_0\|_2^2\bigr\}$ is the penalized fit on the scaled population $t\mathbb P$ and $H_t=\nabla_{\theta}^2L_{\Zsp}(\theta_t)$ is the Hessian of the population risk at $\theta_t$.
\end{proposition}

\begin{proposition}[Shapley density of gradient flow]
  \label{prop:flow-density}
  In \Cref{exp:gradient-flow-game}, suppose that \Cref{ass:learning-regularity}(ii) holds. Let $\bar\theta(\tau)$, $0\leq\tau\leq T$, be the gradient flow \eqref{eq:coalition-gradient-flow} on the full population $\mathcal S=\Zsp$, and let $\bar H(\tau)=\nabla_{\theta}^2L_{\Zsp}(\bar\theta(\tau))$. For $z\in\Zsp$, define the sensitivity $J_z$ of this trajectory to the data point $z$ as the solution of
  \begin{equation}
    \frac{dJ_z(\tau)}{d\tau}
    =-\bar H(\tau)J_z(\tau)-\nabla_\theta\ell\bigl(z,\bar\theta(\tau)\bigr),
    \qquad J_z(0)=0.
    \label{eq:flow-sensitivity}
  \end{equation}
  Then, the Shapley density is well defined and given by
  \begin{equation}
    \shd^U(z)
    =\int_0^1\frac1t\,\nabla\mathcal E\bigl(\bar\theta(tT)\bigr)^\top J_z(tT)\,dt
    =\int_0^T\frac1\tau\,\nabla\mathcal E\bigl(\bar\theta(\tau)\bigr)^\top J_z(\tau)\,d\tau.
    \label{eq:flow-density}
  \end{equation}
\end{proposition}

We next establish the connection between the population-level Shapley density and finite-sample Shapley values.
For the PRM and gradient-flow games, the following theorem formalizes the approximation suggested by \eqref{eq:owen} under additional smoothness and moment conditions on the loss and evaluation functions.

\begin{theorem}[Population limit of Data Shapley]
  \label{thm:data-shapley-limit}
  Consider the game of \Cref{exp:erm-game} under \Cref{ass:learning-regularity}(i), or that of \Cref{exp:gradient-flow-game} under \Cref{ass:learning-regularity}(ii). Suppose that $\mathcal E$ is twice continuously differentiable and  $\ell$ is three times continuously differentiable in $\theta$, with $\int_{\Zsp}\sup_{\|\theta-\theta_0\|_2\leq R}\|\nabla_\theta^k\ell(z,\theta)\|^2\,d\mathbb P(z)<\infty$ for $k=1,2,3$ and every $R>0$. Then, as $n\to\infty$,
  \begin{enumerate}[label=(\roman*)]
    \item $n\phi_i^{U_n}=\shd^U(z_i)+O_p(n^{-1/2})$ for each $i\in[n]$;
    \item $\displaystyle\frac1n\sum_{i=1}^n\bigl(n\phi_i^{U_n}-\shd^U(z_i)\bigr)^2=O_p(n^{-1})$.
  \end{enumerate}
\end{theorem}
Theorem~\ref{thm:data-shapley-limit} establishes that the rescaled finite-sample Shapley value $n\phi_i^{U_n}$ converges at the rate $n^{-1/2}$ to the Shapley density at $z_i$ for each point, with an average squared error of order $n^{-1}$ across the sample.
The rescaling is necessary for non-degeneracy and accounts for the diminishing magnitude of individual contributions as the sample size increases.
Although finite-sample Shapley values depend on the entire observed dataset, their rescaled values are asymptotically determined by $\shd^U(z_i)$, a population quantity that depends only on the point $z_i$, the underlying data distribution, and the fitting and evaluation procedures.
This provides a population interpretation of Data Shapley and motivates the Shapley density as a natural \textit{population-level estimand} for data valuation.

Theorem~\ref{thm:data-shapley-limit} follows from a convergence theorem for general vector measure games, established in Appendix~\ref{app:data-shapley}, by verifying its conditions for PRM and gradient flow.
The general theorem also provides a framework for establishing analogous guarantees for other learning procedures that admit a vector measure representation.

\begin{remark}[Connection to influence functions] \label{rem:influence}
  The Shapley density also has a natural interpretation in terms of influence functions, which measure how a fitted model responds to an infinitesimal perturbation in the weight of a single observation \citep{cook1982residuals,cook1986assessment}. Writing the integrand of \eqref{eq:shapley-density-vmg} as a directional derivative gives
  \begin{equation}
    D\rho\bigl(t\boldsymbol\mu(\Zsp)\bigr)[g(z)]
    =\frac{d}{d\varepsilon}\rho\bigl(t\boldsymbol\mu(\Zsp)+\varepsilon g(z)\bigr)\Big|_{\varepsilon=0}.
    \label{eq:influence-t}
  \end{equation}
  Because the embedding is linear in the underlying measure, $t\boldsymbol\mu(\Zsp)+\varepsilon g(z)$ is the embedding of the scaled population $t\mathbb P$ augmented by a mass $\varepsilon$ at $z$. The right-hand side of \eqref{eq:influence-t} is thus the case-weight influence of $z$ on the utility at $t\mathbb P$. Denoting it by $\mathrm{IF}_t(z)$, we obtain $\shd^U(z)=\int_0^1\mathrm{IF}_t(z)\,dt$, so that the Shapley density averages the influence of $z$ over the path of scaled populations $\{t \mathbb P: t\in[0,1]\}$. We note that the influence functions have been used in machine learning for data attribution, but they are evaluated only at the population on which the model is trained \citep{koh2017understanding}, which corresponds to $t=1$. The resulting influence $\mathrm{IF}_1(z)$ measures the effect of $z$ as if it were the last point to join, whereas the Shapley density also accounts for smaller populations.
\end{remark}

\begin{remark}[Extension to semivalues]
  \label{rem:semivalues}
  The population limit extends naturally to finite-sample semivalues, which generalize the Shapley value by relaxing the efficiency axiom \citep{dubey1981value}. Given a probability measure $\xi$ on
  $[0,1]$, by \citet[Theorem 1]{dubey1981value}, the corresponding semivalue for data point $i$ is given by
  \[
    \phi_i^{U_n,\xi}=\int_0^1\mathbb E_{S_t}\bigl[U_n(S_t\cup\{i\})-U_n(S_t)\bigr]\,d\xi(t).
  \]
  This representation recovers finite-sample Shapley when $\xi$ is uniform as in \eqref{eq:owen},
  Data Banzhaf~\citep{wang2023banzhaf} when $\xi$ is the point mass at $1/2$, and Beta Shapley \citep{kwon2022beta} when $\xi$ is a Beta distribution.
  The corresponding population counterpart is given by:
  \begin{equation}
    \shd^{U,\xi}(z)=\int_0^1 D\rho\bigl(t\boldsymbol\mu(\Zsp)\bigr)[g(z)]\,d\xi(t).
    \label{eq:semivalue-density}
  \end{equation}
  In \Cref{app:data-shapley}, we show that the conclusion of \Cref{thm:data-shapley-limit} extends to every $\xi$, with $n\phi_i^{U_n,\xi}=\shd^{U,\xi}(z_i)+O_p(n^{-1/2})$.
\end{remark}

\begin{remark}[Estimation through finite-sample Shapley value]
  \label{rem:monte-carlo}
  \Cref{thm:data-shapley-limit} suggests that the rescaled value $n\phi_i^{U_n}$ is a consistent estimator of $\shd^U(z_i)$, but their exact computation requires evaluating the utility on all $2^n$ subsets.
  In practice, the Shapley value vector $\boldsymbol\phi^{U_n}=(\phi_1^{U_n},\ldots,\phi_n^{U_n})^\top$ is often approximated by Monte Carlo (MC) methods that evaluate the utility only on randomly sampled subsets~\citep{castro2009polynomial,jia2019towards,li2024faster,musco2025provably,chen2025unified}.
  Let $\boldsymbol \shd^U=\bigl(\shd^U(z_1),\ldots,\shd^U(z_n)\bigr)^\top$ denote the population Shapley densities evaluated at the observed data points.
  For any MC approximation $\widehat{\boldsymbol\phi}=(\hat\phi_1,\ldots,\hat\phi_n)^\top$ of finite-sample Shapley values, the triangle inequality~gives
  \begin{equation}
  \frac{1}{\sqrt n}\|n\widehat{\boldsymbol\phi}-\boldsymbol \shd^U\|_2
  \leq \sqrt n\,\|\widehat{\boldsymbol\phi}-\boldsymbol\phi^{U_n}\|_2
  +\frac{1}{\sqrt n}\|n\boldsymbol\phi^{U_n}-\boldsymbol \shd^U\|_2,
  \label{eq:density-scale}
\end{equation}
  where the second term is $O_p(n^{-1/2})$ by \Cref{thm:data-shapley-limit}(ii). Thus, preserving this statistical convergence rate requires the MC approximation error to satisfy $\|\widehat{\boldsymbol\phi}-\boldsymbol\phi^{U_n}\|_2=O_p(n^{-1})$. Existing theoretical guarantees~\citep{jia2019towards,wang2023note,li2024faster,li2024one} achieve an approximation error of $\varepsilon$ using on the order of $n\varepsilon^{-2}$ utility evaluations, up to logarithmic factors. Attaining the required precision of order $n^{-1}$ therefore costs on the order of $n^3$ evaluations, each typically involving model retraining on a subset of the sample.
  This reveals a statistical--computational tradeoff in estimating the Shapley density through rescaled finite-sample Shapley values: larger samples reduce the statistical error but make matching this accuracy through MC approximation increasingly expensive.
  In \Cref{sec:estimation}, we instead develop a more scalable approach that estimates the Shapley density directly.
\end{remark}

\subsection{Shapley Measure and Its Axiomatic Foundation}
\label{subsec:coalition-value}
While the Shapley density characterizes data value at the individual level, in many applications data are contributed in groups, for example, by different data providers, and the value attributed to each group is of interest.
The Shapley density naturally induces a measure that characterizes data value at the coalition level.

\begin{definition}[Shapley measure]
  \label{def:coalition-value}
  Let $U=\rho\circ\boldsymbol\mu$ be a vector measure game that satisfies the condition of \Cref{def:shapley-density}. The \emph{Shapley measure}  of a coalition $\mathcal S\in\mathcal B$ is defined as
  \begin{equation}
    \Phi^U(\mathcal S)=\int_{\mathcal S}\shd^U(z)\,d\mathbb P(z).
    \label{eq:value-density}
  \end{equation}
\end{definition}
The Shapley density is thus the value per unit of data mass at $z$, and the value attributed to a coalition is its integral over that coalition.

Analogous to the connection between finite-sample Shapley values and the Shapley density in \Cref{thm:data-shapley-limit}, the Shapley measure arises as the population limit of group valuation in finite-player games. Specifically, for a finite-player game $U_n$, the Shapley value induces an additive set function that assigns each coalition $S\subseteq[n]$ the value $\sum_{i\in S}\phi_i^{U_n}$.
\citet{lee2025faithful} refer to this set function as the \emph{faithful group Shapley value} (FGSV) and characterize it by the Shapley axioms together with faithfulness, which requires that the value of a group be invariant to how the remaining players are grouped.
It follows from \Cref{thm:data-shapley-limit} that,
\begin{equation}
  \sum_{i:z_i\in\mathcal S}\phi_i^{U_n}=\Phi^U(\mathcal S)+O_p(n^{-1/2}),\qquad \text{ for  each fixed }\mathcal S\in\mathcal B.
  \label{eq:fgsv-limit}
\end{equation}
Unlike individual Shapley values, we do not need rescaling for coalitions with $\mathbb P(\mathcal S)>0$, as it contains a nonvanishing fraction of the sample.
Thus, the Shapley density and Shapley measure are the population limits of rescaled finite-sample Shapley and FGSV, respectively.

The Shapley measure also has an axiomatic interpretation through the Aumann--Shapley value for nonatomic games \citep{aumann1974values}.
A \emph{value} is a rule $\Psi$ that assigns each game $U$ on $(\Zsp,\mathcal B)$ a finitely additive signed measure $\Psi^U$ on $\mathcal B$, where $\Psi^U(\mathcal S)$ represents the share of the utility gain attributed to the coalition $\mathcal S$.
The continuum counterparts of the axioms for the finite-sample Shapley value are: (1)~\emph{Efficiency}: $\Psi^U(\Zsp)=U(\Zsp)-U(\varnothing)$, so that the total utility gain is distributed; (2)~\emph{Linearity}: $\Psi^{aU+b\tilde U}=a\Psi^{U}+b\Psi^{\tilde U}$ for all $a,b\in\mathbb R$ and games $U,\tilde U$; (3)~\emph{Symmetry}: $\Psi^{U\circ\tau}=\Psi^U\circ\tau$ for every automorphism $\tau$ of $(\Zsp,\mathcal B)$, so that relabeling data points relabels their values accordingly; and (4)~\emph{Positivity}: $\Psi^U$ is a nonnegative measure whenever $U$ is monotone, so that coalitions receive nonnegative values when adding data cannot decrease utility.
On a broad class of nonatomic games, these axioms uniquely characterize the \emph{Aumann--Shapley value}.
For vector measure games, \citet{aumann1974values} derive an explicit formula for it when the embedding space is finite-dimensional, and \citet{milchtaich1998vector} extends the formula to general Banach spaces.
This yields the following connection between the Aumann--Shapley value and the Shapley measure $\Phi^U$ in \eqref{eq:value-density}.
\begin{proposition}
  \label{prop:diagonal-formula}
  Let $U=\rho\circ\boldsymbol\mu$ be a vector measure game as in \Cref{def:shapley-density}, then
  \begin{enumerate}[label=(\roman*)]
    \item $\Phi^U$ is a finite signed measure on $(\Zsp,\mathcal B)$, and $\Phi^U(\Zsp)=U(\Zsp)-U(\varnothing)$;
    \item If $\mathbb P$ is nonatomic, then $\Phi^U$ is the Aumann--Shapley value of $U$.
  \end{enumerate}
\end{proposition}
\Cref{prop:diagonal-formula}(i) establishes the additivity and efficiency of the Shapley measure for general data distributions. Part (ii) implies that, when $\mathbb P$ is nonatomic, the Shapley density is the Radon--Nikodym derivative of the Aumann--Shapley value with respect to $\mathbb P$.

\section{Scalable Estimation for Shapley Density}
\label{sec:estimation}
\Cref{thm:data-shapley-limit} shows that rescaled finite-sample Shapley estimates the Shapley density at the observed sample points. However, computing $n\phi_i^{U_n}$ exactly requires training the model on all $2^n$ subsets of the samples. In this section, we propose a scalable estimator for the Shapley density with the same statistical precision.

Suppose we observe independent draws $z_1,\ldots,z_n$ from $\mathbb P$.
Note that the Shapley density in~\eqref{eq:shapley-density-vmg} depends on $\mathbb P$ only through the population embedding $\boldsymbol\mu(\Zsp)=\int_{\Zsp}g(z)\,d\mathbb P(z)$. This motivates replacing $\boldsymbol\mu(\Zsp)$ with its empirical counterpart $\hat{\boldsymbol\mu}_n(\Zsp)=\sum_{j=1}^ng(z_j)/n$.
We define the \emph{SHApley density Plug-in Estimator} (SHAPE) as :
\begin{equation}
    \hat\shd_n(z)
    =\int_0^1 D\rho\bigl(t\hat{\boldsymbol\mu}_n(\Zsp)\bigr)[g(z)]\,dt,
    \qquad z\in\Zsp,
    \label{eq:plug-in}
  \end{equation}
provided that $\rho$ is differentiable along the segment $\{t\hat{\boldsymbol\mu}_n(\Zsp):0\leq t\leq1\}$.
Unlike rescaled finite-sample Shapley values, which provide estimates only at the observed sample points, SHAPE can be evaluated at any $z\in\Zsp$, including points outside the sample.

SHAPE also provides estimates of the Shapley measure \eqref{eq:value-density} of measurable coalitions~$\mathcal S\in\mathcal B$. Replacing $\shd^U(\cdot)$ and $\mathbb P$ by $\hat\shd_n(\cdot)$ and empirical distribution $\mathbb P_n=\sum_{j=1}^n\delta_{z_j}/n$, respectively, gives the estimate
\begin{equation}
  \hat\Phi_n(\mathcal S)
  =\int_{\mathcal S}\hat\shd_n(z)\,d\mathbb P_n(z)
  =\frac1n\sum_{j:\,z_j\in\mathcal S}\hat\shd_n(z_j),
  \qquad \mathcal S\in\mathcal B.
  \label{eq:plug-in-coalition}
\end{equation}
The estimates of the Shapley measure are useful for valuing subpopulations\footnote{A subpopulation need not correspond to a region of $\Zsp$. For example, the support of data from different sources may overlap. If $\mathbb P=\sum_k\pi_k\mathbb P_k$ is a mixture of subpopulations with weights $\pi_k\in[0,1]$ and $\sum_k \pi_k=1$, recording the label as part of the observation, $\tilde z=(z,k)$, makes each subpopulation a coalition.
If the learning procedure does not depend on the label, the value of subpopulation $k$ is $\pi_k\int_{\Zsp}\shd^U\,d\mathbb P_k$, and its estimate is $n^{-1}\sum_{j:\,k_j=k}\hat\shd_n(z_j)$.},
such as compensating data sources \citep{wang2020federated,wang2024economic} or comparing groups defined by covariates~\citep{ghorbani2019data}.

Although SHAPE in \eqref{eq:plug-in} avoids the combinatorial evaluation of utility of data subsets required by finite-sample Shapley values, it still involves an integral over a continuum of scaled population embeddings.
This one-dimensional integral in general has no closed form but can be approximated numerically using quadrature \citep{davis1984methods,brass2011quadrature}. Specifically, given $m$ \emph{nodes} $t_1,\ldots,t_m\in[0,1]$ and corresponding weights $\omega_1,\ldots,\omega_m$, a quadrature rule approximates SHAPE by the weighted sum
\begin{equation}
  \tilde\shd_{mn}(z)
  =\sum_{k=1}^m\omega_k
  D\rho\bigl(t_k\hat{\boldsymbol\mu}_n(\Zsp)\bigr)[g(z)].
  \label{eq:shape-quadrature}
\end{equation}
This approximation applies to general vector measure games.
Its computational cost depends on how the integrand is evaluated at each quadrature node and each evaluation point $z$.
We next develop computationally efficient  algorithms for the two learning procedures considered in~\Cref{exp:erm-game,exp:gradient-flow-game}, where we use their respective structures to share computations across evaluation points and, in the case of gradient flow, further across quadrature nodes.

\paragraph{Penalized risk minimization.}
For PRM, \Cref{prop:erm-density} provides an explicit expression for the integrand in \eqref{eq:plug-in}. Let $\widehat{L}(\theta):=\sum_{j=1}^n\ell(z_j,\theta)/n$ denote the empirical risk, and let $\hat\theta_t$ minimize the penalized empirical risk with the scaled empirical measure $t\mathbb P_n$, i.e.,
$
  \hat\theta_t:= \argmin t\widehat L(\theta)+\frac\lambda2\|\theta-\theta_0\|_2^2.
$
Writing $\widehat H_t=\nabla^2\widehat L(\hat\theta_t)$ and $\widehat G_t=t\widehat H_t+\lambda I$, we obtain
\begin{equation}
  D\rho\bigl(t\hat{\boldsymbol\mu}_n(\Zsp)\bigr)[g(z)]
  =- \hat a_t^\top\nabla_\theta\ell(z,\hat\theta_t),
  \qquad
  \hat a_t=\widehat G_t^{-1}\nabla\mathcal E(\hat\theta_t).
  \label{eq:erm-plug-in}
\end{equation}
At each quadrature node $t_k$, we need to fit the penalized model $\hat\theta_{t_k}$ and solve one linear system to obtain the vector $\hat a_{t_k}$ in \eqref{eq:erm-plug-in}.
Importantly, neither computation depends on the evaluation point $z$ and thus can be shared across all evaluation points.
Once $\hat a_{t_k}$ is obtained, SHAPE at all sample points can be evaluated by computing the directional derivatives $\hat a_{t_k}^\top\nabla_\theta\ell(z_j,\hat\theta_{t_k})$ in a single forward-mode pass over the data.

For the choice of quadrature nodes and weights, we adopt Gauss--Legendre quadrature \citep{trefethen2008gauss}, combined with a logarithmic change of variable to improve numerical accuracy.\footnote{We use the transformation $t=c(e^{Bs}-1)$, where $B=\log(1+1/c)$ and $c>0$. This transformation places more nodes near $t=0$, where the integrand may vary rapidly when $\lambda$ is small relative to the curvature of $\widehat L$. The choice of $c$ controls the concentration of nodes near zero; see \Cref{app:change-of-variable} for details.} \Cref{alg:erm} summarizes the procedure. We later establish how the number of nodes $m$ should grow with the sample size $n$ to make the numerical quadrature error asymptotically negligible relative to the statistical error of SHAPE.

\begin{algorithm}[t]
  \caption{SHAPE for penalized risk minimization
  }
  \label{alg:erm}
  \KwIn{sample $z_1,\ldots,z_n$; loss $\ell$; evaluation $\mathcal E$; penalty $\lambda$; baseline $\theta_0$; number of nodes $m$; scale $c>0$}
  \KwOut{$\tilde\shd_{mn}^{\mathrm{PRM}}(z_j)$ for $j=1,\ldots,n$}
  Let $s_1<\cdots<s_m$ and $\omega_1,\ldots,\omega_m$ be the Gauss--Legendre nodes and weights on $[0,1]$, and set $B=\log(1+1/c)$\;
  $\theta\leftarrow\theta_0$\;
  \For{$k=1,\ldots,m$}{
    $t_k\leftarrow c(e^{Bs_k}-1)$ and $\bar\omega_k\leftarrow\omega_kcBe^{Bs_k}$\;
    $\theta_k\leftarrow\argmin_{\vartheta}\{t_k\widehat L(\vartheta)+\frac\lambda2\|\vartheta-\theta_0\|_2^2\}$, warm-started at $\theta$, and $\theta\leftarrow\theta_k$\;
    Solve $\bigl(t_k\nabla^2\widehat L(\theta_k)+\lambda I\bigr)a_k=\nabla\mathcal E(\theta_k)$ by conjugate gradients with Hessian--vector products\;
    Compute $q_{jk}=a_k^\top\nabla_\theta\ell(z_j,\theta_k)$ for all $j$ in one forward-mode pass\;
  }
  \Return{$\tilde\shd_{mn}^{\mathrm{PRM}}(z_j)=-\sum_{k=1}^m\bar\omega_kq_{jk}$ for $j=1,\ldots,n$}
\end{algorithm}

\paragraph{Gradient flow.}
Although the quadrature approximation in \eqref{eq:shape-quadrature}  also applies to gradient flow, its computational cost can be further reduced by sharing computations across quadrature nodes.
Because scaling the population by $t$ is equivalent to rescaling the time of gradient flow, the change of variable in \eqref{eq:flow-density} allows the Shapley density to be expressed
in terms of sensitivities along the full-population trajectory.
Specifically, by \Cref{prop:flow-density}, replacing $\mathbb P$ by $\mathbb P_n$ gives
\begin{equation*}
  \hat\shd_n(z)=\int_0^T\tau^{-1}\,\nabla\mathcal E\bigl(\hat\theta(\tau)\bigr)^\top\hat J_z(\tau)\,d\tau,
\end{equation*}
where $\hat\theta(\tau)$ is the gradient flow on the empirical risk $\widehat L$ initialized at $\theta_0$, and $\hat J_z$ solves \eqref{eq:flow-sensitivity} with $\bar\theta$ and $L_{\Zsp}$ replaced by $\hat\theta$ and $\widehat L$, respectively.
Thus, instead of fitting separate models at different quadrature nodes, we only need a single training trajectory on the full sample.

To approximate this integral, we use the checkpoints of full-batch gradient descent \citep{ali2019continuous} as quadrature nodes.
A training run with step size $h$ produces $N=T/h$ iterates:
\begin{equation}
  \tilde\theta_0=\theta_0,
  \qquad
  \tilde\theta_{k+1}=\tilde\theta_k-h\nabla\widehat L(\tilde\theta_k),
  \qquad k=0,\ldots,N-1,
  \label{eq:gd-checkpoints}
\end{equation}
where $\tilde\theta_k$ approximates $\hat\theta(\tau_k)$ at $\tau_k=kh$.
Approximating the integral by the Riemann sum that evaluates the integrand at the right endpoint of each interval $(\tau_{k-1},\tau_k]$ \citep{davis1984methods} gives
\begin{equation}
 \tilde\shd_{hn}^{\mathrm{GF}}(z)
  =\sum_{k=1}^N\frac{\tau_k-\tau_{k-1}}{\tau_k}\,\nabla\mathcal E(\tilde\theta_k)^\top\tilde J_{z,k}
  =\sum_{k=1}^N\frac1k\,\nabla\mathcal E(\tilde\theta_k)^\top\tilde J_{z,k},
  \label{eq:flow-sum}
\end{equation}
where $\tilde J_{z,k}$ denotes the discretized sensitivity along the training trajectory.\footnote{The sensitivities satisfy $\tilde J_{z,0}=0$ and $\tilde J_{z,k+1}=(I-h\nabla^2\widehat L(\tilde\theta_k))\tilde J_{z,k}-h\nabla_\theta\ell(z,\tilde\theta_k)$ for $k=0,\ldots,N-1$, corresponding to the Euler discretization~\citep{hairer1993solving} of \eqref{eq:flow-sensitivity}.}

Although the training trajectory is shared across evaluation points, the sensitivity recursion depends on $z$. Directly evaluating SHAPE at $q$ points therefore involves $q$ separate sensitivity recursions, requiring $O(qN)$ Hessian--vector products.
To share these computations across multiple data points, we
adapt backward recursions used in training-data influence estimation~\citep{hara2019data,bae2024training}.
In particular, by unrolling the sensitivity recursion and exchanging the order of summation in \eqref{eq:flow-sum}, we obtain
\begin{equation}
  \tilde\shd_{hn}^{\mathrm{GF}}(z)=-h\sum_{k=0}^{N-1}\xi_k^\top\nabla_\theta\ell(z,\tilde\theta_k),
  \label{eq:flow-computed}
\end{equation}
where the vectors $\xi_k$ are computed backward along the training trajectory:
\begin{equation}
  \xi_N=0,
  \qquad
  \xi_k=\bigl(I-h\nabla^2\widehat L(\tilde\theta_{k+1})\bigr)\xi_{k+1}+\frac1{k+1}\nabla\mathcal E(\tilde\theta_{k+1}),
  \qquad k=N-1,\ldots,0.
  \label{eq:flow-backward}
\end{equation}
The derivation is provided in \Cref{app:flow-backward}.
Analogous to $\hat a_{t_k}$ in PRM, the vectors $\xi_k$ do not depend on $z$ and thus can be shared across all evaluation points. The backward recursion requires only $O(N)$ Hessian--vector products, regardless of the number of points being evaluated. Once these vectors are computed, SHAPE can be evaluated at all sample points through the directional derivatives $\xi_k^\top\nabla_\theta\ell(z_j,\tilde\theta_k)$, computed in a single forward-mode pass over the data at each checkpoint. \Cref{alg:flow} summarizes the procedure.

\begin{algorithm}[t]
  \caption{SHAPE for gradient flow}
  \label{alg:flow}
  \KwIn{sample $z_1,\ldots,z_n$; loss $\ell$; evaluation $\mathcal E$; baseline $\theta_0$; horizon $T$; number of steps $N$}
  \KwOut{$\tilde\shd_{hn}^{\mathrm{GF}}(z_j)$ for $j=1,\ldots,n$}
  $h\leftarrow T/N$ and $\tilde\theta_0\leftarrow\theta_0$\;
  \For{$k=0,\ldots,N-1$}{
    $\tilde\theta_{k+1}\leftarrow\tilde\theta_k-h\nabla\widehat L(\tilde\theta_k)$\tcp*{store or recompute checkpoints}
  }
  $\xi_N\leftarrow0$\;
  \For{$k=N-1,\ldots,0$}{
    $\xi_k\leftarrow \xi_{k+1}-h\nabla^2\widehat L(\tilde\theta_{k+1})\xi_{k+1}+\frac1{k+1}\nabla\mathcal E(\tilde\theta_{k+1})$\tcp*{one Hessian--vector product}
  }
  Compute $q_{jk}=\xi_k^\top\nabla_\theta\ell(z_j,\tilde\theta_k)$ for all $j$ and $k$ by forward-mode passes\;
  \Return{$\tilde\shd_{hn}^{\mathrm{GF}}(z_j)=-h\sum_{k=0}^{N-1}q_{jk}$ for $j=1,\ldots,n$}
\end{algorithm}

\section{Statistical and Computational Guarantees}
\label{sec:guarantees}
This section establishes the statistical properties of SHAPE for general vector measure games and analyzes the numerical  error of its implementations for PRM and gradient flow. Let $\tilde\shd_n$ denote either $\tilde\shd_{mn}^{\mathrm{PRM}}$ or $\tilde\shd_{hn}^{\mathrm{GF}}$, as appropriate. We decompose the estimation error as
\begin{equation}
  \tilde\shd_n-\shd^U
  =\underbrace{\bigl(\tilde\shd_n-\hat\shd_n\bigr)}_{\text{numerical error}}
  +\underbrace{\bigl(\hat\shd_n-\shd^U\bigr)}_{\text{statistical error}}.
  \label{eq:error-decomposition}
\end{equation}
We first establish that SHAPE is $\sqrt n$-consistent, asymptotically normal, and efficient, which provides a basis for statistical inference.
We then study how the number of quadrature nodes $m$ for PRM and the step size $h$ for gradient flow should scale with the sample size $n$ to ensure that the numerical error can be negligible relative to the statistical error, so that the numerical approximations inherit the statistical properties of SHAPE.

\subsection{Statistical Properties}
\label{subsec:statistical-properties}
Recall that SHAPE $\hat\shd_n$ is a plug-in estimator.
The Shapley density in \eqref{eq:shapley-density-vmg} depends on $\mathbb P$ through the population embedding $\boldsymbol\mu(\Zsp)=\int_{\Zsp}g(z)\,d\mathbb P(z)$, which SHAPE replaces  with its empirical counterpart $\hat{\boldsymbol\mu}_n(\Zsp)=\int_{\Zsp}g(z)\,d\mathbb P_n(z)$.
This suggests characterizing the statistical error $\hat\shd_n-\shd^U$ in~\eqref{eq:error-decomposition} by expanding the Shapley density as a functional of the embedding.

Analyzing the first-order expansion of this functional requires two additional considerations.
First, the embedding space $\Vsp$ is in general infinite-dimensional. For example, in the learning procedures of \Cref{exp:erm-game,exp:gradient-flow-game}, the embedding $\boldsymbol\mu(\mathcal S):=\int_{\mathcal S}\nabla_\theta\ell(z,\cdot)\,d\mathbb P(z)$ is a function of the parameter $\theta$. In a general Banach space, finite second moments alone do not guarantee an $n^{-1/2}$ convergence rate for empirical means.
Second, the Shapley density integrates $D\rho$ along the segment $\Gamma=\{t\boldsymbol\mu(\Zsp):0\leq t\leq1\}$, so estimation of the embedding perturbs the entire integration path.
We make the following two regularity assumptions on the geometry of the embedding space $\Vsp$ and the smoothness of $\rho$ along the segment.

\begin{assumption}[Embedding regularity]
  \label{def:type-2}
  The embedding space $\Vsp$ has Rademacher type~2,\footnote{That is, there exists a constant $C<\infty$ such that, for all $v_1,\ldots,v_m\in\Vsp$ and independent Rademacher variables $\varepsilon_1,\ldots,\varepsilon_m$, $\mathbb E\Bigl\|\sum_{k=1}^m\varepsilon_kv_k\Bigr\|^2\leq C\sum_{k=1}^m\|v_k\|^2.$
  }
  and the function $g$ has a finite second moment, i.e., $\int_{\Zsp}\|g\|^2\,d\mathbb P<\infty$.
\end{assumption}
Rademacher type~2 holds in Hilbert space, and more generally, in $L^p$ and Sobolev spaces $W^{k,p}$ with $2\leq p<\infty$~\citep{ledoux1991probability}.
In particular, the PRM and gradient-flow games in \Cref{exp:erm-game,exp:gradient-flow-game} admit embeddings in suitable Sobolev spaces (see \Cref{app:sobolev}), thereby this assumption holds for both games.
Under~\Cref{def:type-2}, the empirical embedding satisfies
\(
    \bigl\|\hat{\boldsymbol\mu}_n(\Zsp)
    -\boldsymbol\mu(\Zsp)\bigr\|
    =O_p(n^{-1/2}).
\)

\begin{assumption}[Smoothness of $\rho$ along the segment]
  \label{def:diagonal-smoothness}
  The map $\rho$ is continuously Fr\'echet differentiable on an open neighborhood of the segment $\{t\boldsymbol\mu(\Zsp):0\leq t\leq1\}$. Moreover, $D\rho$ has bounded bilinear derivatives $D^2\rho(t\boldsymbol\mu(\Zsp))$ that are continuous in $0\leq t\leq1$ in the operator norm and satisfy
  \begin{equation*}
    \sup_{0\leq t\leq1}
    \Bigl\|D\rho\bigl(t\boldsymbol\mu(\Zsp)+h\bigr)-D\rho\bigl(t\boldsymbol\mu(\Zsp)\bigr)-D^2\rho\bigl(t\boldsymbol\mu(\Zsp)\bigr)[h,\cdot\,]\Bigr\|_{\Vsp^*}
    =o(\|h\|)
    \qquad\text{as }h\to0,
  \end{equation*}
  where $\Vsp^*$ denotes the dual space of $\Vsp$.\footnote{The dual space $\Vsp^*$ consists of the bounded linear functionals $c\colon\Vsp\to\mathbb R$, equipped with the norm $\|c\|_{\Vsp^*}=\sup_{\|v\|\leq1}|c[v]|$, where $\|\cdot\|$ is the norm of $\Vsp$.}
\end{assumption}

\Cref{def:diagonal-smoothness} requires a uniform second-order expansion on the segment $\{t\boldsymbol\mu(\Zsp):0\leq t\leq1\}$, which is weaker than twice continuous differentiability of $\rho$ on a neighborhood of the segment.
This assumption holds for the PRM and gradient-flow games of \Cref{exp:erm-game,exp:gradient-flow-game} under the conditions of \Cref{thm:data-shapley-limit} (see \Cref{app:sobolev}).

For a fixed point $z\in\Zsp$ and a coalition $\mathcal S\in\mathcal B$, define for any $z'\in \Zsp$,
\begin{equation}
  \begin{aligned}
    \psi_z(z')
    &=\int_0^1t\,D^2\rho\bigl(t\boldsymbol\mu(\Zsp)\bigr)\bigl[g(z')-\boldsymbol\mu(\Zsp),\,g(z)\bigr]\,dt,\\
    \psi_{\mathcal S}(z')
    &=\mathbf 1_{\mathcal S}(z')\,\shd^U(z')-\Phi^U(\mathcal S)+\int_{\mathcal S}\psi_z(z')\,d\mathbb P(z).
  \end{aligned}
  \label{eq:influence-function}
\end{equation}
The functions $\psi_z$ and $\psi_{\mathcal S}$ are the influence functions of $\shd^U(z)$ and $\Phi^U(\mathcal S)$, respectively, viewed as functionals of $\mathbb P$ \citep{vandervaart1998asymptotic}.
In particular, $\psi_z(z')$ quantifies the first-order change in the Shapley density at $z$ under an infinitesimal contamination of $\mathbb P$ by a point mass at $z'$.
For the coalition value $\Phi^U(\mathcal S)=\int_{\mathcal S}\shd^U\,d\mathbb P$, the influence function $\psi_{\mathcal S}$ captures two sources of variation. The first two terms arise from perturbing the integrating measure $\mathbb P$, while the last term accounts for the induced change in the Shapley density.
Let $\sigma^2(z)=\int_{\Zsp}\psi_z^2\,d\mathbb P$ and $\sigma^2(\mathcal S)=\int_{\Zsp}\psi_{\mathcal S}^2\,d\mathbb P$ denote their respective variances.
The following theorem establishes the asymptotic linearity and normality of SHAPE.

\begin{theorem}[Consistency and asymptotic normality]
  \label{thm:plug-in}
  Suppose that the vector measure game $U=\rho\circ\boldsymbol\mu$ satisfies \Cref{def:type-2,def:diagonal-smoothness}. Then, $\hat\shd_n$ is well defined with probability tending to one. Moreover, for every fixed $z\in\Zsp$ and $\mathcal S\in\mathcal B$, we have
  \begin{equation*}
    \begin{aligned}
      \hat\shd_n(z)-\shd^U(z)&=\frac1n\sum_{j=1}^n\psi_z(z_j)+o_p(n^{-1/2}),\\
      \hat\Phi_n(\mathcal S)-\Phi^U(\mathcal S)&=\frac1n\sum_{j=1}^n\psi_{\mathcal S}(z_j)+o_p(n^{-1/2}).
    \end{aligned}
  \end{equation*}
  Thus, both estimators are $\sqrt n$-consistent and asymptotically normal with
  \[
    \sqrt n\bigl\{\hat\shd_n(z)-\shd^U(z)\bigr\}
      \xrightarrow{d}N\bigl(0,\sigma^2(z)\bigr),\qquad
    \sqrt n\bigl\{\hat\Phi_n(\mathcal S)-\Phi^U(\mathcal S)\bigr\}
      \xrightarrow{d}N\bigl(0,\sigma^2(\mathcal S)\bigr).
  \]
\end{theorem}

The proof of \Cref{thm:plug-in} in \Cref{app:plug-in-proof} also establishes a uniform error
bound for SHAPE: $\sup_{z:\,g(z)\neq0}\frac{|\hat\shd_n(z)-\shd^U(z)|}{\|g(z)\|}=O_p(n^{-1/2})$.
Thus, after normalization by $\|g(z)\|$, the estimation error is controlled uniformly over $z\in \Zsp$, including points outside the observed sample.

\begin{remark}[Asymptotic efficiency]
    \label{rem:efficiency}
    For fixed $z$ and $\mathcal S$, the functions $\psi_z$ and $\psi_{\mathcal S}$ in \eqref{eq:influence-function} are also the efficient influence functions of $\shd^U(z)$ and $\Phi^U(\mathcal S)$ under the nonparametric model.
  Together with the asymptotic linearity in \Cref{thm:plug-in}, this shows that SHAPE attains the nonparametric efficiency bounds $\sigma^2(z)$ and $\sigma^2(\mathcal S)$ for the respective functionals \citep{vandervaart1998asymptotic}.
\end{remark}

The asymptotic normality in \Cref{thm:plug-in} also enables statistical inference for both the Shapley density and Shapley measure.
We estimate their asymptotic variances using the empirical influence functions: $\hat\sigma^2(z)=\frac1n\sum_{j=1}^n\hat\psi_z(z_j)^2$ and
$\hat\sigma^2(\mathcal S)=\frac1n\sum_{j=1}^n\hat\psi_{\mathcal S}(z_j)^2$,
where $\hat\psi_z$ and $\hat\psi_{\mathcal S}$ are obtained from \eqref{eq:influence-function} by replacing $\mathbb P$, $\boldsymbol\mu(\Zsp)$, $\shd^U$, and $\Phi^U$ with their empirical counterparts $\mathbb P_n$, $\hat{\boldsymbol\mu}_n(\Zsp)$, $\hat\shd_n$, and $\hat\Phi_n$, respectively.\footnote{The computation of the empirical influence functions involves one-dimensional integrals, which can be approximated by numerical quadrature
(see \Cref{app:variance-computation} for details).}

\begin{corollary}[Confidence intervals]
  \label{cor:confidence-intervals}
  Suppose the conditions of \Cref{thm:plug-in} hold. Assume further that $D^2\rho$ is defined along the segment $\{t\hat{\boldsymbol\mu}_n(\Zsp):0\leq t\leq1\}$ with probability tending to one and that
  \(
    \sup_{0\leq t\leq1}\bigl\|D^2\rho\bigl(t\hat{\boldsymbol\mu}_n(\Zsp)\bigr)-D^2\rho\bigl(t\boldsymbol\mu(\Zsp)\bigr)\bigr\|\to0
  \) in probability.
  Then, for every fixed $z\in\Zsp$ and $\mathcal S\in\mathcal B$, the variance estimators $\hat\sigma^2(z)$ and $\hat\sigma^2(\mathcal S)$ are consistent for $\sigma^2(z)$ and $\sigma^2(\mathcal S)$, respectively. If the corresponding asymptotic variance is positive, each interval
  \begin{equation}
        \begin{aligned}
        &\hat\shd_n(z)
        \pm q_{1-\alpha/2}\frac{\hat\sigma(z)}{\sqrt n},\qquad \hat\Phi_n(\mathcal S)
        \pm q_{1-\alpha/2}\frac{\hat\sigma(\mathcal S)}{\sqrt n}
        \end{aligned}
        \label{eq:wald-interval}
    \end{equation}
    has asymptotic coverage $1-\alpha$ for its respective target, for any $\alpha\in(0,1)$, where $q_{1-\alpha/2}$ is the $(1-\alpha/2)$-quantile of the standard normal distribution.
\end{corollary}

\subsection{Numerical Error Bounds}
\label{subsec:numerical-error}

\Cref{subsec:statistical-properties} establishes the statistical properties of SHAPE when the plug-in estimator $\hat\shd_n$ can be evaluated exactly.
We next study the numerical error $\tilde\shd_n(z)-\hat\shd_n(z)$ in \eqref{eq:error-decomposition} and identify conditions under which it is $o_p(n^{-1/2})$,
so that the numerical approximations retain the consistency and asymptotic normality of SHAPE.

For PRM, the numerical error of \Cref{alg:erm} is governed by the number of quadrature nodes $m$.
Increasing $m$ improves numerical accuracy at the cost of additional model fits. The following proposition applies classical error bounds for Gauss--Legendre quadrature \citep{davis1984methods,trefethen2008gauss} to characterize how $m$ should grow with $n$.

\begin{proposition}[Numerical error for penalized risk minimization]
  \label{prop:erm-quadrature}
  Consider the game in \Cref{exp:erm-game} under the
  conditions of \Cref{thm:plug-in}.
  For a fixed $z\in \Zsp$, let $\tilde\shd_{mn}^{\mathrm{PRM}}(z)$ be computed by \Cref{alg:erm} with $m$ Gauss--Legendre nodes.
  \begin{enumerate}[label=(\roman*)]
    \item Suppose that, for some integer $\nu\geq1$, $\ell(z',\cdot)$ and $\mathcal E$ are $\nu+3$ and $\nu+2$ times continuously differentiable on $\Theta$, respectively, for every $z'\in\Zsp$, with $\int_{\Zsp}\sup_{\theta\in\Theta}\|\nabla_\theta^k\ell(z',\theta)\|_{\mathrm{op}}\,d\mathbb P(z')<\infty$ for $1\leq k\leq\nu+3$. Then $\tilde\shd_{mn}^{\mathrm{PRM}}(z)-\hat\shd_n(z)=o_p(n^{-1/2})$ whenever $m/n^{1/(2\nu)}\to\infty$.
    \item Suppose, more strongly, that $\ell(z',\cdot)$ and $\mathcal E$ are infinitely differentiable on $\Theta$ and that there exist constants $\zeta>0$ and $C_{\mathcal E}<\infty$ and a function $C\colon\Zsp\to[0,\infty)$ with $\int_{\Zsp}C\,d\mathbb P<\infty$ such that $\|\nabla_\theta^k\ell(z',\theta)\|_{\mathrm{op}}\leq C(z')\,k!\,\zeta^{-k}$ and $\|\nabla^k\mathcal E(\theta)\|_{\mathrm{op}}\leq C_{\mathcal E}\,k!\,\zeta^{-k}$
    for all $k\geq1$, $\theta\in\Theta$ and $z'\in\Zsp$. Then $\tilde\shd_{mn}^{\mathrm{PRM}}(z)-\hat\shd_n(z)=o_p(n^{-1/2})$ whenever $m\geq c\log n$ for a sufficiently large constant $c$.
  \end{enumerate}
\end{proposition}

The required number of quadrature nodes depends on the smoothness of $\ell$ and $\mathcal E$.
Under part~(i), the number of nodes $m$ needs to grow faster than $\sqrt n$
when $\nu=1$, and this requirement becomes less stringent as $\nu$ increases.
Under the uniform analyticity condition in part~(ii), a logarithmic number of nodes suffices.
Since each quadrature node involves a model fit, these results also characterize the number of model fits sufficient to make the numerical error asymptotically negligible. Even under the weaker condition in part~(i), this is substantially fewer than $O(n^3)$ utility evaluations used by Monte Carlo estimation of rescaled finite-sample Shapley values to
achieve the same statistical accuracy (see \Cref{rem:monte-carlo}).

For gradient flow, the numerical error of \Cref{alg:flow} is governed by the discretization step size $h$. Decreasing $h$ improves numerical accuracy by increasing the number of steps within a single training run. The following proposition characterizes how  $h$ should decrease with $n$.

\begin{proposition}[Numerical error for gradient flow]
  \label{prop:flow-discretization}
  Consider the game of \Cref{exp:gradient-flow-game} under the conditions of \Cref{thm:data-shapley-limit}.
  For a fixed  $z\in\Zsp$, let $\tilde\shd_{hn}^{\mathrm{GF}}(z)$ be computed by \Cref{alg:flow} with step size $h$. If $h=o(n^{-1/2})$, then $\tilde\shd_{hn}^{\mathrm{GF}}(z)-\hat\shd_n(z)=o_p(n^{-1/2})$.
\end{proposition}

For a fixed time horizon $T$, the condition $h=o(n^{-1/2})$ requires the number of training steps $N=T/h$ to grow faster than $\sqrt n$.
This increases the storage requirements for intermediate iterates or the amount of recomputation when checkpointing is used in the backward recursion.
Nevertheless, \Cref{alg:flow} requires only a single training run, whereas each utility evaluation in Monte Carlo estimation of finite-sample Shapley values requires retraining.

\vspace{-3mm}
\section{Simulation Studies}
\label{sec:simulations}

In this section, we evaluate the finite-sample performance of SHAPE on a signal recovery problem.
We consider both PRM and gradient flow, and compare SHAPE with state-of-the-art Monte Carlo estimation of rescaled finite-sample Shapley values.

\paragraph{Setup.}
We generate observations from a Gaussian spiked covariance model~\citep{johnstone2001distribution}:
\[
  \vx_i=\vs_i+\ve_i\in\mathbb R^d,
  \qquad
  \vs_i\sim\gN(0,\mSigma_s),\quad
  \ve_i\sim\gN(0,\sigma_e^2\mI_d),
\]
where $\vs_i$ and $\ve_i$ are independent, $\mSigma_s$ has rank $r<d$, and the noise variance $\sigma_e^2$ is known. Thus, $\vx_i\sim\gN(0,\mSigma)$, where $\mSigma=\mSigma_s+\sigma_e^2\mI_d$. The learning task is to recover the latent signal~$\vs$ from a new observation $\vx$. The optimal linear predictor that minimizes mean squared error is the Wiener filter $\mA^*\vx$ with $\mA^*=\mI_d-\sigma_e^2\boldsymbol\Theta^*$~\citep{wiener1949extrapolation}, where $\boldsymbol\Theta^*=\mSigma^{-1}$ is the precision matrix.
To estimate the precision matrix $\boldsymbol\Theta^*$, we use the Gaussian negative log-likelihood $\ell(\vx,\boldsymbol\Theta)=\frac12\vx^\top\boldsymbol\Theta\vx-\frac12\log\det\boldsymbol\Theta$,
up to an additive constant, as the loss function.
We consider PRM with the ridge penalty $\frac\lambda2\|\boldsymbol\Theta-\boldsymbol\Theta_0\|_F^2$ in \Cref{exp:erm-game} and gradient flow initialized at $\boldsymbol\Theta_0$ in \Cref{exp:gradient-flow-game}, where $\boldsymbol\Theta_0=\sigma_e^{-2}\mI_d$ is the precision matrix of pure noise.
For both procedures, we define the utility as the negative mean squared error $U(\mathcal S)=-\E\|\vs-(\mI_d-\sigma_e^2\boldsymbol\Theta_{\mathcal S})\vx\|_2^2$,
where $\boldsymbol\Theta_{\mathcal S}$ is the precision matrix obtained by the corresponding procedure on coalition $\mathcal S$, and the expectation is over an independent test pair $\vs, \vx$. We use $\lambda=0.05$ for PRM and a time horizon $T=10$ for gradient flow.

The population Shapley density of each game can be computed to high numerical precision using the spectral structure of these games (see details in \Cref{app:sim-truth}).
For illustration, we
\begin{wrapfigure}[12]{r}{0.45\textwidth}
  \centering
  \includegraphics{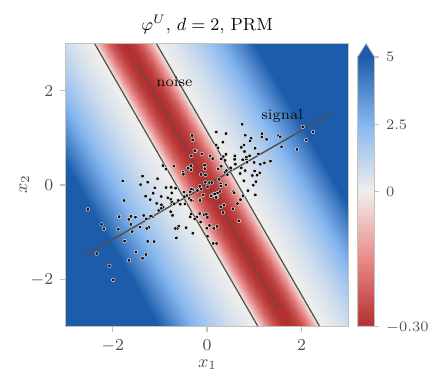}
  \caption{Population Shapley density $\shd^U$ of the two-dimensional PRM game. The gray lines mark $\shd^U=0$, and the points represent one sample of size $n=200$.}
  \vspace{-5mm}
  \label{fig:sim-density}
\end{wrapfigure}
set $d=2$, a rank-one signal with variance $1$,  and noise variance $\sigma_e^2=0.2$.
\Cref{fig:sim-density} shows the population Shapley density of the two-dimensional PRM game. Data points far from the origin along the signal direction have higher values, whereas points near the noise direction have low or negative values.
This pattern is consistent with the fact that $\boldsymbol\Theta^*$ differs from $\boldsymbol\Theta_0$ only on the signal subspace spanned by the columns of $\mSigma_s$. In this case, the informative component of an observation is its projection onto that subspace, which determines its intrinsic value in the game.

For the quantitative comparisons, we take $d=50$ and $r=4$, with signal variances decreasing from $2$, $1$, $0.5$, to $0.2$ along fixed orthonormal directions $\vq_1,\ldots,\vq_4$. SHAPE is computed using \Cref{alg:erm} with 64 Gauss--Legendre quadrature nodes for PRM and \Cref{alg:flow} with $N=160T$ discretization steps for gradient flow.

\begin{figure}[t]
  \centering
  \includegraphics[width=\textwidth]{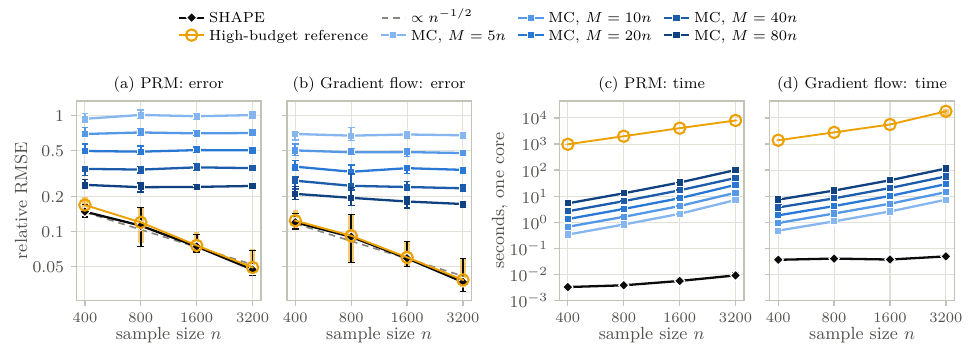}
  \caption{Relative RMSE (a, b) and wall-clock time (c, d) against the sample size $n$ for the $d=50$ PRM and gradient-flow games. Curves show SHAPE, a high-budget estimate of the rescaled finite-sample Shapley values $n\phi_i^{U_n}$ (High-budget reference), and Monte Carlo estimates $n\widehat\phi_i$ of $n\phi_i^{U_n}$ at each budget $M\in\{5n,10n,20n,40n,80n\}$ (MC); the MC curves show the most accurate of the five Monte Carlo estimators at each $n$ and $M$ in (a, b), and the fastest in (c, d). Markers show medians over 10 independent datasets, with every method run on one core. Vertical bars span the $10\%$ and $90\%$ quantiles of the per-dataset values, with those of the high-budget reference drawn as a wider band. All axes are logarithmic, and the dashed line in (a, b) has slope $-1/2$.}
  \label{fig:sim-error-runtime}
\end{figure}

\paragraph{Estimation accuracy and computational cost.}
We first examine how the estimation error and computational cost of SHAPE scale with the sample size $n$. We compare SHAPE with five Monte Carlo estimators of finite-sample Shapley
values, including permutation sampling \citep{castro2009polynomial}, Stratified SVARM \citep{kolpaczki2024approximating}, OFA \citep{li2024one}, Regression MSR \citep{witter2025regression} and EASE-FO \citep{liu2026first}. Each Monte Carlo estimator uses a budget of $M\in\{5n,10n,20n,40n,80n\}$ utility evaluations. Its output $\widehat\phi_i$ is rescaled to $n\widehat\phi_i$ for comparison with $\shd^U(\vx_i)$.
To assess the statistical error of rescaled finite-sample Shapley values $n\phi_i^{U_n}$ , we also obtain a \emph{high-budget} reference using permutation sampling with $16{,}000$ permutations, about $200$ times the largest Monte Carlo budget considered above.

For an estimator $\widehat \shd$ of Shapley density, we report its estimation error at the $n$ observed data points using the relative root mean squared error (rRMSE):
$\operatorname{rRMSE}(\hat\shd)=[{n^{-1}\sum_{i=1}^n\{\hat\shd(\vx_i)-\shd^U(\vx_i)\}^2}/{\Var_{\mathbb P}\{\shd^U(\vx)\}}]^{1/2}$.
\Cref{fig:sim-error-runtime} presents the median rRMSE and single-core wall-clock time  against sample size $n\in\{400,800,1600,3200\}$ on log-log scales in panels (a)-(b) and (c)-(d), respectively.
For each combination of $n$ and $M$, we report the smallest median rRMSE and the smallest median runtime among the five Monte Carlo estimators in the respective panels, providing favorable benchmarks for Monte Carlo estimation in terms of both accuracy and computational cost.

As shown in panels (a)-(b), the estimation error of SHAPE decreases approximately at the rate $n^{-1/2}$ in both games, which is consistent with \Cref{thm:plug-in}.
The high-budget reference exhibits comparable errors and convergence rates, which aligns  with \Cref{thm:data-shapley-limit}(ii).
However, achieving this accuracy through Monte Carlo estimation is computationally expensive. The high-budget reference takes at least $3.8\times10^4$ times as long as SHAPE at every sample size.
Under the smaller Monte Carlo budgets that grow linearly with $n$, the estimation errors decrease much more slowly and sometimes even increase with $n$.
Although increasing the utility evaluation budget generally improves accuracy, the gap between the most accurate Monte Carlo estimate and SHAPE widens as $n$ increases.
These results suggest that approximating finite-player Shapley values to statistical precision requires a budget that grows faster than linearly with $n$.
Since each utility evaluation requires a separate model fit, this can be computationally expensive.

In contrast, SHAPE achieves the statistical rate of $n^{-1/2}$ using only $64$ model fits for PRM and a single training run for gradient flow in these simulations.
We can see from panels (c)-(d) that, as $n$ increases from $400$ to $3200$, its runtime grows only from $3$ to $9$ milliseconds for PRM and from $36$ to $49$ milliseconds for gradient flow.
Even the fastest Monte Carlo estimator at each budget $M\in\{5n,10n,20n,40n,80n\}$ takes between $13$ and $11{,}000$ times as long as SHAPE, although its error is substantially larger.
The computational gains are particularly notable given that utility evaluations in these simulations require only eigen-decompositions of $50\times50$ matrices.
For more complex learning problems in which each utility evaluation requires computationally intensive model training, avoiding repeated model fits is potentially even more consequential.

\begin{table}[t]
  \centering
  \caption{Performance of SHAPE at three fixed points, based on $1{,}000$ independent replications. Bias, empirical bias of $\hat\shd_n(\vz_k)$; SD, empirical standard deviation of $\hat\shd_n(\vz_k)$; Avg.\ SE, average of the estimated standard errors $\hat\sigma(\vz_k)/\sqrt n$; CP, empirical coverage probability of the $95\%$ Wald confidence intervals.}
  \label{tab:sim-coverage}
  \small
  {\footnotesize
\begin{tabular}{ccccccccc}
\toprule
 & \multicolumn{4}{c}{PRM} & \multicolumn{4}{c}{Gradient flow} \\
\cmidrule(lr){2-5}\cmidrule(lr){6-9}
$n$ & Bias & SD & Avg.\ SE & CP & Bias & SD & Avg.\ SE & CP \\
\midrule
\multicolumn{1}{l}{$\vz_1$} & \multicolumn{4}{c}{$\shd^U(\vz_1)=-0.98$} & \multicolumn{4}{c}{$\shd^U(\vz_1)=-0.66$} \\
400 & $-0.009$ & 0.042 & 0.041 & 0.941 & $-0.001$ & 0.027 & 0.026 & 0.950 \\
800 & $-0.006$ & 0.031 & 0.029 & 0.937 & $-0.001$ & 0.020 & 0.019 & 0.943 \\
1600 & $-0.003$ & 0.021 & 0.021 & 0.951 & 0.000 & 0.014 & 0.014 & 0.955 \\
3200 & $-0.002$ & 0.015 & 0.015 & 0.959 & 0.000 & 0.009 & 0.010 & 0.962 \\
\midrule
\multicolumn{1}{l}{$\vz_2$} & \multicolumn{4}{c}{$\shd^U(\vz_2)=1.20$} & \multicolumn{4}{c}{$\shd^U(\vz_2)=1.40$} \\
400 & 0.067 & 0.162 & 0.157 & 0.948 & 0.040 & 0.149 & 0.146 & 0.950 \\
800 & 0.047 & 0.110 & 0.111 & 0.946 & 0.032 & 0.103 & 0.104 & 0.946 \\
1600 & 0.023 & 0.079 & 0.078 & 0.946 & 0.015 & 0.074 & 0.073 & 0.954 \\
3200 & 0.013 & 0.056 & 0.055 & 0.938 & 0.007 & 0.053 & 0.052 & 0.940 \\
\midrule
\multicolumn{1}{l}{$\vz_3$} & \multicolumn{4}{c}{$\shd^U(\vz_3)=-0.79$} & \multicolumn{4}{c}{$\shd^U(\vz_3)=-0.54$} \\
400 & $-0.005$ & 0.042 & 0.041 & 0.948 & $-0.001$ & 0.027 & 0.026 & 0.945 \\
800 & $-0.004$ & 0.031 & 0.030 & 0.938 & $-0.001$ & 0.020 & 0.019 & 0.944 \\
1600 & $-0.002$ & 0.022 & 0.021 & 0.951 & 0.000 & 0.014 & 0.014 & 0.951 \\
3200 & $-0.002$ & 0.015 & 0.015 & 0.953 & 0.000 & 0.009 & 0.010 & 0.958 \\
\bottomrule
\end{tabular}
}

\end{table}

\paragraph{Statistical inference.}
We next assess the finite-sample performance of SHAPE and its uncertainty quantification at three fixed points.
The first point $\vz_1$ is the origin, $\vz_2$ lies one standard deviation of the observations along the strongest signal direction $\vq_1$, and $\vz_3$ lies one standard deviation along the weakest signal direction $\vq_4$.
For each sample size $n$, we generate 1000 independent samples and compute SHAPE and its estimated standard error at each point.

\Cref{tab:sim-coverage} summarizes the finite-sample performance of SHAPE and its Wald confidence intervals.
The bias shrinks toward zero as $n$ grows.
At every sample size, the average estimated standard errors closely match the empirical standard deviations.
The empirical coverage probabilities are also close to the nominal level.

\vspace{-3mm}
\section{Composer Valuation in a Music Transformer}
\label{sec:application}

We consider a Music Transformer \citep{huang2018music} trained on thousands of excerpts from the MAESTRO dataset \citep{hawthorne2018enabling}, with the goal of quantifying the contributions of different composers' training data to model performance.
This attribution problem is particularly relevant to royalty allocation and creator compensation in generative music models \citep{deng2023computational,wang2024economic,morreale2025attribution}.
The Shapley valuation framework provides a principled approach to attributing model performance gains to training data.
However, existing Monte Carlo estimators of Shapley values require repeated model fitting across many coalitions, making them computationally prohibitive at this scale.
We therefore apply SHAPE to estimate composer-level contributions to the model's  performance on held-out music.

\paragraph{Data and learning procedure.}
The MAESTRO dataset
\citep{hawthorne2018enabling} contains about $200$ hours of classical piano performances, each labelled by composer and composition. Following  the dattri benchmark \citep{deng2024dattri}, we encode each performance as a sequence of musical events from a vocabulary of $388$ events.
Each training observation consists of $257$ consecutive events.
We consider six composers, Bach, Beethoven, Chopin, Liszt, Schubert and Schumann, and randomly sample $48$ non-overlapping excerpts from each of their $94$ sufficiently long compositions in the MAESTRO training split, yielding $n=4512$ training excerpts.

We pretrain the Music Transformer of the dattri benchmark on the MAESTRO compositions of the other $42$ composers, so that the pretraining data share no composer with the training excerpts (see details in \Cref{app:maestro-setup}).
We then freeze the pretrained network except for its output layer, which we fine-tune on the training excerpts.
Specifically, we run gradient descent for $N=4000$ steps with step size $h=0.0125$, which discretizes the gradient flow of \Cref{exp:gradient-flow-game} over the time horizon $T=Nh=50$.
To examine attribution at the composer level, we partition the training excerpts into six groups by composer.
We evaluate the fine-tuned model on three held-out sets of $104$, $120$ and $232$ excerpts from compositions by Bach, Beethoven and Chopin, respectively.
For each held-out set, we define the utility of a coalition as the average log-likelihood per event that the model fine-tuned on that coalition assigns to the held-out excerpts.
We thus obtain three games, one for each held-out set, and use them to examine how the training data of different composers contribute to predictive performance.

\begin{figure}[t]
  \centering
  \includegraphics[width=\textwidth]{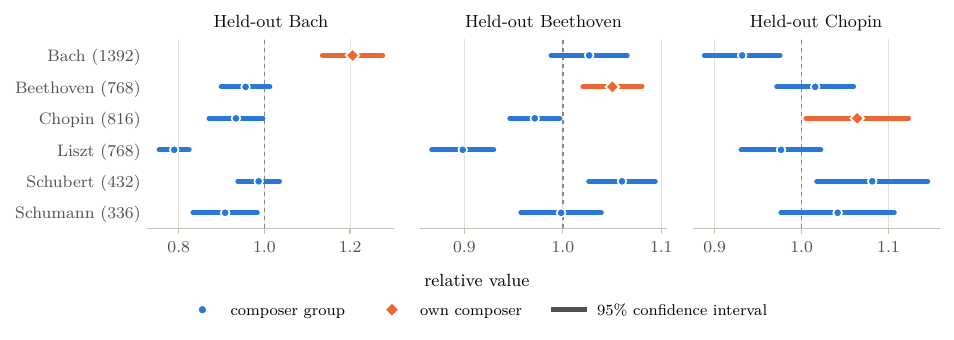}
  \caption{Relative Shapley measures of the composer groups for the three held-out sets, with $95\%$ confidence intervals. Diamonds mark the composer matching each held-out set. Numbers in parentheses are the numbers of training excerpts within each group.}
  \label{fig:app-values}
\end{figure}

\paragraph{Inference target.}
To compare groups of different sizes on a common scale, we report the relative Shapley measure $ r(\mathcal S)=\Phi^U(\mathcal S)/\{\mathbb P(\mathcal S)\,\Phi^U(\Zsp)\}
$ for each group $\mathcal S$.
By efficiency in \Cref{prop:diagonal-formula}, the Shapley measure divides the total gain $\Phi^U(\Zsp)=U(\Zsp)-U(\varnothing)$ among the training data.
Under an equal-per-excerpt allocation, a group $\mathcal S$ would receive $\mathbb P(\mathcal S)\Phi^U(\Zsp)$.
The relative Shapley measure $r(\mathcal S)$ compares the group's attributed value with this reference.
Thus, $r(\mathcal S)>1$ indicates an above-average contribution per excerpt.
We estimate $r(\mathcal S)$ by $\hat r_n(\mathcal S)=\hat\Phi_n(\mathcal S)/\{\mathbb P_n(\mathcal S)\hat\Phi_n(\Zsp)\}$, with $\hat\Phi_n$ given by \eqref{eq:plug-in-coalition}, and construct confidence intervals using the delta method and the asymptotic results of \Cref{thm:plug-in}, with standard errors adjusted for the dependence among excerpts from the same composition (see details in \Cref{app:maestro-inference}).

\paragraph{Results.}
\Cref{fig:app-values} presents the estimated relative Shapley measures of the six composer groups for the three held-out sets, together with $95\%$ confidence intervals, each constructed for a single group and held-out set.
For each held-out composer, the training excerpts by the same composer tend to have higher relative values, as expected from their relevance to the held-out music.
They rank first for Bach, and second for Beethoven and Chopin, slightly behind Schubert's excerpts.
For all three held-out composers, the relative Shapley measures of their own training excerpts are significantly greater than one, with 
$p$-values $<0.001$ for Bach, $p = 0.001$ for Beethoven and $p = 0.03$ for Chopin.
Even after accounting for the uncertainty from sampling the training data, each composer's own excerpts thus contribute more than their proportional share to how well the model fits that composer's music.
The relative Shapley measures also show a moderate association with musical similarity, measured using the Jensen--Shannon divergence between event-frequency distributions \citep{lin1991divergence} (see details in \Cref{tab:app-maestro-similarity}).
Together, these results illustrate that SHAPE can identify interpretable differences in composer-level contributions to predictive performance while quantifying the uncertainty in their estimated values.

\vspace{-3mm}
\section{Discussion}
This work establishes a population perspective on Data Shapley by showing that finite-sample Shapley values, after appropriate rescaling, converge to a well-defined population quantity, the Shapley density.
This connection provides a statistical foundation for data valuation, shifting the focus from approximating combinatorial allocations to estimating a population functional.
In particular, SHAPE directly estimates this functional, achieving asymptotic normality and efficiency under suitable regularity conditions. This perspective also enables uncertainty quantification for individual data contributions and aggregate values of data groups, moving data valuation beyond point estimation.

    A concurrent work \citep{tamine2026asymptotic} also studies the asymptotic behavior of Shapley values in dataset valuation, where the utility depends on a coalition only through the normalized empirical distribution of its pooled data. In their formulation, the leading term of the Shapley value scales as $\log n/n$ and is proportional to the influence at the full population.
    In contrast, our formulation is motivated by common learning procedures, including PRM and gradient flow, for which the utility depends on the data mass of a coalition.
    This leads to a different asymptotic result, in which rescaling by $n$ yields the Shapley density that integrates
influence over different population scales as discussed in \Cref{rem:influence}.

    For gradient flow, the computation of SHAPE also relates to trajectory-based data attribution methods, although their valuation targets are different.
    TracIn \citep{pruthi2020estimating} attributes changes in
the evaluation loss to individual training examples along
a realized training trajectory, while In-Run Data Shapley \citep{wang2025data} aggregates the Shapley values defined
for individual gradient updates along such a trajectory.
    In contrast, our target, the Shapley density, is defined through the population-level learning procedure, and SHAPE uses the realized training trajectory only to estimate this population quantity.
    Thus, SHAPE achieves computational efficiency through the use of a single training trajectory without redefining the underlying valuation target.
Moreover, the population formulation provides a common estimand across different realizations of the training data, enabling statistical inference on data contributions.

\section*{Declaration of Generative AI Use}
The authors used Generative AI tools (Claude Opus 5.5, Claude Fable 5.2, and ChatGPT 6.2 Astra) for coding assistance and language refinement. The authors reviewed and edited all AI-assisted outputs and take full responsibility for the accuracy, integrity, and originality of the content of this manuscript.

\section*{Acknowledgement}
Liu and Tang were supported by NSF DMS-2412853, DMS-2610423, and Jane Street Group, LLC. Lee and Zhang were supported by NSF DMS-2311109 and DMS-2610424.

\spacingset{1.0}
\bibliographystyle{bibstyle}
\bibliography{shapley_density}

\newpage
\setcounter{page}{1}
\hypersetup{pageanchor=false}
\appendix
\begin{center}
  \spacingset{1.0}%
  {\Large\bfseries Supplementary Materials for ``Shapley Density:\\ A Population Approach to Data Valuation''\par}
\end{center}
\etocdepthtag.toc{mtappendix}
\etocsettagdepth{mtmain}{none}
\etocsettagdepth{mtappendix}{subsection}
\renewcommand{\contentsname}{}
\begingroup
\hypersetup{linkcolor=black}
\spacingset{0.9}
\tableofcontents
\endgroup
\newpage
\begin{bibunit}[bibstyle]
\makeatletter
\let\sd@natlinkstart\hyper@natlinkstart\def\hyper@natlinkstart#1{\sd@natlinkstart{#1-app}}
\let\sd@natanchorstart\hyper@natanchorstart\def\hyper@natanchorstart#1{\sd@natanchorstart{#1-app}}
\makeatother
\spacingset{1.5}
\section{Rigorous formulation of the examples}
\label{app:examples}

\subsection{Penalized risk minimization}
\label{app:erm-game}

This subsection establishes the vector measure game representation of penalized risk minimization in \Cref{exp:erm-game} under the following assumption.

\begin{assumption}[Regularity of the loss for penalized risk minimization]
  \label{ass:erm-loss}
  The loss $\ell(z,\theta)$ is measurable in $z$ and convex and twice continuously differentiable in $\theta$, with $\ell(\cdot,\theta_0)$ integrable. For every $R>0$, there is an integrable function $M_R$ such that $\|\nabla_\theta\ell(z,\theta)\|_2\leq M_R(z)$ and $\|\nabla_\theta^2\ell(z,\theta)\|_{\mathrm{op}}\leq M_R(z)$ whenever $\|\theta-\theta_0\|_2\leq R$.
\end{assumption}

Under \Cref{ass:erm-loss}, we now specify the embedding space left open in \Cref{exp:erm-game}. There, $\Vsp$ is a Banach space of functions from a closed ball $\Theta\subset\mathbb R^d$ to $\mathbb R^d$. Specifically, we take $\Theta$ to be the closed ball of radius $r$ around $\theta_0$,
\begin{equation}
  \Theta=\bigl\{\theta\in\mathbb R^d:\ \|\theta-\theta_0\|_2\leq r\bigr\}
  \qquad\text{for a fixed}\quad
  r>\frac1\lambda\int_{\Zsp}\|\nabla_\theta\ell(z,\theta_0)\|_2\,d\mathbb P(z).
  \label{eq:erm-theta}
\end{equation}
We take $\Vsp=C^1(\Theta;\mathbb R^d)$, the space of continuous maps $\nu\colon\Theta\to\mathbb R^d$ that are continuously differentiable in the interior of $\Theta$ and whose derivative $\nu'(\theta)$ extends continuously to $\Theta$. It is a Banach space under the norm
\begin{equation}
  \|\nu\|_{C^1}=\sup_{\theta\in\Theta}\|\nu(\theta)\|_2+\sup_{\theta\in\Theta}\|\nu'(\theta)\|_{\mathrm{op}}.
\end{equation}
By \Cref{def:vector-measure-game}, the map $\rho=\mathcal E\circ\mathcal A^{\mathrm{PRM}}_\lambda$ of \Cref{exp:erm-game} need only be defined on an open set $\mathcal O\subseteq\Vsp$ that contains the closure of the range of $\boldsymbol\mu$. We take
\begin{equation}
  \mathcal O=\bigl\{\nu\in\Vsp:\ \|\nu(\theta_0)\|_2<r\,\kappa(\nu)\bigr\},
  \qquad\text{where}\quad
  \kappa(\nu)=\lambda+\inf_{\theta\neq\theta'\in\Theta}\frac{\langle\nu(\theta)-\nu(\theta'),\theta-\theta'\rangle}{\|\theta-\theta'\|_2^2}.
  \label{eq:erm-domain}
\end{equation}
Here $\kappa(\nu)$ is the strong monotonicity modulus on $\Theta$ of the map $F_\nu(\theta)=\nu(\theta)+\lambda(\theta-\theta_0)$. For the embedding $\nu=\boldsymbol\mu(\mathcal S)$ of a coalition $\mathcal S$, the map $F_\nu$ is the gradient of the penalized risk $\int_{\mathcal S}\ell(z,\theta)\,d\mathbb P(z)+\frac\lambda2\|\theta-\theta_0\|_2^2$ minimized in \eqref{eq:erm-fit}. Hence $\kappa(\boldsymbol\mu(\mathcal S))$ is the strong convexity constant of this penalized risk on $\Theta$.

\begin{proposition}[Penalized risk minimization as a vector measure game]
  \label{prop:erm-vector-measure-game}
  Under \Cref{ass:erm-loss}, the game $U$ of \Cref{exp:erm-game} is a vector measure game on $\Vsp$, with embedding $g(z)=\nabla_\theta\ell(z,\cdot)$ restricted to $\Theta$ and map $\rho=\mathcal E\circ\mathcal A^{\mathrm{PRM}}_\lambda$ on $\mathcal O$.
\end{proposition}

The proof of \Cref{prop:erm-vector-measure-game} relies on the following two lemmas: a special case of Pettis's measurability theorem, and a classical consequence of Brouwer's fixed point theorem.

\begin{lemma}[Pettis's measurability theorem; \citet{helmer1994pettis}]
  \label{lem:pettis}
  Let $\Vsp$ be a separable real Banach space, and let $\Gamma$ be a family of continuous linear maps $\varphi\colon\Vsp\to\mathbb R$ that separates points, that is, for all $\nu\neq\tilde\nu$ in $\Vsp$ some $\varphi\in\Gamma$ has $\varphi(\nu)\neq\varphi(\tilde\nu)$. If $g\colon\Zsp\to\Vsp$ is such that $z\mapsto\varphi(g(z))$ is measurable for every $\varphi\in\Gamma$, then $g$ is strongly measurable.
\end{lemma}

\begin{lemma}[{Zeros of outward-pointing vector fields; \citet[Chapter~II, Lemma~1.4]{temam1977navier}}]
  \label{lem:brouwer-zero}
  Let $B\subset\mathbb R^d$ be the closed ball of radius $s>0$ centred at $c\in\mathbb R^d$, and let $F\colon B\to\mathbb R^d$ be continuous with $\langle F(\theta),\theta-c\rangle>0$ whenever $\|\theta-c\|_2=s$. Then $F(\theta)=0$ for some $\theta$ in the interior of $B$.
\end{lemma}

\begin{proof}[Proof of \Cref{prop:erm-vector-measure-game}]
  By \Cref{def:vector-measure-game}, we must show that $\boldsymbol\mu$ is a vector measure on $\Vsp$, that $\mathcal O$ is open and contains the closure of the range of $\boldsymbol\mu$, and that $U(\mathcal S)=\rho(\boldsymbol\mu(\mathcal S))$ for every coalition $\mathcal S$. The proof proceeds in four steps. Step~1 shows that the fit $\theta_{\mathcal S}$ of every coalition $\mathcal S$ lies in the interior of $\Theta$, which justifies restricting the analysis to the compact set $\Theta$. Step~2 shows that $\boldsymbol\mu$ is a vector measure, and Step~3 that the learning map is well defined on $\mathcal O$. Step~4 combines these results to verify \Cref{def:vector-measure-game}.

  \emph{Step~1: every fit lies in the interior of $\Theta$.}
  Since $\ell(z,\cdot)$ is convex, its gradient is monotone, that is, $\langle\nabla_\theta\ell(z,\theta)-\nabla_\theta\ell(z,\theta'),\theta-\theta'\rangle\geq0$ for all $\theta,\theta'\in\mathbb R^d$. Integrating over $\mathcal S$ gives
  \begin{equation}
    \Bigl\langle\int_{\mathcal S}\bigl\{\nabla_\theta\ell(z,\theta)-\nabla_\theta\ell(z,\theta')\bigr\}\,d\mathbb P(z),\,\theta-\theta'\Bigr\rangle\geq0
    \qquad\text{for all }\theta,\theta'\in\mathbb R^d.
    \label{eq:erm-integrated-monotonicity}
  \end{equation}
  Taking $\theta=\theta_{\mathcal S}$ and $\theta'=\theta_0$ in \eqref{eq:erm-integrated-monotonicity} and substituting $\int_{\mathcal S}\nabla_\theta\ell(z,\theta_{\mathcal S})\,d\mathbb P(z)=-\lambda(\theta_{\mathcal S}-\theta_0)$ from \eqref{eq:erm-first-order}, we obtain
  \begin{equation*}
    \lambda\|\theta_{\mathcal S}-\theta_0\|_2^2\leq-\Bigl\langle\int_{\mathcal S}\nabla_\theta\ell(z,\theta_0)\,d\mathbb P(z),\,\theta_{\mathcal S}-\theta_0\Bigr\rangle\leq \|\theta_{\mathcal S}-\theta_0\|_2 \int_{\mathcal S}\|\nabla_\theta\ell(z,\theta_0)\|_2\,d\mathbb P(z).
  \end{equation*}
  The integral on the right is at most $\int_{\Zsp}\|\nabla_\theta\ell(z,\theta_0)\|_2\,d\mathbb P(z)$, which is less than $\lambda r$ by the choice of $r$ in \eqref{eq:erm-theta}. Hence $\|\theta_{\mathcal S}-\theta_0\|_2 < r$, so $\theta_{\mathcal S}$ lies in the interior of $\Theta$.

  \emph{Step~2: $\boldsymbol\mu$ is a vector measure.}
  For $\boldsymbol\mu(\mathcal S)=\int_{\mathcal S}g(z)\,d\mathbb P(z)$ to be a well-defined Bochner integral for every coalition $\mathcal S$, \Cref{def:vector-measure-game} requires $g$ to be strongly measurable with $\int_{\Zsp}\|g(z)\|_{C^1}\,d\mathbb P(z)<\infty$.

  For strong measurability, by \Cref{lem:pettis} it suffices to show that $\Vsp$ is separable and that $z\mapsto\varphi(g(z))$ is measurable for every $\varphi$ in some family $\Gamma$ of continuous linear maps $\varphi\colon\Vsp\to\mathbb R$ that separates points. The space $\Vsp$ is separable, because $\nu\mapsto(\nu,\nu')$ embeds it isometrically in the separable space $C(\Theta;\mathbb R^d)\times C(\Theta;\mathbb R^{d\times d})$. We take $\Gamma$ to be the family of coordinate evaluations $\nu\mapsto\nu(\theta)_i$ for $\theta\in\Theta$ and $1\leq i\leq d$. These are continuous linear maps, and they separate the points of $\Vsp$. Applied to $g(z)$, they return the partial derivatives $\partial\ell(z,\theta)/\partial\theta_i$, which are measurable in $z$ under \Cref{ass:erm-loss}. \Cref{lem:pettis} therefore shows that $g$ is strongly measurable.

  For integrability, every $\theta\in\Theta$ satisfies $\|\theta-\theta_0\|_2\leq r$, so \Cref{ass:erm-loss} with $R=r$ gives
  \begin{equation*}
    \|g(z)\|_{C^1}=\sup_{\theta\in\Theta}\|\nabla_\theta\ell(z,\theta)\|_2+\sup_{\theta\in\Theta}\|\nabla_\theta^2\ell(z,\theta)\|_{\mathrm{op}}\leq2M_r(z).
  \end{equation*}
  Since $M_r$ is integrable, so is $z\mapsto\|g(z)\|_{C^1}$. Moreover, for every coalition $\mathcal S$ and every $\theta\in\Theta$, we have the identities
  \begin{equation}
    \boldsymbol\mu(\mathcal S)(\theta)=\int_{\mathcal S}\nabla_\theta\ell(z,\theta)\,d\mathbb P(z)
    \qquad\text{and}\qquad
    \boldsymbol\mu(\mathcal S)'(\theta)=\int_{\mathcal S}\nabla_\theta^2\ell(z,\theta)\,d\mathbb P(z).
    \label{eq:erm-evaluation}
  \end{equation}
  In words, the embedding $\boldsymbol\mu(\mathcal S)$ evaluated at $\theta$ is the integrated gradient of the loss over $\mathcal S$, and its derivative at $\theta$ is the integrated Hessian. These identities hold because the evaluations $\nu\mapsto\nu(\theta)$ and $\nu\mapsto\nu'(\theta)$ are continuous linear maps on $\Vsp$, and such maps commute with the Bochner integral.

  \emph{Step~3: the learning map is well defined on $\mathcal O$.}
  Fix $\nu\in\mathcal O$. We show that $F_\nu$ has exactly one zero in $\Theta$ and that this zero lies in the interior of $\Theta$. The defining condition $0\leq\|\nu(\theta_0)\|_2<r\kappa(\nu)$ of $\mathcal O$ forces $\kappa(\nu)>0$. Since $F_\nu(\theta)-F_\nu(\theta')=\nu(\theta)-\nu(\theta')+\lambda(\theta-\theta')$, the definition of $\kappa(\nu)$ gives
  \begin{equation}
    \bigl\langle F_\nu(\theta)-F_\nu(\theta'),\theta-\theta'\bigr\rangle\geq\kappa(\nu)\|\theta-\theta'\|_2^2
    \qquad\text{for all }\theta,\theta'\in\Theta.
    \label{eq:erm-strong-monotonicity}
  \end{equation}
  For uniqueness, if $\theta$ and $\theta'$ are both zeros of $F_\nu$, the left-hand side of \eqref{eq:erm-strong-monotonicity} vanishes, and $\kappa(\nu)>0$ forces $\theta=\theta'$. For existence, let $\theta$ lie on the boundary of $\Theta$, so that $\|\theta-\theta_0\|_2=r$. Taking $\theta'=\theta_0$ in \eqref{eq:erm-strong-monotonicity}, and using $F_\nu(\theta_0)=\nu(\theta_0)$ and the Cauchy--Schwarz inequality, we obtain
  \begin{equation*}
    \langle F_\nu(\theta),\theta-\theta_0\rangle\geq\kappa(\nu)r^2-\|\nu(\theta_0)\|_2r=r\bigl(r\kappa(\nu)-\|\nu(\theta_0)\|_2\bigr)>0,
  \end{equation*}
  where the last inequality is again the defining condition of $\mathcal O$. Thus the continuous map $F_\nu$ points outward on the boundary of $\Theta$, and \Cref{lem:brouwer-zero}, applied with $c=\theta_0$ and $s=r$, yields a zero in the interior of $\Theta$. Hence, for every $\nu\in\mathcal O$, the solution $\mathcal A^{\mathrm{PRM}}_\lambda(\nu)$ of $\nu(\theta)+\lambda(\theta-\theta_0)=0$ in $\Theta$ is well defined and lies in the interior of $\Theta$.

  \emph{Step~4: the conditions of \Cref{def:vector-measure-game} hold.}
  First, $\mathcal O$ is open, because $\nu\mapsto\|\nu(\theta_0)\|_2$ is continuous on $\Vsp$ and $\kappa$ is $1$-Lipschitz with respect to $\|\cdot\|_{C^1}$.

  Next, we show that $\mathcal O$ contains the closure of the range of $\boldsymbol\mu$. Consider the closed set
  \begin{equation}
    \mathcal M=\Bigl\{\nu\in\Vsp:\
    \begin{aligned}[t]
      &\langle\nu(\theta)-\nu(\theta'),\theta-\theta'\rangle\geq0\ \text{for all }\theta,\theta'\in\Theta,\ \text{and}\\
      &\|\nu(\theta_0)\|_2\leq\int_{\Zsp}\|\nabla_\theta\ell(z,\theta_0)\|_2\,d\mathbb P(z)\Bigr\}.
    \end{aligned}
    \label{eq:erm-monotone-set}
  \end{equation}
  By \eqref{eq:erm-integrated-monotonicity} and \eqref{eq:erm-evaluation}, the range of $\boldsymbol\mu$ lies in $\mathcal M$, and hence so does its closure. Moreover, $\mathcal M\subseteq\mathcal O$. This is because every $\nu\in\mathcal M$ satisfies $\kappa(\nu)\geq\lambda$ and therefore, by the choice of $r$ in \eqref{eq:erm-theta},
  \begin{equation*}
    \|\nu(\theta_0)\|_2\leq\int_{\Zsp}\|\nabla_\theta\ell(z,\theta_0)\|_2\,d\mathbb P(z)<\lambda r\leq r\kappa(\nu).
  \end{equation*}

  Finally, we show that $U=\rho\circ\boldsymbol\mu$. Fix a coalition $\mathcal S$. By Step~1, $\theta_{\mathcal S}\in\Theta$, and by \eqref{eq:erm-evaluation} and \eqref{eq:erm-first-order},
  \begin{equation*}
    F_{\boldsymbol\mu(\mathcal S)}(\theta_{\mathcal S})=\int_{\mathcal S}\nabla_\theta\ell(z,\theta_{\mathcal S})\,d\mathbb P(z)+\lambda(\theta_{\mathcal S}-\theta_0)=0.
  \end{equation*}
  Since $\boldsymbol\mu(\mathcal S)\in\mathcal O$, Step~3 shows that $\theta_{\mathcal S}$ is the unique zero of $F_{\boldsymbol\mu(\mathcal S)}$ in $\Theta$, that is, $\theta_{\mathcal S}=\mathcal A^{\mathrm{PRM}}_\lambda(\boldsymbol\mu(\mathcal S))$. Therefore $U(\mathcal S)=\mathcal E(\theta_{\mathcal S})=\rho(\boldsymbol\mu(\mathcal S))$.
\end{proof}

\subsection{Gradient flow}
\label{app:flow-game}

This subsection establishes the vector measure game representation of gradient flow in \Cref{exp:gradient-flow-game} under the following assumption, which replaces the convexity of the loss in \Cref{ass:erm-loss} by a lower bound.

\begin{assumption}[Regularity of the loss for gradient flow]
  \label{ass:flow-loss}
  The loss $\ell(z,\theta)$ is measurable in $z$ and twice continuously differentiable in $\theta$, with $\ell(\cdot,\theta_0)$ integrable and $\ell(z,\theta)\geq b(z)$ for all $z$ and $\theta$, for some integrable function $b$. For every $R>0$, there is an integrable function $M_R$ such that $\|\nabla_\theta\ell(z,\theta)\|_2\leq M_R(z)$ and $\|\nabla_\theta^2\ell(z,\theta)\|_{\mathrm{op}}\leq M_R(z)$ whenever $\|\theta-\theta_0\|_2\leq R$.
\end{assumption}

In the rest of this subsection, we assume without loss of generality that $b=0$, that is, that $\ell(z,\theta)$ is nonnegative. Indeed, replacing $\ell(z,\theta)$ by $\ell(z,\theta)-b(z)$ changes neither $\nabla_\theta\ell$ nor the flow \eqref{eq:coalition-gradient-flow}, and hence neither the game nor its Shapley density.

Under \Cref{ass:flow-loss}, we now specify the embedding space left open in \Cref{exp:gradient-flow-game}. As in \Cref{app:erm-game}, we take $\Vsp=C^1(\Theta;\mathbb R^d)$ with the norm $\|\cdot\|_{C^1}$, but now $\Theta$ is the closed ball
\begin{equation}
  \Theta=\bigl\{\theta\in\mathbb R^d:\ \|\theta-\theta_0\|_2\leq r\bigr\}
  \qquad\text{for a fixed}\quad
  r>\Bigl(T\int_{\Zsp}\ell(z,\theta_0)\,d\mathbb P(z)\Bigr)^{1/2}.
  \label{eq:flow-theta}
\end{equation}
By \Cref{def:vector-measure-game}, the map $\rho=\mathcal E\circ\mathcal A^{\mathrm{GF}}_T$ of \Cref{exp:gradient-flow-game} need only be defined on an open set $\mathcal O\subseteq\Vsp$ that contains the closure of the range of $\boldsymbol\mu$. For $\nu\in\Vsp$, we consider the analogue of the flow \eqref{eq:coalition-gradient-flow} in which the coalition gradient is replaced by $\nu$,
\begin{equation}
  \frac{d\vartheta(\tau)}{d\tau}=-\nu\bigl(\vartheta(\tau)\bigr),
  \qquad\vartheta(0)=\theta_0,
  \qquad0\leq\tau\leq T.
  \label{eq:flow-learning-map}
\end{equation}
We take
\begin{equation}
  \mathcal O=\Bigl\{\nu\in\Vsp:\ \text{\eqref{eq:flow-learning-map} has a solution $\vartheta$ with $\|\vartheta(\tau)-\theta_0\|_2<r$ for all $\tau\in[0,T]$}\Bigr\}.
  \label{eq:flow-domain}
\end{equation}
The following proposition shows that, under \Cref{ass:flow-loss}, the gradient flow \eqref{eq:coalition-gradient-flow} is well defined for every coalition and that, with these choices of $\Vsp$ and $\mathcal O$, the game of \Cref{exp:gradient-flow-game} is a vector measure game.

\begin{proposition}[Gradient flow as a vector measure game]
  \label{prop:flow-vector-measure-game}
  Under \Cref{ass:flow-loss}, equation \eqref{eq:coalition-gradient-flow} has a unique solution on $[0,T]$ for every coalition $\mathcal S$, and the game $U$ of \Cref{exp:gradient-flow-game} is a vector measure game on $\Vsp$, with embedding $g(z)=\nabla_\theta\ell(z,\cdot)$ restricted to $\Theta$ and map $\rho=\mathcal E\circ\mathcal A^{\mathrm{GF}}_T$ on $\mathcal O$.
\end{proposition}

The proofs of \Cref{prop:flow-vector-measure-game,prop:flow-density} rely on the following form of the Picard--Lindel\"of theorem.

\begin{lemma}[{Picard--Lindel\"of theorem; \citet[Theorem~2.5 and Corollary~2.6]{teschl2012ordinary}}]
  \label{lem:picard-lindelof}
  Let $T>0$, and let $F\colon[0,T]\times\mathbb R^d\to\mathbb R^d$ be continuous. Suppose that there is a constant $L$ such that $\|F(t,x)-F(t,y)\|_2\leq L\|x-y\|_2$ for all $t\in[0,T]$ and $x,y\in\mathbb R^d$. Then, for every $x_0\in\mathbb R^d$, the equation $dx(t)/dt=F(t,x(t))$ with $x(0)=x_0$ has a unique solution on $[0,T]$.
\end{lemma}

\begin{proof}[Proof of \Cref{prop:flow-vector-measure-game}]
  The proof proceeds in three steps. Step~1 shows that the gradient flow \eqref{eq:coalition-gradient-flow} of every coalition $\mathcal S$ has a unique solution $\theta_{\mathcal S}$ on $[0,T]$ that stays in the interior of $\Theta$, which justifies restricting the analysis to the compact set $\Theta$. Step~2 shows that $\rho$ is well defined on $\mathcal O$ and verifies that $\mathcal O$ is an open subset of $\Vsp=C^1(\Theta;\mathbb R^d)$. Step~3 combines these results to verify \Cref{def:vector-measure-game}.

  \emph{Step~1: every coalition trajectory is unique and stays in the interior of $\Theta$.}
  Fix a coalition $\mathcal S$. Let $L_{\mathcal S}(\theta)=\int_{\mathcal S}\ell(z,\theta)\,d\mathbb P(z)$ be its risk, and let $F_{\mathcal S}(\theta)=\int_{\mathcal S}\nabla_\theta\ell(z,\theta)\,d\mathbb P(z)$ be its gradient. In this notation, the gradient flow \eqref{eq:coalition-gradient-flow} reads
  \begin{equation}
    \frac{d\theta(\tau)}{d\tau}=-F_{\mathcal S}\bigl(\theta(\tau)\bigr),
    \qquad\theta(0)=\theta_0,
    \qquad0\leq\tau\leq T.
    \label{eq:flow-coalition}
  \end{equation}
  To establish the claims of Step~1, we consider the flow obtained by composing $F_{\mathcal S}$ with the projection $\pi$ onto $\Theta$,
  \begin{equation}
    \frac{d\tilde\theta(\tau)}{d\tau}=-F_{\mathcal S}\bigl(\pi(\tilde\theta(\tau))\bigr),
    \qquad\tilde\theta(0)=\theta_0,
    \qquad0\leq\tau\leq T,
    \label{eq:flow-extended}
  \end{equation}
  where $\pi$ maps each $\theta\in\mathbb R^d$ to its nearest point in $\Theta$. That is, $\pi(\theta)=\theta$ for $\theta\in\Theta$ and $\pi(\theta)=\theta_0+r(\theta-\theta_0)/\|\theta-\theta_0\|_2$ otherwise. The vector field $F_{\mathcal S}\circ\pi$ of this flow is Lipschitz on all of $\mathbb R^d$. Indeed, all $\theta_1,\theta_2\in\Theta$ satisfy
  \begin{align*}
    \|F_{\mathcal S}(\theta_1)-F_{\mathcal S}(\theta_2)\|_2
    &\leq\int_{\mathcal S}\|\nabla_\theta\ell(z,\theta_1)-\nabla_\theta\ell(z,\theta_2)\|_2\,d\mathbb P(z)\\
    &\leq\int_{\mathcal S}\sup_{\theta\in\Theta}\|\nabla_\theta^2\ell(z,\theta)\|_{\mathrm{op}}\,d\mathbb P(z)\,\|\theta_1-\theta_2\|_2
    \leq\Bigl(\int_{\Zsp}M_r\,d\mathbb P\Bigr)\|\theta_1-\theta_2\|_2.
  \end{align*}
  Since $\pi$ is $1$-Lipschitz, $F_{\mathcal S}\circ\pi$ is Lipschitz on $\mathbb R^d$ with the same constant. \Cref{lem:picard-lindelof} therefore shows that \eqref{eq:flow-extended} has a unique solution $\tilde\theta$ on $[0,T]$.

  Next, we show that $\tilde\theta$ stays in the interior of $\Theta$, and that every solution of \eqref{eq:flow-coalition} on $[0,T]$ coincides with $\tilde\theta$. Together, these two facts show that \eqref{eq:flow-coalition} has a unique solution $\theta_{\mathcal S}=\tilde\theta$ on $[0,T]$, which stays in the interior of $\Theta$.

  We prove both facts by contradiction. Let $\gamma$ be either the solution $\tilde\theta$ of \eqref{eq:flow-extended} or a solution $\theta$ of \eqref{eq:flow-coalition} on $[0,T]$. Suppose that $\gamma$ reaches the boundary of $\Theta$, and let $\tau^\ast$ be the first time at which it does. On $[0,\tau^\ast]$, $\gamma$ lies in $\Theta$, where $F_{\mathcal S}\circ\pi=F_{\mathcal S}$, so $\gamma$ solves \eqref{eq:flow-coalition} there. However, for every $\tau\in[0,\tau^\ast]$,
  \begin{equation}
    \|\gamma(\tau)-\theta_0\|_2^2\leq\tau\int_0^\tau\Bigl\|\frac{d\gamma(s)}{ds}\Bigr\|_2^2\,ds=\tau\bigl\{L_{\mathcal S}(\theta_0)-L_{\mathcal S}(\gamma(\tau))\bigr\}\leq T\int_{\Zsp}\ell(z,\theta_0)\,d\mathbb P(z)<r^2,
    \label{eq:flow-energy}
  \end{equation}
  where the first inequality is the Cauchy--Schwarz inequality, the equality holds because $dL_{\mathcal S}(\gamma(\tau))/d\tau=\langle F_{\mathcal S}(\gamma(\tau)),d\gamma(\tau)/d\tau\rangle=-\|d\gamma(\tau)/d\tau\|_2^2$ along \eqref{eq:flow-coalition}, and the remaining inequalities use $\ell\geq0$ and the choice of $r$ in \eqref{eq:flow-theta}. At $\tau=\tau^\ast$, this contradicts $\|\gamma(\tau^\ast)-\theta_0\|_2=r$. Therefore, $\gamma$ stays in the interior of $\Theta$, where \eqref{eq:flow-coalition} and \eqref{eq:flow-extended} coincide, so $\gamma$ solves both on $[0,T]$ and equals $\tilde\theta$ by \Cref{lem:picard-lindelof}. Taking $\gamma=\tilde\theta$ gives the first fact, and taking $\gamma=\theta$ gives the second.

  Every coalition trajectory is therefore unique and stays in the interior of $\Theta$, which justifies restricting the analysis to $\Theta$. As in Step~2 of the proof of \Cref{prop:erm-vector-measure-game}, $g$ is strongly measurable and Bochner integrable in $\Vsp=C^1(\Theta;\mathbb R^d)$. Hence $\boldsymbol\mu$ is a vector measure on $\Vsp$, and in particular $\boldsymbol\mu(\mathcal S)=F_{\mathcal S}$ on $\Theta$.

  \emph{Step~2: the map $\rho$ is well defined on $\mathcal O$, and $\mathcal O$ is open.}
  Fix $\nu\in\Vsp$. It is defined only on $\Theta$, so we extend it to $\mathbb R^d$ by $\nu\circ\pi$, with $\pi$ as in Step~1. Since $\Theta$ is convex and $\pi$ is $1$-Lipschitz, $\nu\circ\pi$ is Lipschitz on $\mathbb R^d$ with constant $\beta(\nu)=\sup_{\theta\in\Theta}\|\nu'(\theta)\|_{\mathrm{op}}$. By \Cref{lem:picard-lindelof}, the flow
  \begin{equation}
    \frac{d\tilde\vartheta_\nu(\tau)}{d\tau}=-\nu\bigl(\pi(\tilde\vartheta_\nu(\tau))\bigr),
    \qquad\tilde\vartheta_\nu(0)=\theta_0,
    \qquad0\leq\tau\leq T,
    \label{eq:flow-extended-nu}
  \end{equation}
  has a unique solution $\tilde\vartheta_\nu$ on $[0,T]$. Let $D(\nu)=\max_{0\leq\tau\leq T}\|\tilde\vartheta_\nu(\tau)-\theta_0\|_2$ be the largest distance that this solution travels from $\theta_0$, and let $\tilde{\mathcal O}=\{\nu\in\Vsp:D(\nu)<r\}$. We next show that $\mathcal O=\tilde{\mathcal O}$, that $\rho$ is well defined on this set, and that it is open.

  To see that $\mathcal O=\tilde{\mathcal O}$, let $\nu\in\mathcal O$. By \eqref{eq:flow-domain}, equation \eqref{eq:flow-learning-map} has a solution $\vartheta$ with $\|\vartheta(\tau)-\theta_0\|_2<r$ for all $\tau\in[0,T]$. Since $\nu\circ\pi=\nu$ on $\Theta$, $\vartheta$ also solves \eqref{eq:flow-extended-nu}, so $\vartheta=\tilde\vartheta_\nu$ by \Cref{lem:picard-lindelof}. Hence $D(\nu)<r$ and $\nu\in\tilde{\mathcal O}$, which shows that $\mathcal O\subseteq\tilde{\mathcal O}$. Conversely, let $\nu\in\tilde{\mathcal O}$. Then $\tilde\vartheta_\nu$ stays in the interior of $\Theta$, where \eqref{eq:flow-extended-nu} coincides with \eqref{eq:flow-learning-map}, so $\tilde\vartheta_\nu$ solves \eqref{eq:flow-learning-map} and $\nu\in\mathcal O$. Therefore $\mathcal O=\tilde{\mathcal O}$. For well-definedness, note that any solution of \eqref{eq:flow-learning-map} takes values in $\Theta$, the domain of $\nu$, so the same argument shows that it solves \eqref{eq:flow-extended-nu} and equals $\tilde\vartheta_\nu$. Thus, for $\nu\in\mathcal O$, equation \eqref{eq:flow-learning-map} has the unique solution $\tilde\vartheta_\nu$, and $\mathcal A^{\mathrm{GF}}_T(\nu)=\tilde\vartheta_\nu(T)$ and $\rho(\nu)=\mathcal E(\tilde\vartheta_\nu(T))$ are well defined.

  To show that $\tilde{\mathcal O}$, and hence $\mathcal O$, is open, it suffices to show that $D$ is continuous on $\Vsp$. Let $\nu_1,\nu_2\in\Vsp$. Since $\|\nu_2(\pi(\theta))-\nu_1(\pi(\theta))\|_2\leq\|\nu_2-\nu_1\|_{C^1}$ and $\pi$ is $1$-Lipschitz, the triangle inequality gives, for all $\theta,\theta'\in\mathbb R^d$,
  \begin{equation*}
    \|\nu_2(\pi(\theta))-\nu_1(\pi(\theta'))\|_2\leq\|\nu_2-\nu_1\|_{C^1}+\beta(\nu_1)\|\theta-\theta'\|_2.
  \end{equation*}
  Applying this bound to the integral forms of \eqref{eq:flow-extended-nu} for $\nu_1$ and for $\nu_2$ gives
  \begin{equation*}
    \|\tilde\vartheta_{\nu_2}(\tau)-\tilde\vartheta_{\nu_1}(\tau)\|_2\leq\tau\|\nu_2-\nu_1\|_{C^1}+\beta(\nu_1)\int_0^\tau\|\tilde\vartheta_{\nu_2}(s)-\tilde\vartheta_{\nu_1}(s)\|_2\,ds
    \qquad\text{for }\tau\in[0,T],
  \end{equation*}
  and Gr\"onwall's inequality gives
  \begin{equation}
    \max_{0\leq\tau\leq T}\|\tilde\vartheta_{\nu_2}(\tau)-\tilde\vartheta_{\nu_1}(\tau)\|_2\leq Te^{\beta(\nu_1)T}\|\nu_2-\nu_1\|_{C^1}.
    \label{eq:flow-continuity}
  \end{equation}
  Hence $\lvert D(\nu_2)-D(\nu_1)\rvert\leq Te^{\beta(\nu_1)T}\|\nu_2-\nu_1\|_{C^1}$, so $D$ is continuous, and $\mathcal O=\tilde{\mathcal O}$ is open.

  \emph{Step~3: the conditions of \Cref{def:vector-measure-game} hold.}
  Steps~1 and~2 show that $\boldsymbol\mu$ is a vector measure on $\Vsp$ and that $\mathcal O$ is open. It remains to show that $U(\mathcal S)=\rho(\boldsymbol\mu(\mathcal S))$ for every coalition $\mathcal S$ and that $\mathcal O$ contains the closure of the range of $\boldsymbol\mu$.

  Fix a coalition $\mathcal S$. By Step~1, $\theta_{\mathcal S}$ solves \eqref{eq:flow-coalition} and stays in the interior of $\Theta$, where $\boldsymbol\mu(\mathcal S)=F_{\mathcal S}$. Hence $\theta_{\mathcal S}$ solves \eqref{eq:flow-learning-map} with $\nu=\boldsymbol\mu(\mathcal S)$ and satisfies the condition in \eqref{eq:flow-domain}, so $\boldsymbol\mu(\mathcal S)\in\mathcal O$. By Step~2, $\theta_{\mathcal S}=\tilde\vartheta_{\boldsymbol\mu(\mathcal S)}$, and therefore
  \begin{equation*}
    U(\mathcal S)=\mathcal E(\theta_{\mathcal S}(T))=\mathcal E\bigl(\mathcal A^{\mathrm{GF}}_T(\boldsymbol\mu(\mathcal S))\bigr)=\rho(\boldsymbol\mu(\mathcal S)).
  \end{equation*}

  For the closure, since $\theta_{\mathcal S}$ solves \eqref{eq:flow-coalition} and stays in $\Theta$ on $[0,T]$, the bound \eqref{eq:flow-energy} holds with $\gamma=\theta_{\mathcal S}$ and $\tau^\ast=T$. It gives $D(\boldsymbol\mu(\mathcal S))^2\leq T\int_{\Zsp}\ell(z,\theta_0)\,d\mathbb P(z)$ for every coalition $\mathcal S$. Since $D$ is continuous, the same bound holds on the closure of the range of $\boldsymbol\mu$. This bound is less than $r^2$ by the choice of $r$ in \eqref{eq:flow-theta}, so $D<r$ on the closure, which therefore lies in $\tilde{\mathcal O}=\mathcal O$.
\end{proof}

\section{Shapley densities of the examples}
\label{app:example-densities}

This section proves \Cref{prop:erm-density,prop:flow-density}. By \Cref{def:shapley-density}, the Shapley density is well defined when $\rho$ is continuously differentiable on an open set containing the segment $\{t\boldsymbol\mu(\Zsp):0\leq t\leq1\}$. For both examples, we show that $\rho$ is continuously differentiable on the set $\mathcal O$ constructed in \Cref{app:examples} and that $\mathcal O$ contains this segment. We then compute the derivative $D\rho(t\boldsymbol\mu(\Zsp))[g(z)]$ in \eqref{eq:shapley-density-vmg}.

\subsection{Penalized risk minimization}
\label{app:erm-density}

The proof of \Cref{prop:erm-density} relies on the following form of the implicit function theorem, in which the parameter ranges over a Banach space.

\begin{lemma}[{Implicit function theorem; \citet[Theorems~8.9.1 and~10.2.1]{dieudonne1960foundations}}]
  \label{lem:implicit-function}
  Let $\Vsp$ be a real Banach space, let $A\subseteq\Vsp\times\mathbb R^d$ be open, and let $\Psi\colon A\to\mathbb R^d$ be continuous. Suppose that, at every $(\nu,\theta)\in A$, the map $\Psi(\cdot,\theta)$ is Fr\'echet differentiable at $\nu$ and the map $\Psi(\nu,\cdot)$ is differentiable at $\theta$. Denote these two partial derivatives by $D_\nu\Psi(\nu,\theta)$ and $D_\theta\Psi(\nu,\theta)$, and suppose that both are continuous on $A$. Let $(\nu^\ast,\theta^\ast)\in A$ be a point at which $\Psi(\nu^\ast,\theta^\ast)=0$ and $D_\theta\Psi(\nu^\ast,\theta^\ast)$ is invertible. Then there exist an open neighborhood $\mathcal N$ of $\nu^\ast$ and a continuously differentiable map $\varphi\colon\mathcal N\to\mathbb R^d$ such that $\varphi(\nu^\ast)=\theta^\ast$ and, for every $\nu\in\mathcal N$, $(\nu,\varphi(\nu))\in A$ and $\Psi(\nu,\varphi(\nu))=0$. The derivative of $\varphi$ at $\nu\in\mathcal N$ is given by
  \[
    D\varphi(\nu)[h]=-\bigl\{D_\theta\Psi\bigl(\nu,\varphi(\nu)\bigr)\bigr\}^{-1}D_\nu\Psi\bigl(\nu,\varphi(\nu)\bigr)[h],\qquad h\in\Vsp.
  \]
\end{lemma}

\begin{proof}[Proof of \Cref{prop:erm-density}]
  Under \Cref{ass:learning-regularity}(i), \Cref{ass:erm-loss} holds and $\mathcal E$ is continuously differentiable. By \Cref{prop:erm-vector-measure-game}, $U=\rho\circ\boldsymbol\mu$ is a vector measure game on $\Vsp=C^1(\Theta;\mathbb R^d)$, with $\rho=\mathcal E\circ\mathcal A^{\mathrm{PRM}}_\lambda$ on $\mathcal O$. The proof proceeds in two steps. Step~1 shows that $\rho$ is continuously differentiable on $\mathcal O$. Step~2 shows that $\mathcal O$ contains the segment and computes the Shapley density.

  \emph{Step~1: the map $\rho$ is continuously differentiable on $\mathcal O$.}
  We first show that the learning map $\mathcal A^{\mathrm{PRM}}_\lambda$ is continuously Fr\'echet differentiable on $\mathcal O$. For each $\nu\in\mathcal O$, $\mathcal A^{\mathrm{PRM}}_\lambda(\nu)$ is the unique solution in $\Theta$ of $\nu(\theta)+\lambda(\theta-\theta_0)=0$, and we obtain the differentiability of this map from \Cref{lem:implicit-function}. Specifically, let $\Theta^\circ$ be the interior of $\Theta$, and consider the map $\Psi\colon\Vsp\times\Theta^\circ\to\mathbb R^d$ defined by $\Psi(\nu,\theta)=\nu(\theta)+\lambda(\theta-\theta_0)$. For $h\in\Vsp$ and $u\in\mathbb R^d$,
  \begin{align*}
    \Psi(\nu+h,\theta)-\Psi(\nu,\theta)&=h(\theta),\\
    \Psi(\nu,\theta+u)-\Psi(\nu,\theta)&=\bigl\{\nu'(\theta)+\lambda I\bigr\}u+o(\|u\|_2)\qquad\text{as }u\to0.
  \end{align*}
  Hence the partial derivatives of $\Psi$ are $D_\nu\Psi(\nu,\theta)[h]=h(\theta)$ and $D_\theta\Psi(\nu,\theta)=\nu'(\theta)+\lambda I$. The map $\Psi$ and both of its partial derivatives are continuous in $(\nu,\theta)$, because $\|h(\tilde\theta)-h(\theta)\|_2\leq\|h\|_{C^1}\|\tilde\theta-\theta\|_2$ and $\|\tilde\nu'(\tilde\theta)-\nu'(\theta)\|_{\mathrm{op}}\leq\|\tilde\nu-\nu\|_{C^1}+\|\nu'(\tilde\theta)-\nu'(\theta)\|_{\mathrm{op}}$.

  Now fix $\nu\in\mathcal O$ and let $\theta=\mathcal A^{\mathrm{PRM}}_\lambda(\nu)$, which lies in $\Theta^\circ$. We show that $D_\theta\Psi(\nu,\theta)=\nu'(\theta)+\lambda I$ is invertible. By the definitions of $\kappa(\nu)$ and $\mathcal O$ in \eqref{eq:erm-domain}, all $\theta_1\neq\theta_2$ in $\Theta$ satisfy
  \[
    \frac{\langle\nu(\theta_1)-\nu(\theta_2),\theta_1-\theta_2\rangle}{\|\theta_1-\theta_2\|_2^2}+\lambda\geq\kappa(\nu)>0.
  \]
  Taking $\theta_1=\theta$ and $\theta_2=\theta+sv$ for nonzero $v\in\mathbb R^d$, and letting $s\to0$, gives $v^\top\{\nu'(\theta)+\lambda I\}v\geq\kappa(\nu)\|v\|_2^2$. Hence $\nu'(\theta)+\lambda I$ is invertible.

  \Cref{lem:implicit-function} then gives an open neighborhood $\mathcal N$ of $\nu$, which we may take inside $\mathcal O$, and a continuously differentiable map $\varphi\colon\mathcal N\to\Theta^\circ$ with $\Psi(\tilde\nu,\varphi(\tilde\nu))=0$ for every $\tilde\nu\in\mathcal N$. Because the solution in $\Theta$ is unique, $\varphi=\mathcal A^{\mathrm{PRM}}_\lambda$ on $\mathcal N$. Hence $\mathcal A^{\mathrm{PRM}}_\lambda$ is continuously differentiable on $\mathcal O$, and the derivative formula in \Cref{lem:implicit-function} gives
  \begin{equation}
    D\mathcal A^{\mathrm{PRM}}_\lambda(\nu)[h]=-\bigl\{\nu'(\theta)+\lambda I\bigr\}^{-1}h(\theta),
    \qquad\theta=\mathcal A^{\mathrm{PRM}}_\lambda(\nu).
    \label{eq:erm-learning-map-derivative}
  \end{equation}
  By the chain rule, $\rho=\mathcal E\circ\mathcal A^{\mathrm{PRM}}_\lambda$ is also continuously differentiable on $\mathcal O$.

  \emph{Step~2: $\mathcal O$ contains the segment $t\boldsymbol\mu(\Zsp)$ for $t\in[0,1]$.}
  Let $t\in[0,1]$. We verify the defining condition $\|\nu(\theta_0)\|_2<r\kappa(\nu)$ of $\mathcal O$ in \eqref{eq:erm-domain} for $\nu=t\boldsymbol\mu(\Zsp)$ by bounding each side. For the left-hand side, \eqref{eq:erm-evaluation} gives $\boldsymbol\mu(\Zsp)(\theta_0)=\int_{\Zsp}\nabla_\theta\ell(z,\theta_0)\,d\mathbb P(z)$. Since $t\leq1$, the choice of $r$ in \eqref{eq:erm-theta} then gives
  \[
    \|t\boldsymbol\mu(\Zsp)(\theta_0)\|_2\leq\int_{\Zsp}\|\nabla_\theta\ell(z,\theta_0)\|_2\,d\mathbb P(z)<\lambda r.
  \]
  For the right-hand side, the convexity of $\ell(z,\cdot)$ makes its gradient monotone. Integrating over $\Zsp$ gives $\langle t\boldsymbol\mu(\Zsp)(\theta_1)-t\boldsymbol\mu(\Zsp)(\theta_2),\theta_1-\theta_2\rangle\geq0$ for all $\theta_1,\theta_2\in\Theta$, so $\kappa(t\boldsymbol\mu(\Zsp))\geq\lambda$. Hence $\|t\boldsymbol\mu(\Zsp)(\theta_0)\|_2<\lambda r\leq r\kappa(t\boldsymbol\mu(\Zsp))$, that is, $t\boldsymbol\mu(\Zsp)\in\mathcal O$. The segment therefore lies in the open set $\mathcal O$, on which $\rho$ is continuously differentiable by Step~1, so the Shapley density is well defined.

  To compute it, fix $t\in[0,1]$ and let $\theta_t=\mathcal A^{\mathrm{PRM}}_\lambda(t\boldsymbol\mu(\Zsp))$. This is the penalized fit $\theta_t$ of \Cref{prop:erm-density}. By \eqref{eq:erm-evaluation}, the derivative of $t\boldsymbol\mu(\Zsp)$ at $\theta_t$ is $t\int_{\Zsp}\nabla_\theta^2\ell(z,\theta_t)\,d\mathbb P(z)=tH_t$, and $g(z)$ evaluated at $\theta_t$ is $\nabla_\theta\ell(z,\theta_t)$. The chain rule and \eqref{eq:erm-learning-map-derivative}, with $\nu=t\boldsymbol\mu(\Zsp)$ and $h=g(z)$, therefore give
  \begin{equation*}
    D\rho\bigl(t\boldsymbol\mu(\Zsp)\bigr)[g(z)]
    =-\nabla\mathcal E(\theta_t)^\top\bigl(tH_t+\lambda I\bigr)^{-1}\nabla_\theta\ell(z,\theta_t).
  \end{equation*}
  Integrating over $t\in[0,1]$ gives \eqref{eq:erm-density}.
\end{proof}

\subsection{Gradient flow}
\label{app:flow-density}

\begin{proof}[Proof of \Cref{prop:flow-density}]
  Under \Cref{ass:learning-regularity}(ii), \Cref{ass:flow-loss} holds and $\mathcal E$ is continuously differentiable. By \Cref{prop:flow-vector-measure-game}, $U=\rho\circ\boldsymbol\mu$ is a vector measure game on $\Vsp$, with $\rho=\mathcal E\circ\mathcal A^{\mathrm{GF}}_T$ on $\mathcal O$. In particular, for each $\nu\in\mathcal O$, equation \eqref{eq:flow-learning-map} has a unique solution, which we denote by $\vartheta_\nu$, so that $\mathcal A^{\mathrm{GF}}_T(\nu)=\vartheta_\nu(T)$. By the definition \eqref{eq:flow-domain} of $\mathcal O$, $\vartheta_\nu$ stays in the interior of $\Theta$. The proof follows the same two steps as that of \Cref{prop:erm-density}.

  \emph{Step~1: the map $\rho$ is continuously differentiable on $\mathcal O$.}
  We first show that the learning map $\mathcal A^{\mathrm{GF}}_T$, which sends $\nu$ to $\vartheta_\nu(T)$, is continuously Fr\'echet differentiable on $\mathcal O$. Let $\nu\in\mathcal O$, and let $h\in\Vsp$ be such that $\nu+h\in\mathcal O$. Subtracting the integral forms of \eqref{eq:flow-learning-map} for $\nu$ and $\nu+h$ gives, for $\tau\in[0,T]$,
  \begin{align*}
    \|\vartheta_{\nu+h}(\tau)-\vartheta_\nu(\tau)\|_2
    &=\left\|\int_0^\tau \nu(\vartheta_\nu(s))\,ds
    -\int_0^\tau (\nu + h)(\vartheta_{\nu+h}(s))\,ds\right\|_2 \\
    &= \left\|\int_0^\tau \bigl\{\nu(\vartheta_\nu(s))-\nu(\vartheta_{\nu+h}(s))\bigr\}\,ds - \int_0^\tau h(\vartheta_{\nu+h}(s))\,ds \right\|_2\\
    &\leq \int_0^\tau \sup_{\theta \in \Theta} \|\nu'(\theta)\|_{\mathrm{op}} \|\vartheta_{\nu+h}(s)-\vartheta_{\nu}(s)\|_2\,ds + \int_0^\tau \sup_{\theta \in \Theta} \|h(\theta)\|_2 \,ds \\
    &\leq \|\nu\|_{C^1}\int_0^\tau \|\vartheta_{\nu+h}(s)-\vartheta_{\nu}(s)\|_2\,ds + \tau \|h\|_{C^1}.
  \end{align*}
  Gr\"onwall's inequality then gives
  \begin{equation}
    \max_{0\leq\tau\leq T}\|\vartheta_{\nu+h}(\tau)-\vartheta_\nu(\tau)\|_2\leq c(\nu)\|h\|_{C^1},
    \qquad c(\nu)=T\exp\bigl\{T\|\nu\|_{C^1}\bigr\}.
    \label{eq:flow-trajectory-bound}
  \end{equation}
  Since $\mathcal O$ is open and $c(\nu)$ depends on $\nu$ only through $\|\nu\|_{C^1}$, this bound shows that $\mathcal A^{\mathrm{GF}}_T$ is locally Lipschitz continuous on $\mathcal O$.

  To show that $\mathcal A^{\mathrm{GF}}_T$ is continuously Fr\'echet differentiable, we first consider the following linearized flow. For $h\in\Vsp$, let $J_{\nu,h}$ be the solution of the linearized equation
  \begin{equation}
    \frac{dJ(\tau)}{d\tau}=-\nu'\bigl(\vartheta_\nu(\tau)\bigr)J(\tau)-h\bigl(\vartheta_\nu(\tau)\bigr),
    \qquad J(0)=0,
    \qquad0\leq\tau\leq T.
    \label{eq:flow-linearized}
  \end{equation}
  The right-hand side of this equation is continuous in $(\tau,J)$ and Lipschitz in $J$ with constant $\|\nu\|_{C^1}$, so \Cref{lem:picard-lindelof} shows that it has a unique solution on $[0,T]$. Because the equation is linear in $(J,h)$, uniqueness makes $J_{\nu,h}$ linear in $h$. Applying Gr\"onwall's inequality to the integral form of \eqref{eq:flow-linearized} also gives $\max_{0\leq\tau\leq T}\|J_{\nu,h}(\tau)\|_2\leq c(\nu)\|h\|_{C^1}$. Hence $h\mapsto J_{\nu,h}(T)$ is a bounded linear map from $\Vsp$ to $\mathbb R^d$.

  We next show that $\mathcal A^{\mathrm{GF}}_T$ is Fr\'echet differentiable at $\nu$, with derivative
  \begin{equation}
    D\mathcal A^{\mathrm{GF}}_T(\nu)[h]=J_{\nu,h}(T).
    \label{eq:flow-learning-map-derivative}
  \end{equation}
  Let $\Delta_{\nu,h}=\vartheta_{\nu+h}-\vartheta_\nu$ and $e_{\nu,h}=\Delta_{\nu,h}-J_{\nu,h}$. The integral forms of \eqref{eq:flow-learning-map} and \eqref{eq:flow-linearized} give
  \begin{equation}
    e_{\nu,h}(\tau)=-\int_0^\tau\nu'\bigl(\vartheta_\nu(s)\bigr)e_{\nu,h}(s)\,ds+R_{\nu,h}(\tau),
    \label{eq:flow-error-equation}
  \end{equation}
  where
  \begin{align*}
    R_{\nu,h}(\tau)=-\int_0^\tau\Bigl[&\bigl\{\nu\bigl(\vartheta_{\nu+h}(s)\bigr)-\nu\bigl(\vartheta_\nu(s)\bigr)-\nu'\bigl(\vartheta_\nu(s)\bigr)\Delta_{\nu,h}(s)\bigr\}\\
    &+\bigl\{h\bigl(\vartheta_{\nu+h}(s)\bigr)-h\bigl(\vartheta_\nu(s)\bigr)\bigr\}\Bigr]\,ds.
  \end{align*}
  To bound $R_{\nu,h}$, let $\omega_\nu(\delta)$ be the supremum of $\|\nu'(\theta)-\nu'(\theta')\|_{\mathrm{op}}$ over $\theta,\theta'\in\Theta$ with $\|\theta-\theta'\|_2\leq\delta$. Because $\nu'$ is uniformly continuous on the compact set $\Theta$, $\omega_\nu(\delta)\to0$ as $\delta\to0$. Since $\Theta$ is convex, the mean value inequality and \eqref{eq:flow-trajectory-bound} give, for $s\in[0,T]$,
  \begin{align*}
    &\bigl\|\nu\bigl(\vartheta_{\nu+h}(s)\bigr)-\nu\bigl(\vartheta_\nu(s)\bigr)-\nu'\bigl(\vartheta_\nu(s)\bigr)\Delta_{\nu,h}(s)\bigr\|_2\\
    &\qquad\leq\omega_\nu\bigl(\|\Delta_{\nu,h}(s)\|_2\bigr)\|\Delta_{\nu,h}(s)\|_2
    \leq c(\nu)\,\omega_\nu\bigl(c(\nu)\|h\|_{C^1}\bigr)\|h\|_{C^1}
  \end{align*}
  and
  \begin{equation*}
    \bigl\|h\bigl(\vartheta_{\nu+h}(s)\bigr)-h\bigl(\vartheta_\nu(s)\bigr)\bigr\|_2
    \leq\|h\|_{C^1}\|\Delta_{\nu,h}(s)\|_2
    \leq c(\nu)\|h\|_{C^1}^2.
  \end{equation*}
  Integrating over $s\in[0,\tau]$ gives $\|R_{\nu,h}(\tau)\|_2\leq Tc(\nu)\{\omega_\nu(c(\nu)\|h\|_{C^1})+\|h\|_{C^1}\}\|h\|_{C^1}$ for every $\tau\in[0,T]$. Gr\"onwall's inequality applied to \eqref{eq:flow-error-equation} then gives
  \begin{equation}
    \begin{aligned}
      \max_{0\leq\tau\leq T}\bigl\|\vartheta_{\nu+h}(\tau)-\vartheta_\nu(\tau)-J_{\nu,h}(\tau)\bigr\|_2
      &=\max_{0\leq\tau\leq T}\|e_{\nu,h}(\tau)\|_2\\
      &\leq c(\nu)^2\bigl\{\omega_\nu\bigl(c(\nu)\|h\|_{C^1}\bigr)+\|h\|_{C^1}\bigr\}\|h\|_{C^1}.
    \end{aligned}
    \label{eq:flow-linearization-error}
  \end{equation}
  The right-hand side is $o(\|h\|_{C^1})$ as $\|h\|_{C^1}\to0$. As a consequence,
  \begin{equation*}
    \bigl\|\mathcal A^{\mathrm{GF}}_T(\nu+h)-\mathcal A^{\mathrm{GF}}_T(\nu)-J_{\nu,h}(T)\bigr\|_2
    =\|e_{\nu,h}(T)\|_2
    \leq\max_{0\leq\tau\leq T}\|e_{\nu,h}(\tau)\|_2
    =o(\|h\|_{C^1}),
  \end{equation*}
  which proves \eqref{eq:flow-learning-map-derivative}.

  It remains to show that $D\mathcal A^{\mathrm{GF}}_T$ is continuous at $\nu$. Let $k\in\Vsp$ with $\nu+k\in\mathcal O$, and let $h\in\Vsp$. Subtracting the integral forms of \eqref{eq:flow-linearized} for $\nu$ and $\nu+k$ gives
  \begin{align*}
    &J_{\nu+k,h}(\tau)-J_{\nu,h}(\tau)=-\int_0^\tau\nu'\bigl(\vartheta_\nu(s)\bigr)\bigl\{J_{\nu+k,h}(s)-J_{\nu,h}(s)\bigr\}\,ds\\
    &\qquad-\int_0^\tau\bigl\{(\nu+k)'\bigl(\vartheta_{\nu+k}(s)\bigr)-\nu'\bigl(\vartheta_\nu(s)\bigr)\bigr\}J_{\nu+k,h}(s)\,ds-\int_0^\tau\bigl\{h\bigl(\vartheta_{\nu+k}(s)\bigr)-h\bigl(\vartheta_\nu(s)\bigr)\bigr\}\,ds.
  \end{align*}
  By \eqref{eq:flow-trajectory-bound} with $k$ in place of $h$, $\|\vartheta_{\nu+k}(s)-\vartheta_\nu(s)\|_2\leq c(\nu)\|k\|_{C^1}$. Hence the brace in the second integral has operator norm at most $\|k\|_{C^1}+\omega_\nu(c(\nu)\|k\|_{C^1})$. By the mean value inequality, the brace in the third integral has norm at most $c(\nu)\|k\|_{C^1}\|h\|_{C^1}$. Moreover, $\|J_{\nu+k,h}(s)\|_2\leq c(\nu+k)\|h\|_{C^1}\leq c(\nu)\exp\{T\|k\|_{C^1}\}\|h\|_{C^1}$. Gr\"onwall's inequality then gives
  \begin{equation}
    \begin{aligned}
      &\max_{0\leq\tau\leq T}\bigl\|J_{\nu+k,h}(\tau)-J_{\nu,h}(\tau)\bigr\|_2\\
      &\qquad\leq c(\nu)^2\Bigl[\bigl\{\|k\|_{C^1}+\omega_\nu\bigl(c(\nu)\|k\|_{C^1}\bigr)\bigr\}\exp\bigl\{T\|k\|_{C^1}\bigr\}+\|k\|_{C^1}\Bigr]\|h\|_{C^1}.
    \end{aligned}
    \label{eq:flow-linearization-continuity}
  \end{equation}
  The bracket tends to zero as $\|k\|_{C^1}\to0$. Taking $\tau=T$ and the supremum over $\|h\|_{C^1}\leq1$ shows that $\|D\mathcal A^{\mathrm{GF}}_T(\nu+k)-D\mathcal A^{\mathrm{GF}}_T(\nu)\|\to0$. Hence $\mathcal A^{\mathrm{GF}}_T$ is continuously differentiable on $\mathcal O$, and by the chain rule so is $\rho=\mathcal E\circ\mathcal A^{\mathrm{GF}}_T$.

  \emph{Step~2: the Shapley density.}
  Fix $t\in[0,1]$. With $\nu=t\boldsymbol\mu(\Zsp)$, equation \eqref{eq:flow-learning-map} reads
  \begin{equation*}
    \frac{d\vartheta(\tau)}{d\tau}=-t\boldsymbol\mu(\Zsp)\bigl(\vartheta(\tau)\bigr),
    \qquad\vartheta(0)=\theta_0,
    \qquad0\leq\tau\leq T.
  \end{equation*}
  By Step~1 in the proof of \Cref{prop:flow-vector-measure-game}, the full-population trajectory $\bar\theta$ in \Cref{prop:flow-density} is unique and stays in the interior of $\Theta$. On $\Theta$, $\boldsymbol\mu(\Zsp)(\theta)=\int_{\Zsp}\nabla_\theta\ell(z,\theta)\,d\mathbb P(z)$ by \eqref{eq:erm-evaluation}, so $\bar\theta$ solves
  \begin{equation*}
    \frac{d\bar\theta(\tau)}{d\tau}=-\boldsymbol\mu(\Zsp)\bigl(\bar\theta(\tau)\bigr),
    \qquad\bar\theta(0)=\theta_0,
    \qquad0\leq\tau\leq T.
  \end{equation*}
  Since $t\tau\in[0,T]$, the chain rule shows that $\vartheta(\tau)=\bar\theta(t\tau)$ solves the first equation, and this $\vartheta$ stays in the interior of $\Theta$. Hence $t\boldsymbol\mu(\Zsp)\in\mathcal O$ by \eqref{eq:flow-domain}, and by uniqueness $\vartheta_{t\boldsymbol\mu(\Zsp)}(\tau)=\bar\theta(t\tau)$. In particular, $\mathcal A^{\mathrm{GF}}_T(t\boldsymbol\mu(\Zsp))=\bar\theta(tT)$. The segment therefore lies in $\mathcal O$, and by Step~1 the Shapley density is well defined.

  To compute it, note two facts from \eqref{eq:erm-evaluation}: the derivative of $t\boldsymbol\mu(\Zsp)$ at $\theta\in\Theta$ is $t\nabla^2L_{\Zsp}(\theta)$, and $g(z)$ evaluated at $\theta$ is $\nabla_\theta\ell(z,\theta)$. With $\nu=t\boldsymbol\mu(\Zsp)$ and $h=g(z)$, equation \eqref{eq:flow-linearized} therefore reads
  \begin{equation*}
    \frac{dJ(\tau)}{d\tau}=-t\bar H(t\tau)J(\tau)-\nabla_\theta\ell\bigl(z,\bar\theta(t\tau)\bigr),
    \qquad J(0)=0,
    \qquad0\leq\tau\leq T.
  \end{equation*}
  The sensitivity equation \eqref{eq:flow-sensitivity} is also linear with continuous coefficients, so by \Cref{lem:picard-lindelof} it has a unique solution $J_z$ on $[0,T]$. For $t>0$, the chain rule shows that $\tau\mapsto J_z(t\tau)/t$ solves the equation above, so $J_{t\boldsymbol\mu(\Zsp),g(z)}(T)=J_z(tT)/t$ by uniqueness. The chain rule and \eqref{eq:flow-learning-map-derivative} then give
  \begin{equation*}
    D\rho\bigl(t\boldsymbol\mu(\Zsp)\bigr)[g(z)]=\frac1t\,\nabla\mathcal E\bigl(\bar\theta(tT)\bigr)^\top J_z(tT),
    \qquad0<t\leq1.
  \end{equation*}
  Integrating over $t\in(0,1]$ gives the first expression in \eqref{eq:flow-density}, because the point $t=0$ does not affect the integral. The substitution $\tau=tT$ gives the second expression.
\end{proof}

\section{Statistical properties of SHAPE}
\label{app:shape-theory}

\subsection{Proof of consistency and asymptotic normality\texorpdfstring{ (\Cref{thm:plug-in})}{}}
\label{app:plug-in-proof}

The proof uses the following two lemmas.

\begin{lemma}[Rate of the empirical embedding]
  \label{lem:embedding-rate}
  Suppose that $\Vsp$ has Rademacher type~2 with constant $C$, and let $f\colon\Zsp\to\Vsp$ be strongly measurable with $\int_{\Zsp}\|f\|^2\,d\mathbb P<\infty$. Then
  \begin{equation*}
    \mathbb E\Bigl\|\frac1n\sum_{j=1}^nf(z_j)-\int_{\Zsp}f\,d\mathbb P\Bigr\|^2
    \leq\frac{4C}n\int_{\Zsp}\Bigl\|f-\int_{\Zsp}f\,d\mathbb P\Bigr\|^2d\mathbb P.
  \end{equation*}
  In particular, under \Cref{def:type-2}, the empirical embedding $\hat{\boldsymbol\mu}_n(\mathcal S)=\int_{\mathcal S}g\,d\mathbb P_n$ satisfies $\|\hat{\boldsymbol\mu}_n(\mathcal S)-\boldsymbol\mu(\mathcal S)\|=O_p(n^{-1/2})$ for every $\mathcal S\in\mathcal B$.
\end{lemma}

\begin{proof}
  Let $X_j=f(z_j)-\int f\,d\mathbb P$ for $j=1,\ldots,n$. Let $\boldsymbol X=(X_1,\ldots,X_n)$, and let $\boldsymbol X'=(X_1',\ldots,X_n')$ be an independent copy of $\boldsymbol X$. Since $\mathbb EX_j'=0$, Jensen's inequality for the convex function $\|\cdot\|^2$ gives
  \begin{equation*}
    \Bigl\|\sum_{j=1}^nX_j\Bigr\|^2
    \leq\mathbb E\Bigl[\,\Bigl\|\sum_{j=1}^n(X_j-X_j')\Bigr\|^2\Bigm|\boldsymbol X\Bigr].
  \end{equation*}
  Taking expectations yields
  \begin{equation*}
    \mathbb E\Bigl\|\sum_{j=1}^nX_j\Bigr\|^2
    \leq\mathbb E\Bigl\|\sum_{j=1}^n(X_j-X_j')\Bigr\|^2.
  \end{equation*}

  Let $\varepsilon_1,\ldots,\varepsilon_n$ be independent Rademacher variables, independent of $\boldsymbol X$ and $\boldsymbol X'$. The differences $X_j-X_j'$ are independent and symmetric. Hence $(X_1-X_1',\ldots,X_n-X_n')$ has the same distribution as $(\varepsilon_1(X_1-X_1'),\ldots,\varepsilon_n(X_n-X_n'))$. We apply the type~2 inequality conditionally on $\boldsymbol X$ and $\boldsymbol X'$, and then the bound $\|X_j-X_j'\|^2\leq2\|X_j\|^2+2\|X_j'\|^2$. This gives
  \begin{equation*}
    \mathbb E\Bigl\|\sum_{j=1}^n(X_j-X_j')\Bigr\|^2
    =\mathbb E\Bigl\|\sum_{j=1}^n\varepsilon_j(X_j-X_j')\Bigr\|^2
    \leq C\sum_{j=1}^n\mathbb E\|X_j-X_j'\|^2
    \leq4C\sum_{j=1}^n\mathbb E\|X_j\|^2.
  \end{equation*}
  Since $\mathbb E\|X_j\|^2=\int_{\Zsp}\|f-\int_{\Zsp}f\,d\mathbb P\|^2\,d\mathbb P$, dividing by $n^2$ proves the inequality. The last claim follows by taking $f=\mathbf 1_{\mathcal S}g$ and applying Markov's inequality.
\end{proof}

\begin{lemma}[Uniform first-order expansion near a compact set]
  \label{lem:uniform-differentiability}
  Let $\mathcal X$ and $\mathcal Y$ be Banach spaces, let $F$ be a continuously differentiable map from an open set $\mathcal N\subseteq\mathcal X$ to $\mathcal Y$, and let $K\subseteq\mathcal N$ be compact. Then:
  \begin{enumerate}[label=(\roman*)]
    \item there is $\delta>0$ such that $m+h\in\mathcal N$ whenever $m\in K$ and $\|h\|<\delta$;
    \item the first-order remainder of $F$ is small uniformly over $K$, that is,
    \begin{equation*}
      \sup_{m\in K}\bigl\|F(m+h)-F(m)-DF(m)[h]\bigr\|=o(\|h\|)
      \qquad\text{as }h\to0.
    \end{equation*}
  \end{enumerate}
\end{lemma}

\begin{proof}
  Fix $\eta>0$, and let $B(x,r)$ denote the open ball of radius $r$ around $x$. Since $\mathcal N$ is open and $DF$ is continuous, each $x\in K$ has a radius $\delta_x>0$ such that $B(x,2\delta_x)\subseteq\mathcal N$ and $\|DF(m')-DF(x)\|<\eta/2$ for every $m'\in B(x,2\delta_x)$. Since $K$ is compact, there are $x_1,\ldots,x_k\in K$ such that $K\subseteq\bigcup_{i=1}^kB(x_i,\delta_{x_i})$. Let $\delta=\min_i\delta_{x_i}$.

  Let $\|h\|<\delta$ and $m\in K$, so that $m\in B(x_i,\delta_{x_i})$ for some $i$. For $0\leq s\leq1$, the point $m+sh$ satisfies $\|m+sh-x_i\|<\delta_{x_i}+\delta\leq2\delta_{x_i}$. Hence the segment from $m$ to $m+h$ lies in $B(x_i,2\delta_{x_i})\subseteq\mathcal N$, which proves (i). Every point $m'$ of this segment also satisfies
  \begin{equation*}
    \|DF(m')-DF(m)\|\leq\|DF(m')-DF(x_i)\|+\|DF(x_i)-DF(m)\|<\eta,
  \end{equation*}
  because both $m'$ and $m$ lie in $B(x_i,2\delta_{x_i})$. The mean value inequality then gives $\|F(m+h)-F(m)-DF(m)[h]\|\leq\eta\|h\|$ for all $m\in K$ and $\|h\|<\delta$, which proves (ii) because $\eta$ is arbitrary.
\end{proof}

\begin{proof}[Proof of \Cref{thm:plug-in}]
  The proof has three steps. Step~1 shows that SHAPE is well defined with probability tending to one and derives a first-order expansion of its error. Steps~2 and~3 use this expansion to establish the asymptotic linearity and normality of the estimators of the Shapley density and the coalition value, respectively. Throughout, let $\Delta_n=\hat{\boldsymbol\mu}_n(\Zsp)-\boldsymbol\mu(\Zsp)$ and $c_U[\cdot]=\int_0^1D\rho(t\boldsymbol\mu(\Zsp))[\cdot]\,dt$. When $\rho$ is continuously differentiable on an open set containing the segment $\{t\hat{\boldsymbol\mu}_n(\Zsp):0\leq t\leq1\}$, let $\hat c_n[\cdot]=\int_0^1D\rho(t\hat{\boldsymbol\mu}_n(\Zsp))[\cdot]\,dt$. Then $\shd^U(z)=c_U[g(z)]$ and $\hat\shd_n(z)=\hat c_n[g(z)]$ for every $z\in\Zsp$.

  \emph{Step~1: well-definedness of SHAPE and first-order expansion of $\hat c_n-c_U$.}
  Under \Cref{def:diagonal-smoothness}, $\rho$ is continuously differentiable on an open set $\mathcal N$ that contains the compact segment $\{t\boldsymbol\mu(\Zsp):0\leq t\leq1\}$. Applying \Cref{lem:uniform-differentiability}(i) with $K$ equal to this segment gives $\delta>0$ such that $t\boldsymbol\mu(\Zsp)+h\in\mathcal N$ whenever $0\leq t\leq1$ and $\|h\|<\delta$. Since $\|\Delta_n\|=O_p(n^{-1/2})$ by \Cref{lem:embedding-rate}, the event $\|\Delta_n\|<\delta$ has probability tending to one. On this event, $\|t\Delta_n\|<\delta$ for every $t\in[0,1]$, so $t\hat{\boldsymbol\mu}_n(\Zsp)=t\boldsymbol\mu(\Zsp)+t\Delta_n$ lies in $\mathcal N$. Hence $t\mapsto D\rho(t\hat{\boldsymbol\mu}_n(\Zsp))$ is continuous from $[0,1]$ to $\Vsp^*$, and both $\hat c_n$ and $\hat\shd_n$ are well defined.

  On this event,
  \begin{equation}
    \begin{aligned}
      \hat c_n-c_U
      &=\int_0^1\bigl\{D\rho\bigl(t\boldsymbol\mu(\Zsp)+t\Delta_n\bigr)-D\rho\bigl(t\boldsymbol\mu(\Zsp)\bigr)\bigr\}\,dt\\
      &=\int_0^1t\,D^2\rho\bigl(t\boldsymbol\mu(\Zsp)\bigr)[\Delta_n,\cdot\,]\,dt+R_n.
    \end{aligned}
    \label{eq:shape-expansion}
  \end{equation}
  Let $r_t(h)=D\rho(t\boldsymbol\mu(\Zsp)+h)-D\rho(t\boldsymbol\mu(\Zsp))-D^2\rho(t\boldsymbol\mu(\Zsp))[h,\cdot\,]$. Then $R_n=\int_0^1r_t(t\Delta_n)\,dt$ and
  \begin{equation*}
    \|R_n\|_{\Vsp^*}
    \leq\int_0^1\|r_t(t\Delta_n)\|_{\Vsp^*}\,dt
    \leq\sup_{0\leq t\leq1}\ \sup_{\|h\|\leq\|\Delta_n\|}\|r_t(h)\|_{\Vsp^*},
  \end{equation*}
  where the second inequality holds because $\|t\Delta_n\|\leq\|\Delta_n\|$. By \Cref{def:diagonal-smoothness}, the right-hand side, viewed as a function of $s=\|\Delta_n\|$, is $o(s)$ as $s\to0$. Since $\|\Delta_n\|=O_p(n^{-1/2})$, it follows that $\|R_n\|_{\Vsp^*}=o_p(n^{-1/2})$.

  \emph{Step~2: the Shapley density.}
  Fix $z\in\Zsp$. Then
  \begin{align*}
    \hat\shd_n(z)-\shd^U(z) &= (\hat c_n-c_U)[g(z)] \\
    &= \int_0^1t\,D^2\rho(t\boldsymbol\mu(\Zsp))[\Delta_n,g(z)]\,dt+R_n[g(z)] \\
    &= \frac1n\sum_{j=1}^n\int_0^1t\,D^2\rho(t\boldsymbol\mu(\Zsp))\bigl[g(z_j)-\boldsymbol\mu(\Zsp),g(z)\bigr]\,dt+R_n[g(z)] \\
    &= \frac1n\sum_{j=1}^n\psi_z(z_j)+R_n[g(z)].
  \end{align*}
  The second equality follows from \eqref{eq:shape-expansion}. The third follows from $\Delta_n=n^{-1}\sum_{j=1}^n\{g(z_j)-\boldsymbol\mu(\Zsp)\}$ and the linearity of $D^2\rho(t\boldsymbol\mu(\Zsp))$ in its first argument, and the last from \eqref{eq:influence-function}. By Step~1, the remainder satisfies $|R_n[g(z)]|\leq\|R_n\|_{\Vsp^*}\|g(z)\|=o_p(n^{-1/2})$.

  It remains to show that the independent and identically distributed variables $\psi_z(z_1),\ldots,\psi_z(z_n)$ have mean zero and finite variance. By \Cref{def:diagonal-smoothness}, $D^2\rho(t\boldsymbol\mu(\Zsp))$ is continuous in $t$, so $\Lambda=\max_{0\leq t\leq1}\|D^2\rho(t\boldsymbol\mu(\Zsp))\|$ is finite and
  \begin{equation*}
    |\psi_z(z')|\leq\frac{\Lambda}2\|g(z')-\boldsymbol\mu(\Zsp)\|\|g(z)\|.
  \end{equation*}
  Since $\int\|g\|^2\,d\mathbb P<\infty$ by \Cref{def:type-2}, $\psi_z(z_j)$ has finite variance $\sigma^2(z)$. Moreover,
  \begin{align*}
    \mathbb E\psi_z(z_j) &= \int_{\Zsp}\int_0^1t\,D^2\rho(t\boldsymbol\mu(\Zsp))\bigl[g(z')-\boldsymbol\mu(\Zsp),g(z)\bigr]\,dt\,d\mathbb P(z') \\
    &= \int_0^1t\,D^2\rho(t\boldsymbol\mu(\Zsp))\Bigl[\int_{\Zsp}\{g(z')-\boldsymbol\mu(\Zsp)\}\,d\mathbb P(z'),g(z)\Bigr]\,dt=0.
  \end{align*}
  The second equality exchanges the two integrals, which Fubini's theorem permits by the bound above. It then moves the integral over $z'$ inside the continuous linear functional $D^2\rho(t\boldsymbol\mu(\Zsp))[\cdot\,,g(z)]$, which commutes with the Bochner integral. The last equality holds because $\int g\,d\mathbb P=\boldsymbol\mu(\Zsp)$. The central limit theorem and Slutsky's lemma then give $\sqrt n\{\hat\shd_n(z)-\shd^U(z)\}\to N(0,\sigma^2(z))$ in distribution.

  \emph{Step~3: coalition values.}
  Fix $\mathcal S\in\mathcal B$. Since $\shd^U=c_U[g]$ and the continuous linear functional $c_U$ commutes with the Bochner integral, \eqref{eq:value-density} gives $\Phi^U(\mathcal S)=\int_{\mathcal S}c_U[g]\,d\mathbb P=c_U[\boldsymbol\mu(\mathcal S)]$. Similarly, \eqref{eq:plug-in-coalition} gives $\hat\Phi_n(\mathcal S)=\hat c_n[\hat{\boldsymbol\mu}_n(\mathcal S)]$. Hence
  \begin{equation*}
    \hat\Phi_n(\mathcal S)-\Phi^U(\mathcal S)
    =c_U\bigl[\hat{\boldsymbol\mu}_n(\mathcal S)-\boldsymbol\mu(\mathcal S)\bigr]
    +(\hat c_n-c_U)\bigl[\boldsymbol\mu(\mathcal S)\bigr]
    +(\hat c_n-c_U)\bigl[\hat{\boldsymbol\mu}_n(\mathcal S)-\boldsymbol\mu(\mathcal S)\bigr].
  \end{equation*}
  The first term equals $n^{-1}\sum_{j=1}^n\{\mathbf 1_{\mathcal S}(z_j)\shd^U(z_j)-\Phi^U(\mathcal S)\}$. For the second term, the argument of Step~2 with $g(z)$ replaced by $\boldsymbol\mu(\mathcal S)$ gives
  \begin{equation*}
    (\hat c_n-c_U)\bigl[\boldsymbol\mu(\mathcal S)\bigr]
    =\frac1n\sum_{j=1}^n\int_0^1t\,D^2\rho\bigl(t\boldsymbol\mu(\Zsp)\bigr)\bigl[g(z_j)-\boldsymbol\mu(\Zsp),\boldsymbol\mu(\mathcal S)\bigr]\,dt+R_n\bigl[\boldsymbol\mu(\mathcal S)\bigr],
  \end{equation*}
  where $|R_n[\boldsymbol\mu(\mathcal S)]|\leq\|R_n\|_{\Vsp^*}\|\boldsymbol\mu(\mathcal S)\|=o_p(n^{-1/2})$. Each summand equals $\int_{\mathcal S}\psi_z(z_j)\,d\mathbb P(z)$. To see this, note that by \eqref{eq:influence-function}, $\psi_z(z_j)$ is the value at $g(z)$ of the continuous linear functional $v\mapsto\int_0^1t\,D^2\rho(t\boldsymbol\mu(\Zsp))[g(z_j)-\boldsymbol\mu(\Zsp),v]\,dt$, and this functional commutes with the Bochner integral $\boldsymbol\mu(\mathcal S)=\int_{\mathcal S}g\,d\mathbb P$. For the third term, Step~1 gives $\|\hat c_n-c_U\|_{\Vsp^*}\leq\Lambda\|\Delta_n\|/2+\|R_n\|_{\Vsp^*}=O_p(n^{-1/2})$, so the term is $O_p(n^{-1})$ by \Cref{lem:embedding-rate}. Adding the three terms and using \eqref{eq:influence-function} gives
  \begin{equation*}
    \hat\Phi_n(\mathcal S)-\Phi^U(\mathcal S)=\frac1n\sum_{j=1}^n\psi_{\mathcal S}(z_j)+o_p(n^{-1/2}).
  \end{equation*}

  It remains to show that $\psi_{\mathcal S}(z_j)$ has mean zero and finite variance. The term $\mathbf 1_{\mathcal S}(z_j)\shd^U(z_j)-\Phi^U(\mathcal S)$ has mean zero by \eqref{eq:value-density}. The term $\int_{\mathcal S}\psi_z(z_j)\,d\mathbb P(z)$ also has mean zero, by the computation in Step~2 with $g(z)$ replaced by $\boldsymbol\mu(\mathcal S)$. Both terms have finite second moments by \Cref{def:type-2}, because
  \begin{equation*}
    |\shd^U(z')|\leq\|c_U\|_{\Vsp^*}\|g(z')\|,
    \qquad
    \Bigl|\int_{\mathcal S}\psi_z(z')\,d\mathbb P(z)\Bigr|\leq\frac\Lambda2\|g(z')-\boldsymbol\mu(\Zsp)\|\|\boldsymbol\mu(\mathcal S)\|.
  \end{equation*}
  The central limit theorem and Slutsky's lemma then give $\sqrt n\{\hat\Phi_n(\mathcal S)-\Phi^U(\mathcal S)\}\to N(0,\sigma^2(\mathcal S))$ in distribution.
\end{proof}

\begin{remark}[Uniformity]
  \label{rem:shape-uniformity}
  The proof of \Cref{thm:plug-in} also bounds the error of $\hat\shd_n$ uniformly in $z$. Since $\hat\shd_n(z)-\shd^U(z)=(\hat c_n-c_U)[g(z)]$ for every $z\in\Zsp$, the bound $\|\hat c_n-c_U\|_{\Vsp^*}=O_p(n^{-1/2})$ from Step~3 gives
  \begin{equation*}
    \sup_{z:\,g(z)\neq0}\frac{|\hat\shd_n(z)-\shd^U(z)|}{\|g(z)\|}=O_p(n^{-1/2}).
  \end{equation*}
  The supremum runs over all of $\Zsp$, so the bound also covers points outside the sample.
\end{remark}

\subsection{Proof of asymptotic coverage\texorpdfstring{ (\Cref{cor:confidence-intervals})}{}}
\label{app:confidence-intervals}

\begin{proof}
  Write $B_t=D^2\rho(t\boldsymbol\mu(\Zsp))$ and $\hat B_t=D^2\rho(t\hat{\boldsymbol\mu}_n(\Zsp))$, where $D^2\rho(m)$ denotes the derivative at $m$ of the map $D\rho$ from $\mathcal N$ to $\Vsp^*$, viewed as a bounded bilinear form. Let $\Lambda=\sup_{0\leq t\leq1}\|B_t\|$, which is finite by \Cref{def:diagonal-smoothness}. Let $\eta_n=\sup_{0\leq t\leq1}\|\hat B_t-B_t\|$, which tends to zero in probability by assumption. We work on the event that $\hat B_t$ exists for every $t\in[0,1]$ and $\eta_n\leq1$, which has probability tending to one. On this event, $\|\hat B_t\|\leq\Lambda+1$ for every $t$, so $\hat\psi_z$ and $\hat\psi_{\mathcal S}$ are well defined.

  For $w\in\Vsp$, define the continuous linear functionals $\beta_w=\int_0^1t\,B_t[\cdot\,,w]\,dt$ and $\hat\beta_w=\int_0^1t\,\hat B_t[\cdot\,,w]\,dt$ on $\Vsp$. They satisfy
  \begin{equation*}
    \|\beta_w\|\leq\frac\Lambda2\|w\|,
    \qquad
    \|\hat\beta_w\|\leq\frac{\Lambda+1}2\|w\|,
    \qquad
    \|\hat\beta_w-\beta_w\|\leq\frac{\eta_n}2\|w\|.
  \end{equation*}
  By \eqref{eq:influence-function} and its empirical analogue, $\psi_z(z')=\beta_{g(z)}[g(z')-\boldsymbol\mu(\Zsp)]$ and $\hat\psi_z(z')=\hat\beta_{g(z)}[g(z')-\hat{\boldsymbol\mu}_n(\Zsp)]$.

  \emph{The Shapley density.}
  Fix $z\in\Zsp$. Then
  \begin{equation*}
    \hat\psi_z(z_j)-\psi_z(z_j)=(\hat\beta_{g(z)}-\beta_{g(z)})\bigl[g(z_j)-\boldsymbol\mu(\Zsp)\bigr]-\hat\beta_{g(z)}[\Delta_n],
  \end{equation*}
  and the inequality $(a+b)^2\leq2a^2+2b^2$ gives
  \begin{equation*}
    \frac1n\sum_{j=1}^n\bigl\{\hat\psi_z(z_j)-\psi_z(z_j)\bigr\}^2
    \leq\frac{\eta_n^2\|g(z)\|^2}2\cdot\frac1n\sum_{j=1}^n\|g(z_j)-\boldsymbol\mu(\Zsp)\|^2
    +2\|\hat\beta_{g(z)}\|^2\|\Delta_n\|^2.
  \end{equation*}
  The right-hand side tends to zero in probability. Indeed, $\eta_n\to0$, the sample mean of $\|g(z_j)-\boldsymbol\mu(\Zsp)\|^2$ converges by the law of large numbers and \Cref{def:type-2}, $\|\hat\beta_{g(z)}\|$ is bounded, and $\|\Delta_n\|\to0$ by \Cref{lem:embedding-rate}. By the strong law of large numbers, $n^{-1}\sum_j\psi_z(z_j)^2\to\sigma^2(z)$ almost surely. Minkowski's inequality bounds $|\hat\sigma(z)-\{n^{-1}\sum_j\psi_z(z_j)^2\}^{1/2}|$ by the square root of the left-hand side above, so $\hat\sigma^2(z)\to\sigma^2(z)$ in probability.

  \emph{Coalition values.}
  Fix $\mathcal S\in\mathcal B$. Since $\hat\beta_w$ is linear in $w$, the last term of $\hat\psi_{\mathcal S}(z')$ equals $\int_{\mathcal S}\hat\psi_z(z')\,d\mathbb P_n(z)=\hat\beta_{\hat{\boldsymbol\mu}_n(\mathcal S)}[g(z')-\hat{\boldsymbol\mu}_n(\Zsp)]$. Similarly, Step~3 of the proof of \Cref{thm:plug-in} gives $\int_{\mathcal S}\psi_z(z')\,d\mathbb P(z)=\beta_{\boldsymbol\mu(\mathcal S)}[g(z')-\boldsymbol\mu(\Zsp)]$. Comparing $\hat\psi_{\mathcal S}$ and $\psi_{\mathcal S}$ term by term gives
  \begin{equation*}
    |\hat\psi_{\mathcal S}(z')-\psi_{\mathcal S}(z')|
    \leq\omega_1\|g(z')\|+\omega_2\|g(z')-\boldsymbol\mu(\Zsp)\|+\omega_3,
  \end{equation*}
  where
  \begin{equation*}
    \omega_1=\|\hat c_n-c_U\|_{\Vsp^*},
    \qquad
    \omega_2=\|\hat\beta_{\hat{\boldsymbol\mu}_n(\mathcal S)}-\beta_{\boldsymbol\mu(\mathcal S)}\|,
    \qquad
    \omega_3=|\hat\Phi_n(\mathcal S)-\Phi^U(\mathcal S)|+\|\hat\beta_{\hat{\boldsymbol\mu}_n(\mathcal S)}\|\|\Delta_n\|.
  \end{equation*}
  All three tend to zero in probability: $\omega_1$ by \Cref{rem:shape-uniformity}, $\omega_3$ by \Cref{thm:plug-in} and \Cref{lem:embedding-rate}, and $\omega_2$ by \Cref{lem:embedding-rate} and the bound
  \begin{equation*}
    \omega_2
    \leq\frac{\eta_n}2\|\hat{\boldsymbol\mu}_n(\mathcal S)\|+\frac\Lambda2\|\hat{\boldsymbol\mu}_n(\mathcal S)-\boldsymbol\mu(\mathcal S)\|.
  \end{equation*}
  Since the sample means of $\|g(z_j)\|^2$ and $\|g(z_j)-\boldsymbol\mu(\Zsp)\|^2$ are bounded in probability, the inequality $(a+b+c)^2\leq3(a^2+b^2+c^2)$ shows that $n^{-1}\sum_j\{\hat\psi_{\mathcal S}(z_j)-\psi_{\mathcal S}(z_j)\}^2\to0$ in probability. The argument for $\hat\sigma^2(z)$ then gives $\hat\sigma^2(\mathcal S)\to\sigma^2(\mathcal S)$ in probability.

  \emph{Coverage.}
  If $\sigma^2(z)>0$, \Cref{thm:plug-in} and Slutsky's lemma give $\sqrt n\{\hat\shd_n(z)-\shd^U(z)\}/\hat\sigma(z)\to N(0,1)$ in distribution, so the interval \eqref{eq:wald-interval} for $\shd^U(z)$ has asymptotic coverage $1-\alpha$. The same argument applies to $\Phi^U(\mathcal S)$ when $\sigma^2(\mathcal S)>0$.
\end{proof}

\subsection{Verification for penalized risk minimization and gradient flow}
\label{app:sobolev}

This subsection shows that, under the conditions of \Cref{thm:data-shapley-limit}, the games of \Cref{exp:erm-game,exp:gradient-flow-game} satisfy the conditions of \Cref{thm:plug-in,cor:confidence-intervals}. Specifically, we prove the following theorem.

\begin{theorem}[SHAPE for penalized risk minimization and gradient flow]
  \label{thm:shape-learning}
  Consider the game of \Cref{exp:erm-game} under \Cref{ass:learning-regularity}(i), or that of \Cref{exp:gradient-flow-game} under \Cref{ass:learning-regularity}(ii). Suppose that $\mathcal E$ is twice continuously differentiable and that $\ell$ is three times continuously differentiable in $\theta$, with $\int_{\Zsp}\sup_{\|\theta-\theta_0\|_2\leq R}\|\nabla_\theta^k\ell(z,\theta)\|^2\,d\mathbb P(z)<\infty$ for $k=1,2,3$ and every $R>0$. Then $\hat\shd_n$ is well defined with probability tending to one. Moreover, for every fixed $z\in\Zsp$ and $\mathcal S\in\mathcal B$, as $n\to\infty$, the following hold.
  \begin{enumerate}[label=(\roman*)]
    \item $\sqrt n\{\hat\shd_n(z)-\shd^U(z)\}\to N(0,\sigma^2(z))$ and $\sqrt n\{\hat\Phi_n(\mathcal S)-\Phi^U(\mathcal S)\}\to N(0,\sigma^2(\mathcal S))$ in distribution, where $\shd^U$ is the Shapley density given by \Cref{prop:erm-density,prop:flow-density}.
    \item $\hat\sigma^2(z)\to\sigma^2(z)$ and $\hat\sigma^2(\mathcal S)\to\sigma^2(\mathcal S)$ in probability. Whenever the corresponding variance is positive, each interval in \eqref{eq:wald-interval} has asymptotic coverage $1-\alpha$.
  \end{enumerate}
\end{theorem}

The conditions of \Cref{thm:shape-learning} are those of \Cref{thm:data-shapley-limit}. They are stronger than \Cref{ass:learning-regularity}: they require one more derivative of $\mathcal E$ and $\ell$, and square-integrable bounds on the first three derivatives of $\ell$. To prove the theorem, \Cref{app:sobolev-representation} represents both games in a Sobolev space, which has Rademacher type~2. \Cref{app:sobolev-smoothness} then verifies the conditions of \Cref{thm:plug-in,cor:confidence-intervals} for the two procedures in \Cref{prop:erm-conditions,prop:flow-conditions}, and \Cref{app:sobolev-proof} combines these results to prove \Cref{thm:shape-learning}.

\subsubsection{Sobolev representation}
\label{app:sobolev-representation}

Let $\Theta$ be the closed parameter ball defined in \Cref{app:examples} for the two procedures. Fix $p\geq2$ with $p>d$, and let $\mathcal W=W^{2,p}(\Theta;\mathbb R^d)$ be the Sobolev space of maps $m$ from the interior of $\Theta$ to $\mathbb R^d$ whose weak partial derivatives $\partial^\gamma m_i$ of order $|\gamma|\leq2$ are $p$-th power integrable, with the norm
\begin{equation*}
  \|m\|_{\mathcal W}=\Bigl(\sum_{i=1}^d\sum_{|\gamma|\leq2}\int_\Theta|\partial^\gamma m_i|^p\,d\theta\Bigr)^{1/p}.
\end{equation*}
Let $K$ be the number of pairs $(i,\gamma)$ with $|\gamma|\leq2$. The map $m\mapsto(\partial^\gamma m_i)_{1\leq i\leq d,\,|\gamma|\leq2}$ is a linear isometry from $\mathcal W$ onto a closed subspace of $L^p(\Theta\times\{1,\ldots,K\})$, so $\mathcal W$ is a separable Banach space. Since $\Theta$ has a smooth boundary and $p>d$, the Sobolev embedding theorem \citep[Section~5.6.3]{evans2010partial} shows that every $m\in\mathcal W$ has a representative in $C^1(\Theta;\mathbb R^d)$ whose derivative is H\"older continuous with exponent $\alpha=1-d/p$. It also shows that, for a constant $C_{\mathcal W}$,
\begin{equation}
  \|m\|_{C^1}+\sup_{\theta\neq\tilde\theta}\frac{\|m'(\tilde\theta)-m'(\theta)\|_{\mathrm{op}}}{\|\tilde\theta-\theta\|_2^{\alpha}}\leq C_{\mathcal W}\|m\|_{\mathcal W}.
  \label{eq:sobolev-embedding}
\end{equation}
We identify each element of $\mathcal W$ with this representative, so that $\mathcal W$ becomes a subspace of $C^1(\Theta;\mathbb R^d)$ with a stronger norm. Under the conditions of \Cref{thm:shape-learning}, the next lemma shows that both learning procedures can be represented as vector measure games on $\mathcal W$.

\begin{lemma}[Sobolev representation of the learning procedures]
  \label{lem:sobolev-representation}
  Under the conditions of \Cref{thm:shape-learning}, let $U=\rho\circ\boldsymbol\mu$ be the game of \Cref{exp:erm-game} or \Cref{exp:gradient-flow-game}, with $\Theta$, $\mathcal O$, $\rho$, and $r$ as in \Cref{app:examples}, and let $g(z)=\nabla_\theta\ell(z,\cdot)$.
  \begin{enumerate}[label=(\roman*)]
    \item The map $g$ is strongly measurable from $\Zsp$ to $\mathcal W$, with $\int_{\Zsp}\|g\|_{\mathcal W}^2\,d\mathbb P<\infty$, and the vector measure that it generates in $\mathcal W$ is $\boldsymbol\mu$. The set $\mathcal O\cap\mathcal W$ is open in $\mathcal W$ and contains the closure in $\mathcal W$ of the range of $\boldsymbol\mu$. Hence $U=\rho\circ\boldsymbol\mu$, with $\rho$ restricted to $\mathcal O\cap\mathcal W$, is a vector measure game on $\mathcal W$.
    \item The restriction of $\rho$ to $\mathcal O\cap\mathcal W$ is continuously differentiable in the norm of $\mathcal W$, and its derivative at $m$ is the restriction of $D\rho(m)$ to $\mathcal W$. The set $\mathcal O\cap\mathcal W$ contains the segment $\{t\boldsymbol\mu(\Zsp):0\leq t\leq1\}$. Consequently, the empirical games \eqref{eq:empirical-game}, the Shapley density \eqref{eq:shapley-density-vmg} and SHAPE \eqref{eq:plug-in} are the same on $\mathcal W$ as on $C^1(\Theta;\mathbb R^d)$.
  \end{enumerate}
\end{lemma}

\begin{proof}
  \emph{Part~(i).}
  Since $\ell(z,\cdot)$ is three times continuously differentiable, $g(z)$ is twice continuously differentiable on $\Theta$, and its partial derivatives of order at most two are bounded by $M(z)=\max_{k=1,2,3}\sup_{\theta\in\Theta}\|\nabla_\theta^k\ell(z,\theta)\|$. Hence $g(z)\in\mathcal W$ and $\|g(z)\|_{\mathcal W}\leq c\,M(z)$ for a constant $c$ that depends only on $d$, $p$ and $r$. The moment condition of \Cref{thm:shape-learning} with $R=r$ gives $\int M^2\,d\mathbb P<\infty$, and hence $\int_{\Zsp}\|g\|_{\mathcal W}^2\,d\mathbb P<\infty$.

  To show that $g$ is strongly measurable, we apply \Cref{lem:pettis} to the point evaluations $m\mapsto m_i(\theta)$ with $\theta\in\Theta\cap\mathbb Q^d$ and $1\leq i\leq d$. These maps are continuous on $\mathcal W$ by \eqref{eq:sobolev-embedding}. They separate points, because elements of $\mathcal W$ are continuous and $\Theta\cap\mathbb Q^d$ is dense in $\Theta$. Each composition $z\mapsto g(z)_i(\theta)=\partial_i\ell(z,\theta)$ is measurable as a limit of difference quotients of $\ell$.

  The inclusion of $\mathcal W$ in $C^1(\Theta;\mathbb R^d)$ is linear and continuous by \eqref{eq:sobolev-embedding}, so it commutes with the Bochner integral, and the vector measure generated by $g$ in $\mathcal W$ is $\boldsymbol\mu$. The set $\mathcal O\cap\mathcal W$ is the preimage of the open set $\mathcal O$ under this inclusion, so it is open in $\mathcal W$. A limit in $\mathcal W$ of points in the range of $\boldsymbol\mu$ is also a limit in $C^1(\Theta;\mathbb R^d)$. It therefore lies in $\mathcal O$, because the game on $C^1(\Theta;\mathbb R^d)$ is a vector measure game by \Cref{prop:erm-vector-measure-game,prop:flow-vector-measure-game}.

  \emph{Part~(ii).}
  By \Cref{app:example-densities}, $\rho$ is continuously differentiable on $\mathcal O$ in the norm of $C^1(\Theta;\mathbb R^d)$, and $\mathcal O$ contains the segment $\{t\boldsymbol\mu(\Zsp):0\leq t\leq1\}$, which lies in $\mathcal W$ by part~(i). Let $m,\tilde m\in\mathcal O\cap\mathcal W$ and $k\in\mathcal W$. The remainder $\rho(m+k)-\rho(m)-D\rho(m)[k]$ is $o(\|k\|_{C^1})$, and hence $o(\|k\|_{\mathcal W})$, because $\|k\|_{C^1}\leq C_{\mathcal W}\|k\|_{\mathcal W}$. By the same bound, the norm of $D\rho(m)-D\rho(\tilde m)$ on $\mathcal W$ is at most $C_{\mathcal W}$ times its norm on $C^1(\Theta;\mathbb R^d)$, which tends to zero as $\|\tilde m-m\|_{\mathcal W}\to0$. This proves the differentiability claim. The empirical games are the same in both spaces, because $\rho$ and the empirical embeddings are. Since every $g(z)$ lies in $\mathcal W$, the values $D\rho(t\boldsymbol\mu(\Zsp))[g(z)]$ and $D\rho(t\hat{\boldsymbol\mu}_n(\Zsp))[g(z)]$ in \eqref{eq:shapley-density-vmg} and \eqref{eq:plug-in} also agree, so the Shapley density and SHAPE are the same.
\end{proof}

\begin{lemma}[Properties of the Sobolev space]
  \label{lem:sobolev}
  The space $\mathcal W$ has Rademacher type~2. Moreover, for all $m\in\mathcal W$ and $\theta,\tilde\theta\in\Theta$,
  \begin{align}
    \|m'(\tilde\theta)-m'(\theta)\|_{\mathrm{op}}&\leq C_{\mathcal W}\|m\|_{\mathcal W}\|\tilde\theta-\theta\|_2^\alpha,\nonumber\\
    \|m(\tilde\theta)-m(\theta)-m'(\theta)(\tilde\theta-\theta)\|_2&\leq C_{\mathcal W}\|m\|_{\mathcal W}\|\tilde\theta-\theta\|_2^{1+\alpha}.
    \label{eq:sobolev-holder}
  \end{align}
\end{lemma}

\begin{proof}
  The spaces $L^p$ with $2\leq p<\infty$ have type~2 \citep{ledoux1991probability}, and type~2 passes to closed subspaces. Since $m\mapsto(\partial^\gamma m_i)_{1\leq i\leq d,\,|\gamma|\leq2}$ is a linear isometry from $\mathcal W$ onto a closed subspace of $L^p(\Theta\times\{1,\ldots,K\})$, the space $\mathcal W$ has type~2. The first inequality in \eqref{eq:sobolev-holder} follows from \eqref{eq:sobolev-embedding}. The second follows from the first, because $\Theta$ is convex and
  \begin{equation*}
    m(\tilde\theta)-m(\theta)-m'(\theta)(\tilde\theta-\theta)=\int_0^1\bigl\{m'\bigl(\theta+s(\tilde\theta-\theta)\bigr)-m'(\theta)\bigr\}(\tilde\theta-\theta)\,ds.
  \end{equation*}
\end{proof}

By \Cref{lem:sobolev-representation}(i) and \Cref{lem:sobolev}, the game on $\mathcal W$ satisfies \Cref{def:type-2}. In the rest of this subsection, we view both games as vector measure games on $\mathcal W$ and denote the restriction of $\rho$ to $\mathcal O\cap\mathcal W$ again by $\rho$. Thus $D\rho(m)\in\mathcal W^*$ for $m\in\mathcal O\cap\mathcal W$, and $D^2\rho$ denotes the second derivative in the norm of $\mathcal W$.

\subsubsection{Smoothness of the learning procedures}
\label{app:sobolev-smoothness}

In this subsubsection, we verify the smoothness conditions for the two procedures, namely \Cref{def:diagonal-smoothness} and the additional condition of \Cref{cor:confidence-intervals}. The verification relies on the convergence of the empirical embedding in a stronger norm, given in the next lemma. Let $C^2(\Theta;\mathbb R^d)$ be the space of twice continuously differentiable maps, with the norm $\|\nu\|_{C^2}=\|\nu\|_{C^1}+\sup_{\theta\in\Theta}\|\nu''(\theta)\|$, where $\nu''(\theta)[u]\in\mathbb R^{d\times d}$ denotes the derivative of $\nu'$ at $\theta$ in the direction $u\in\mathbb R^d$.

\begin{lemma}[Convergence of the embedding in $C^2$]
  \label{lem:c2-convergence}
  Under the conditions of \Cref{thm:shape-learning}, $\boldsymbol\mu(\Zsp)$ and $\hat{\boldsymbol\mu}_n(\Zsp)$ lie in $C^2(\Theta;\mathbb R^d)$, with $\boldsymbol\mu(\Zsp)''=\int_{\Zsp}\nabla_\theta^3\ell\,d\mathbb P$, and $\|\hat{\boldsymbol\mu}_n(\Zsp)-\boldsymbol\mu(\Zsp)\|_{C^2}\to0$ almost surely.
\end{lemma}

\begin{proof}
  Let $M(z)=\max_{k=1,2,3}\sup_{\theta\in\Theta}\|\nabla_\theta^k\ell(z,\theta)\|$, which is square integrable, and hence integrable, by the moment condition of \Cref{thm:shape-learning} with $R=r$. Differentiation under the integral, with dominating function $M$, shows that $\boldsymbol\mu(\Zsp)=\int g\,d\mathbb P$ lies in $C^2(\Theta;\mathbb R^d)$, with $\boldsymbol\mu(\Zsp)''=\int\nabla_\theta^3\ell\,d\mathbb P$, and the same holds for $\hat{\boldsymbol\mu}_n(\Zsp)$. The entries of $\nabla_\theta^k\ell(z,\theta)$ for $k=1,2,3$ are continuous in $\theta$ on the compact set $\Theta$ and dominated by $M$, so the uniform law of large numbers \citep[Example~19.8]{vandervaart1998asymptotic} gives $\|\hat{\boldsymbol\mu}_n(\Zsp)-\boldsymbol\mu(\Zsp)\|_{C^2}\to0$ almost surely.
\end{proof}

\paragraph{Penalized risk minimization.}
For $\nu\in\mathcal O$, let $\theta_\nu=\mathcal A^{\mathrm{PRM}}_\lambda(\nu)$ and $G_\nu=\nu'(\theta_\nu)+\lambda I$.

\begin{lemma}[First-order structure for penalized risk minimization]
  \label{lem:erm-first-order}
  Under \Cref{ass:learning-regularity}(i), let $\nu\in\mathcal O$.
  \begin{enumerate}[label=(\roman*)]
    \item $x^\top G_\nu x\geq\kappa(\nu)\|x\|_2^2$ for every $x\in\mathbb R^d$, where $\kappa(\nu)>0$ is as in \eqref{eq:erm-domain}. Hence $G_\nu$ is invertible and $\|G_\nu^{-1}\|_{\mathrm{op}}\leq1/\kappa(\nu)$.
    \item The derivative of $\rho$ at $\nu$ is $D\rho(\nu)[k]=-\nabla\mathcal E(\theta_\nu)^\top G_\nu^{-1}k(\theta_\nu)$ for $k\in C^1(\Theta;\mathbb R^d)$.
  \end{enumerate}
\end{lemma}

\begin{proof}
  \emph{Part~(i).}
  Let $\nu\in\mathcal O$. By the definition of $\kappa(\nu)$ in \eqref{eq:erm-domain},
  \begin{equation*}
    \langle\nu(\theta_1)-\nu(\theta_2),\theta_1-\theta_2\rangle\geq\{\kappa(\nu)-\lambda\}\|\theta_1-\theta_2\|_2^2
    \qquad\text{for all }\theta_1,\theta_2\in\Theta,
  \end{equation*}
  and $\kappa(\nu)>\|\nu(\theta_0)\|_2/r\geq0$ because $\nu\in\mathcal O$. Fix $x\in\mathbb R^d$. Since $\theta_\nu$ lies in the interior of $\Theta$, there is $s_0>0$ such that $\theta_\nu+sx\in\Theta$ for all $0<s<s_0$. Taking $\theta_1=\theta_\nu+sx$ and $\theta_2=\theta_\nu$, and dividing by $s^2$, gives
  \begin{equation*}
    \Bigl\langle\frac{\nu(\theta_\nu+sx)-\nu(\theta_\nu)}{s},\,x\Bigr\rangle\geq\{\kappa(\nu)-\lambda\}\|x\|_2^2.
  \end{equation*}
  Letting $s\downarrow0$ gives $x^\top\nu'(\theta_\nu)x\geq\{\kappa(\nu)-\lambda\}\|x\|_2^2$, that is, $x^\top G_\nu x\geq\kappa(\nu)\|x\|_2^2$. By the Cauchy--Schwarz inequality, $\kappa(\nu)\|x\|_2^2\leq x^\top G_\nu x\leq\|x\|_2\|G_\nu x\|_2$, so $\|G_\nu x\|_2\geq\kappa(\nu)\|x\|_2$. Hence $G_\nu$ is injective, and therefore invertible, with $\|G_\nu^{-1}\|_{\mathrm{op}}\leq1/\kappa(\nu)$.

  \emph{Part~(ii).}
  By \eqref{eq:erm-learning-map-derivative}, $D\mathcal A^{\mathrm{PRM}}_\lambda(\nu)[k]=-G_\nu^{-1}k(\theta_\nu)$. Since $\rho=\mathcal E\circ\mathcal A^{\mathrm{PRM}}_\lambda$, the chain rule gives
  \begin{equation*}
    D\rho(\nu)[k]=\nabla\mathcal E(\theta_\nu)^\top D\mathcal A^{\mathrm{PRM}}_\lambda(\nu)[k]=-\nabla\mathcal E(\theta_\nu)^\top G_\nu^{-1}k(\theta_\nu).
  \end{equation*}
\end{proof}

By \Cref{lem:sobolev-representation}(ii), the formula in~(ii) also holds for $k\in\mathcal W$. For $\nu\in\mathcal O\cap C^2(\Theta;\mathbb R^d)$ and $h,k\in\mathcal W$, define
\begin{equation}
  \begin{aligned}
    B_\nu[h,k]={}&\bigl\{G_\nu^{-1}h(\theta_\nu)\bigr\}^\top\nabla^2\mathcal E(\theta_\nu)\,G_\nu^{-1}k(\theta_\nu)\\
    &+\nabla\mathcal E(\theta_\nu)^\top G_\nu^{-1}\bigl\{h'(\theta_\nu)-\nu''(\theta_\nu)\bigl[G_\nu^{-1}h(\theta_\nu)\bigr]\bigr\}G_\nu^{-1}k(\theta_\nu)\\
    &+\nabla\mathcal E(\theta_\nu)^\top G_\nu^{-1}k'(\theta_\nu)\,G_\nu^{-1}h(\theta_\nu).
  \end{aligned}
  \label{eq:erm-second-derivative}
\end{equation}
The three terms come from differentiating the three factors $\nabla\mathcal E(\theta_\nu)$, $G_\nu^{-1}$ and $k(\theta_\nu)$ of $D\rho(\nu)[k]$ in the direction $h$, using that the fitted parameter moves at the rate $D\mathcal A^{\mathrm{PRM}}_\lambda(\nu)[h]=-G_\nu^{-1}h(\theta_\nu)$.

\begin{proposition}[Conditions of \Cref{thm:plug-in} and \Cref{cor:confidence-intervals} for penalized risk minimization]
  \label{prop:erm-conditions}
  Under the conditions of \Cref{thm:shape-learning}, let $B_\nu$ be as in \eqref{eq:erm-second-derivative}. The game of \Cref{exp:erm-game}, viewed on $\mathcal W$, has the following two properties.
  \begin{enumerate}[label=(\roman*)]
    \item It satisfies \Cref{def:diagonal-smoothness}, with $D^2\rho(t\boldsymbol\mu(\Zsp))=B_{t\boldsymbol\mu(\Zsp)}$. That is, $\rho$ is continuously differentiable on an open set containing the segment $\{t\boldsymbol\mu(\Zsp):0\leq t\leq1\}$, the forms $B_{t\boldsymbol\mu(\Zsp)}$ are continuous in $t$ in the operator norm, and
    \begin{equation*}
      \sup_{0\leq t\leq1}\Bigl\|D\rho\bigl(t\boldsymbol\mu(\Zsp)+h\bigr)-D\rho\bigl(t\boldsymbol\mu(\Zsp)\bigr)-B_{t\boldsymbol\mu(\Zsp)}[h,\cdot\,]\Bigr\|_{\mathcal W^*}=o(\|h\|_{\mathcal W})
      \qquad\text{as }h\to0\text{ in }\mathcal W.
    \end{equation*}
    \item It satisfies the additional condition of \Cref{cor:confidence-intervals}. That is, with probability tending to one, $D^2\rho$ is defined along the segment $\{t\hat{\boldsymbol\mu}_n(\Zsp):0\leq t\leq1\}$, with $D^2\rho(t\hat{\boldsymbol\mu}_n(\Zsp))=B_{t\hat{\boldsymbol\mu}_n(\Zsp)}$, and
    \begin{equation*}
      \sup_{0\leq t\leq1}\bigl\|B_{t\hat{\boldsymbol\mu}_n(\Zsp)}-B_{t\boldsymbol\mu(\Zsp)}\bigr\|\to0
      \qquad\text{in probability.}
    \end{equation*}
  \end{enumerate}
\end{proposition}

\begin{proof}
  \emph{Step~1: $B_\nu$ is a bounded bilinear form that depends continuously on $\nu$.}
  By \eqref{eq:erm-second-derivative}, $B_\nu[h,k]$ is linear in $h$ and in $k$. To see that it is bounded, that is, $\|B_\nu\|=\sup\{|B_\nu[h,k]|:\|h\|_{\mathcal W}\leq1,\ \|k\|_{\mathcal W}\leq1\}<\infty$, note that by \eqref{eq:sobolev-embedding}, $\|h(\theta_\nu)\|_2$ and $\|h'(\theta_\nu)\|_{\mathrm{op}}$ are bounded by $C_{\mathcal W}\|h\|_{\mathcal W}$, and $\|k(\theta_\nu)\|_2$ and $\|k'(\theta_\nu)\|_{\mathrm{op}}$ are bounded by $C_{\mathcal W}\|k\|_{\mathcal W}$. By \Cref{lem:erm-first-order}(i), $\|G_\nu^{-1}\|_{\mathrm{op}}\leq1/\kappa(\nu)$, and $\nabla\mathcal E(\theta_\nu)$, $\nabla^2\mathcal E(\theta_\nu)$ and $\nu''(\theta_\nu)$ are finite because $\mathcal E$ and $\nu$ are twice continuously differentiable. Since $B_\nu[h,k]$ is a sum of products of these quantities, $\|B_\nu\|<\infty$.

  To see that $\nu\mapsto B_\nu$ is continuous from $\mathcal O\cap C^2(\Theta;\mathbb R^d)$, with the norm $\|\cdot\|_{C^2}$, to the space of bounded bilinear forms on $\mathcal W$, let $\tilde\nu\to\nu$ in $\|\cdot\|_{C^2}$. Then $\theta_{\tilde\nu}\to\theta_\nu$, because $\mathcal A^{\mathrm{PRM}}_\lambda$ is continuous on $\mathcal O$. Since $\sup_\theta\|\tilde\nu'(\theta)-\nu'(\theta)\|_{\mathrm{op}}$ and $\sup_\theta\|\tilde\nu''(\theta)-\nu''(\theta)\|$ are at most $\|\tilde\nu-\nu\|_{C^2}$, and $\nu'$ and $\nu''$ are uniformly continuous on the compact set $\Theta$, it follows that $G_{\tilde\nu}\to G_\nu$ and $\tilde\nu''(\theta_{\tilde\nu})\to\nu''(\theta_\nu)$. Hence $G_{\tilde\nu}^{-1}\to G_\nu^{-1}$, because matrix inversion is continuous, and $\nabla\mathcal E(\theta_{\tilde\nu})\to\nabla\mathcal E(\theta_\nu)$ and $\nabla^2\mathcal E(\theta_{\tilde\nu})\to\nabla^2\mathcal E(\theta_\nu)$, because $\mathcal E$ is twice continuously differentiable. By \eqref{eq:sobolev-embedding} and \eqref{eq:sobolev-holder}, $\|k(\theta)-k(\tilde\theta)\|_2$ and $\|k'(\theta)-k'(\tilde\theta)\|_{\mathrm{op}}$ are bounded by $C_{\mathcal W}\|k\|_{\mathcal W}$ times $\|\theta-\tilde\theta\|_2$ and $\|\theta-\tilde\theta\|_2^\alpha$, respectively, and the same holds for $h$. Write $B_{\tilde\nu}[h,k]-B_\nu[h,k]$ as a sum of terms, in each of which one factor is replaced by its difference. Bounding the remaining factors as in the first paragraph gives $\|B_{\tilde\nu}-B_\nu\|\to0$.

  \emph{Step~2: uniform expansion.}
  In this step, we prove the following uniform expansion: for every set $K\subseteq\mathcal O\cap C^2(\Theta;\mathbb R^d)$ that is compact in $\|\cdot\|_{C^2}$,
  \begin{equation}
    \sup_{\nu\in K}\bigl\|D\rho(\nu+h)-D\rho(\nu)-B_\nu[h,\cdot\,]\bigr\|_{\mathcal W^*}=o(\|h\|_{\mathcal W})
    \qquad\text{as }h\to0\text{ in }\mathcal W.
    \label{eq:erm-uniform-expansion}
  \end{equation}
  Together with Step~1, \eqref{eq:erm-uniform-expansion} gives part~(i) with $K$ equal to the segment $\{t\boldsymbol\mu(\Zsp):0\leq t\leq1\}$, and part~(ii) with $K$ a single point of the segment $\{t\hat{\boldsymbol\mu}_n(\Zsp):0\leq t\leq1\}$, as shown at the end of the proof.

  We now prove \eqref{eq:erm-uniform-expansion}. Since both sides of \eqref{eq:erm-uniform-expansion} are linear in $k$, it suffices to consider $k$ with $\|k\|_{\mathcal W}\leq1$. In the rest of this step, $O(\cdot)$ and $o(\cdot)$ refer to $h\to0$ in $\mathcal W$, uniformly over $\nu\in K$ and over such $k$. By Step~1 and the compactness of $K$, the quantities $\nabla\mathcal E(\theta_\nu)$, $\nabla^2\mathcal E(\theta_\nu)$, $G_\nu^{-1}$ and $\nu''(\theta_\nu)$ are $O(1)$. Fix $\nu\in K$ and a small $h\in\mathcal W$, and write $\delta\theta=\theta_{\nu+h}-\theta_\nu$. By \Cref{lem:erm-first-order}(ii) at $\nu$ and at $\nu+h$, and by \eqref{eq:erm-second-derivative},
  \begin{equation*}
    D\rho(\nu+h)[k]-D\rho(\nu)[k]-B_\nu[h,k]=R_1+R_2+R_3+R_4+R_5,
  \end{equation*}
  where
  \begin{align*}
    R_1&=-\bigl\{\nabla\mathcal E(\theta_{\nu+h})-\nabla\mathcal E(\theta_\nu)+\nabla^2\mathcal E(\theta_\nu)G_\nu^{-1}h(\theta_\nu)\bigr\}^\top G_{\nu+h}^{-1}k(\theta_{\nu+h}),\\
    R_2&=-\nabla\mathcal E(\theta_\nu)^\top\Bigl\{G_{\nu+h}^{-1}-G_\nu^{-1}+G_\nu^{-1}\bigl(h'(\theta_\nu)-\nu''(\theta_\nu)\bigl[G_\nu^{-1}h(\theta_\nu)\bigr]\bigr)G_\nu^{-1}\Bigr\}k(\theta_{\nu+h}),\\
    R_3&=-\nabla\mathcal E(\theta_\nu)^\top G_\nu^{-1}\bigl\{k(\theta_{\nu+h})-k(\theta_\nu)+k'(\theta_\nu)G_\nu^{-1}h(\theta_\nu)\bigr\},\\
    R_4&=\bigl\{\nabla^2\mathcal E(\theta_\nu)G_\nu^{-1}h(\theta_\nu)\bigr\}^\top\bigl\{G_{\nu+h}^{-1}k(\theta_{\nu+h})-G_\nu^{-1}k(\theta_\nu)\bigr\},\\
    R_5&=\nabla\mathcal E(\theta_\nu)^\top G_\nu^{-1}\bigl\{h'(\theta_\nu)-\nu''(\theta_\nu)\bigl[G_\nu^{-1}h(\theta_\nu)\bigr]\bigr\}G_\nu^{-1}\bigl\{k(\theta_{\nu+h})-k(\theta_\nu)\bigr\}.
  \end{align*}
  The terms $R_1$, $R_2$ and $R_3$ are the first-order remainders of the three factors of $D\rho(\nu)[k]$, and $R_4$ and $R_5$ are products of two first-order changes. We show that each $R_i$ is $o(\|h\|_{\mathcal W})$, which proves \eqref{eq:erm-uniform-expansion}.

  \emph{Preliminary expansions.} The learning map $\mathcal A^{\mathrm{PRM}}_\lambda$ is continuously differentiable on $\mathcal O\cap\mathcal W$ in the norm of $\mathcal W$, with derivative $D\mathcal A^{\mathrm{PRM}}_\lambda(\nu)[h]=-G_\nu^{-1}h(\theta_\nu)$, by the argument in the proof of \Cref{lem:sobolev-representation}(ii). Since $\|\cdot\|_{\mathcal W}$ is bounded by a multiple of $\|\cdot\|_{C^2}$, the set $K$ is also compact in $\mathcal W$, and \Cref{lem:uniform-differentiability}(ii) gives $\delta\theta=-G_\nu^{-1}h(\theta_\nu)+o(\|h\|_{\mathcal W})$. Since $\|h(\theta_\nu)\|_2\leq C_{\mathcal W}\|h\|_{\mathcal W}$ by \eqref{eq:sobolev-embedding}, it follows that $\delta\theta=O(\|h\|_{\mathcal W})$. Next, since $G_{\nu+h}=\nu'(\theta_{\nu+h})+h'(\theta_{\nu+h})+\lambda I$,
  \begin{align*}
    &G_{\nu+h}-G_\nu-\bigl\{h'(\theta_\nu)-\nu''(\theta_\nu)\bigl[G_\nu^{-1}h(\theta_\nu)\bigr]\bigr\}\\
    &\quad=\bigl\{\nu'(\theta_{\nu+h})-\nu'(\theta_\nu)-\nu''(\theta_\nu)[\delta\theta]\bigr\}
    +\nu''(\theta_\nu)\bigl[\delta\theta+G_\nu^{-1}h(\theta_\nu)\bigr]
    +\bigl\{h'(\theta_{\nu+h})-h'(\theta_\nu)\bigr\}.
  \end{align*}
  The maps $\nu''$, $\nu\in K$, are equicontinuous on $\Theta$, so the first term on the right is $o(\|\delta\theta\|_2)$. The second is $o(\|h\|_{\mathcal W})$ by the expansion of $\delta\theta$, and the third is $O(\|h\|_{\mathcal W}\|\delta\theta\|_2^\alpha)$ by \eqref{eq:sobolev-holder}. Hence the left-hand side is $o(\|h\|_{\mathcal W})$, and $G_{\nu+h}-G_\nu=O(\|h\|_{\mathcal W})$. Finally, matrix inversion is continuously differentiable near the compact set $\{G_\nu:\nu\in K\}$, with derivative $E\mapsto-G^{-1}EG^{-1}$ at $G$, so \Cref{lem:uniform-differentiability}(ii) gives
  \begin{equation*}
    G_{\nu+h}^{-1}-G_\nu^{-1}=-G_\nu^{-1}\bigl\{h'(\theta_\nu)-\nu''(\theta_\nu)\bigl[G_\nu^{-1}h(\theta_\nu)\bigr]\bigr\}G_\nu^{-1}+o(\|h\|_{\mathcal W}).
  \end{equation*}
  In particular, $G_{\nu+h}^{-1}-G_\nu^{-1}=O(\|h\|_{\mathcal W})$ and $G_{\nu+h}^{-1}=O(1)$.

  \emph{Bound on $R_1$.} The map $\nabla\mathcal E$ is continuously differentiable near the compact set $\{\theta_\nu:\nu\in K\}$. By \Cref{lem:uniform-differentiability}(ii) and the expansion of $\delta\theta$, the vector in braces is $o(\|h\|_{\mathcal W})$. The other factor, $G_{\nu+h}^{-1}k(\theta_{\nu+h})$, is $O(1)$ by \eqref{eq:sobolev-embedding}.

  \emph{Bound on $R_2$.} By the expansion of $G_{\nu+h}^{-1}-G_\nu^{-1}$, the matrix in braces is $o(\|h\|_{\mathcal W})$, and $k(\theta_{\nu+h})=O(1)$ by \eqref{eq:sobolev-embedding}.

  \emph{Bound on $R_3$.} The vector in braces equals $\{k(\theta_{\nu+h})-k(\theta_\nu)-k'(\theta_\nu)\delta\theta\}+k'(\theta_\nu)\{\delta\theta+G_\nu^{-1}h(\theta_\nu)\}$. The first part is $O(\|\delta\theta\|_2^{1+\alpha})$ by \eqref{eq:sobolev-holder}, and the second is $o(\|h\|_{\mathcal W})$ by \eqref{eq:sobolev-embedding} and the expansion of $\delta\theta$.

  \emph{Bounds on $R_4$ and $R_5$.} By \eqref{eq:sobolev-embedding}, $k(\theta_{\nu+h})-k(\theta_\nu)=O(\|\delta\theta\|_2)=O(\|h\|_{\mathcal W})$. With the expansion of $G_{\nu+h}^{-1}$, this gives $G_{\nu+h}^{-1}k(\theta_{\nu+h})-G_\nu^{-1}k(\theta_\nu)=O(\|h\|_{\mathcal W})$. The remaining factors of $R_4$ and $R_5$ are $O(\|h\|_{\mathcal W})$ by \eqref{eq:sobolev-embedding}. Hence $R_4$ and $R_5$ are $O(\|h\|_{\mathcal W}^2)$.

  \emph{Part~(i).}
  By \Cref{lem:sobolev-representation}(ii), $\rho$ is continuously differentiable on the open set $\mathcal O\cap\mathcal W$, which contains the segment $\{t\boldsymbol\mu(\Zsp):0\leq t\leq1\}$. By \Cref{lem:c2-convergence}, this segment is the image of $[0,1]$ under the continuous map $t\mapsto t\boldsymbol\mu(\Zsp)$ into $C^2(\Theta;\mathbb R^d)$, so it is a compact subset of $\mathcal O\cap C^2(\Theta;\mathbb R^d)$. Step~2 with $K$ equal to this segment gives the expansion and $D^2\rho(t\boldsymbol\mu(\Zsp))=B_{t\boldsymbol\mu(\Zsp)}$, and Step~1 shows that these forms are continuous in $t$.

  \emph{Part~(ii).}
  For $0\leq t\leq1$, $\|t\hat{\boldsymbol\mu}_n(\Zsp)-t\boldsymbol\mu(\Zsp)\|_{C^2}\leq\|\hat{\boldsymbol\mu}_n(\Zsp)-\boldsymbol\mu(\Zsp)\|_{C^2}$, which tends to zero almost surely by \Cref{lem:c2-convergence}. The set $\mathcal O\cap C^2(\Theta;\mathbb R^d)$ is open in $\|\cdot\|_{C^2}$, because $\mathcal O$ is open in the weaker norm of $C^1(\Theta;\mathbb R^d)$, and it contains the compact segment $\{t\boldsymbol\mu(\Zsp):0\leq t\leq1\}$. Hence there is $\eta>0$ such that every $\nu\in C^2(\Theta;\mathbb R^d)$ within $C^2$-distance $\eta$ of the segment lies in $\mathcal O$. With probability tending to one, the segment $\{t\hat{\boldsymbol\mu}_n(\Zsp):0\leq t\leq1\}$ therefore lies in $\mathcal O\cap C^2(\Theta;\mathbb R^d)$, and Step~2 gives $D^2\rho(t\hat{\boldsymbol\mu}_n(\Zsp))=B_{t\hat{\boldsymbol\mu}_n(\Zsp)}$. By Step~1 and the compactness of the segment, for every $\epsilon>0$ there is $\delta>0$ such that $\|B_\nu-B_{t\boldsymbol\mu(\Zsp)}\|\leq\epsilon$ whenever $0\leq t\leq1$ and $\|\nu-t\boldsymbol\mu(\Zsp)\|_{C^2}\leq\delta$. Taking $\nu=t\hat{\boldsymbol\mu}_n(\Zsp)$ gives the convergence in probability.
\end{proof}

\paragraph{Gradient flow.}
For $\nu\in\mathcal O$, let $\vartheta_\nu$ be the solution of \eqref{eq:flow-learning-map}, let $J_{\nu,h}$ be the solution of \eqref{eq:flow-linearized}, and let $a_\nu$ be the solution on $[0,T]$ of the adjoint equation
\begin{equation}
  \frac{da(s)}{ds}=\nu'\bigl(\vartheta_\nu(s)\bigr)^\top a(s),
  \qquad a(T)=\nabla\mathcal E\bigl(\vartheta_\nu(T)\bigr).
  \label{eq:flow-adjoint}
\end{equation}
This equation is linear with continuous coefficients, so \Cref{lem:picard-lindelof}, applied in reversed time, shows that it has a unique solution.

\begin{lemma}[First-order structure for gradient flow]
  \label{lem:flow-first-order}
  Under \Cref{ass:learning-regularity}(ii), let $\nu\in\mathcal O$.
  \begin{enumerate}[label=(\roman*)]
    \item $\max_{0\leq s\leq T}\|a_\nu(s)\|_2\leq\exp\bigl\{T\sup_{\theta\in\Theta}\|\nu'(\theta)\|_{\mathrm{op}}\bigr\}\sup_{\theta\in\Theta}\|\nabla\mathcal E(\theta)\|_2$.
    \item The derivative of $\rho$ at $\nu$ is
    \begin{equation*}
      D\rho(\nu)[k]=\nabla\mathcal E\bigl(\vartheta_\nu(T)\bigr)^\top J_{\nu,k}(T)=-\int_0^Ta_\nu(s)^\top k\bigl(\vartheta_\nu(s)\bigr)\,ds,
      \qquad k\in C^1(\Theta;\mathbb R^d).
    \end{equation*}
  \end{enumerate}
\end{lemma}

\begin{proof}
  \emph{Part~(i).}
  Gr\"onwall's inequality, applied to \eqref{eq:flow-adjoint} backward from $s=T$, gives the bound, because $\|a_\nu(T)\|_2\leq\sup_{\theta\in\Theta}\|\nabla\mathcal E(\theta)\|_2$ and $\|\nu'(\vartheta_\nu(s))\|_{\mathrm{op}}\leq\sup_{\theta\in\Theta}\|\nu'(\theta)\|_{\mathrm{op}}$.

  \emph{Part~(ii).}
  By \eqref{eq:flow-learning-map-derivative} and the chain rule, $D\rho(\nu)[k]=\nabla\mathcal E(\vartheta_\nu(T))^\top J_{\nu,k}(T)$. By \eqref{eq:flow-adjoint} and \eqref{eq:flow-linearized}, with all functions evaluated at $s$,
  \begin{equation*}
    \frac{d}{ds}\bigl\{a_\nu^\top J_{\nu,k}\bigr\}
    =a_\nu^\top\nu'(\vartheta_\nu)J_{\nu,k}-a_\nu^\top\bigl\{\nu'(\vartheta_\nu)J_{\nu,k}+k(\vartheta_\nu)\bigr\}
    =-a_\nu^\top k(\vartheta_\nu).
  \end{equation*}
  Hence, since $J_{\nu,k}(0)=0$ and $a_\nu(T)=\nabla\mathcal E(\vartheta_\nu(T))$,
  \begin{equation*}
    \begin{aligned}
      -\int_0^Ta_\nu^\top k(\vartheta_\nu)\,ds
      &=\int_0^T\frac{d}{ds}\bigl\{a_\nu^\top J_{\nu,k}\bigr\}\,ds
      =a_\nu(T)^\top J_{\nu,k}(T)-a_\nu(0)^\top J_{\nu,k}(0)\\
      &=\nabla\mathcal E\bigl(\vartheta_\nu(T)\bigr)^\top J_{\nu,k}(T)
      =D\rho(\nu)[k].
    \end{aligned}
    \qedhere
  \end{equation*}
\end{proof}

As for PRM, the formulas in~(ii) also hold for $k\in\mathcal W$. For $\nu\in\mathcal O\cap C^2(\Theta;\mathbb R^d)$ and $h,k\in\mathcal W$, define
\begin{equation}
  \begin{aligned}
    B_\nu[h,k]={}&J_{\nu,h}(T)^\top\nabla^2\mathcal E\bigl(\vartheta_\nu(T)\bigr)J_{\nu,k}(T)\\
    &-\int_0^Ta_\nu^\top\bigl\{\nu''(\vartheta_\nu)[J_{\nu,h}]J_{\nu,k}+h'(\vartheta_\nu)J_{\nu,k}+k'(\vartheta_\nu)J_{\nu,h}\bigr\}\,ds,
  \end{aligned}
  \label{eq:flow-second-derivative}
\end{equation}
where all functions of time in the integral are evaluated at $s$. The first term comes from differentiating $\nabla\mathcal E(\vartheta_\nu(T))$ in the first expression of~(ii) in the direction $h$. The integral is $\nabla\mathcal E(\vartheta_\nu(T))^\top$ times the derivative of $J_{\nu,k}(T)$ in the direction $h$, written with the adjoint $a_\nu$ as in the proof of~(ii).

\begin{proposition}[Conditions of \Cref{thm:plug-in} and \Cref{cor:confidence-intervals} for gradient flow]
  \label{prop:flow-conditions}
  Under the conditions of \Cref{thm:shape-learning}, let $B_\nu$ be as in \eqref{eq:flow-second-derivative}. The game of \Cref{exp:gradient-flow-game}, viewed on $\mathcal W$, has the following two properties.
  \begin{enumerate}[label=(\roman*)]
    \item It satisfies \Cref{def:diagonal-smoothness}, with $D^2\rho(t\boldsymbol\mu(\Zsp))=B_{t\boldsymbol\mu(\Zsp)}$. That is, $\rho$ is continuously differentiable on an open set containing the segment $\{t\boldsymbol\mu(\Zsp):0\leq t\leq1\}$, the forms $B_{t\boldsymbol\mu(\Zsp)}$ are continuous in $t$ in the operator norm, and
    \begin{equation*}
      \sup_{0\leq t\leq1}\Bigl\|D\rho\bigl(t\boldsymbol\mu(\Zsp)+h\bigr)-D\rho\bigl(t\boldsymbol\mu(\Zsp)\bigr)-B_{t\boldsymbol\mu(\Zsp)}[h,\cdot\,]\Bigr\|_{\mathcal W^*}=o(\|h\|_{\mathcal W})
      \qquad\text{as }h\to0\text{ in }\mathcal W.
    \end{equation*}
    \item It satisfies the additional condition of \Cref{cor:confidence-intervals}. That is, with probability tending to one, $D^2\rho$ is defined along the segment $\{t\hat{\boldsymbol\mu}_n(\Zsp):0\leq t\leq1\}$, with $D^2\rho(t\hat{\boldsymbol\mu}_n(\Zsp))=B_{t\hat{\boldsymbol\mu}_n(\Zsp)}$, and
    \begin{equation*}
      \sup_{0\leq t\leq1}\bigl\|B_{t\hat{\boldsymbol\mu}_n(\Zsp)}-B_{t\boldsymbol\mu(\Zsp)}\bigr\|\to0
      \qquad\text{in probability.}
    \end{equation*}
  \end{enumerate}
\end{proposition}

\begin{proof}
  \emph{Step~1: $B_\nu$ is a bounded bilinear form that depends continuously on $\nu$.}
  By \eqref{eq:flow-second-derivative}, $B_\nu[h,k]$ is linear in $h$ and in $k$. To see that it is bounded, that is, $\|B_\nu\|=\sup\{|B_\nu[h,k]|:\|h\|_{\mathcal W}\leq1,\ \|k\|_{\mathcal W}\leq1\}<\infty$, note that by \eqref{eq:sobolev-embedding}, $\|h(\theta)\|_2$ and $\|h'(\theta)\|_{\mathrm{op}}$ are bounded by $C_{\mathcal W}\|h\|_{\mathcal W}$ for every $\theta\in\Theta$, and similarly for $k$. Gr\"onwall's inequality, applied to \eqref{eq:flow-linearized}, then gives $\max_s\|J_{\nu,h}(s)\|_2\leq c(\nu)C_{\mathcal W}\|h\|_{\mathcal W}$, with $c(\nu)$ as in \eqref{eq:flow-trajectory-bound}, and similarly for $J_{\nu,k}$. By \Cref{lem:flow-first-order}(i), $a_\nu$ is bounded on $[0,T]$, and $\nabla^2\mathcal E(\vartheta_\nu(T))$ and $\nu''(\vartheta_\nu(s))$ are bounded because $\mathcal E$ and $\nu$ are twice continuously differentiable on the compact set $\Theta$. Since $B_\nu[h,k]$ is a sum of products of these quantities, $\|B_\nu\|<\infty$.

  To see that $\nu\mapsto B_\nu$ is continuous from $\mathcal O\cap C^2(\Theta;\mathbb R^d)$, with the norm $\|\cdot\|_{C^2}$, to the space of bounded bilinear forms on $\mathcal W$, let $\tilde\nu\to\nu$ in $\|\cdot\|_{C^2}$. By \eqref{eq:flow-trajectory-bound} and \eqref{eq:flow-linearization-continuity}, $\vartheta_{\tilde\nu}\to\vartheta_\nu$ and $J_{\tilde\nu,h}\to J_{\nu,h}$ uniformly in time, the latter also uniformly over $\|h\|_{\mathcal W}\leq1$. Since $\sup_\theta\|\tilde\nu'(\theta)-\nu'(\theta)\|_{\mathrm{op}}$ and $\sup_\theta\|\tilde\nu''(\theta)-\nu''(\theta)\|$ are at most $\|\tilde\nu-\nu\|_{C^2}$, and $\nu'$ and $\nu''$ are uniformly continuous on $\Theta$, it follows that $\tilde\nu'(\vartheta_{\tilde\nu}(s))\to\nu'(\vartheta_\nu(s))$ and $\tilde\nu''(\vartheta_{\tilde\nu}(s))\to\nu''(\vartheta_\nu(s))$ uniformly in $s$. Gr\"onwall's inequality, applied to \eqref{eq:flow-adjoint}, then gives $a_{\tilde\nu}\to a_\nu$ uniformly in time, and $\nabla^2\mathcal E(\vartheta_{\tilde\nu}(T))\to\nabla^2\mathcal E(\vartheta_\nu(T))$ because $\nabla^2\mathcal E$ is continuous. By \eqref{eq:sobolev-embedding} and \eqref{eq:sobolev-holder}, $\|k(\theta)-k(\tilde\theta)\|_2$ and $\|k'(\theta)-k'(\tilde\theta)\|_{\mathrm{op}}$ are bounded by $C_{\mathcal W}\|k\|_{\mathcal W}$ times $\|\theta-\tilde\theta\|_2$ and $\|\theta-\tilde\theta\|_2^\alpha$, respectively, and the same holds for $h$. Write $B_{\tilde\nu}[h,k]-B_\nu[h,k]$ as a sum of terms, in each of which one factor is replaced by its difference. Bounding the remaining factors as in the first paragraph gives $\|B_{\tilde\nu}-B_\nu\|\to0$.

  \emph{Step~2: uniform expansion.}
  In this step, we prove the following uniform expansion: for every set $K\subseteq\mathcal O\cap C^2(\Theta;\mathbb R^d)$ that is compact in $\|\cdot\|_{C^2}$,
  \begin{equation}
    \sup_{\nu\in K}\bigl\|D\rho(\nu+h)-D\rho(\nu)-B_\nu[h,\cdot\,]\bigr\|_{\mathcal W^*}=o(\|h\|_{\mathcal W})
    \qquad\text{as }h\to0\text{ in }\mathcal W.
    \label{eq:flow-uniform-expansion}
  \end{equation}
  Together with Step~1, \eqref{eq:flow-uniform-expansion} gives part~(i) with $K$ equal to the segment $\{t\boldsymbol\mu(\Zsp):0\leq t\leq1\}$, and part~(ii) with $K$ a single point of the segment $\{t\hat{\boldsymbol\mu}_n(\Zsp):0\leq t\leq1\}$, as shown at the end of the proof.

  We now prove \eqref{eq:flow-uniform-expansion}. Since both sides of \eqref{eq:flow-uniform-expansion} are linear in $k$, it suffices to consider $k$ with $\|k\|_{\mathcal W}\leq1$. In the rest of this step, $O(\cdot)$ and $o(\cdot)$ refer to $h\to0$ in $\mathcal W$, uniformly over $\nu\in K$, over such $k$ and over $s\in[0,T]$. By Step~1 and the compactness of $K$, the quantities $a_\nu(s)$, $J_{\nu,k}(s)$, $\nu''(\vartheta_\nu(s))$ and $\nabla^2\mathcal E(\vartheta_\nu(T))$ are $O(1)$, and $J_{\nu,h}(s)=O(\|h\|_{\mathcal W})$. Fix $\nu\in K$ and a small $h\in\mathcal W$. In the integrals below, all functions of time are evaluated at $s$.

  By \eqref{eq:flow-linearized} for $J_{\nu+h,k}$ and $J_{\nu,k}$, and by \eqref{eq:flow-adjoint},
  \begin{align*}
    \frac{d}{ds}\Bigl[a_\nu^\top\bigl\{J_{\nu+h,k}-J_{\nu,k}\bigr\}\Bigr]
    &=a_\nu^\top\nu'(\vartheta_\nu)\bigl\{J_{\nu+h,k}-J_{\nu,k}\bigr\}\\
    &\quad-a_\nu^\top\Bigl[\bigl\{\nu'(\vartheta_{\nu+h})+h'(\vartheta_{\nu+h})\bigr\}J_{\nu+h,k}-\nu'(\vartheta_\nu)J_{\nu,k}\Bigr]\\
    &\quad-a_\nu^\top\bigl\{k(\vartheta_{\nu+h})-k(\vartheta_\nu)\bigr\}\\
    &=-a_\nu^\top\bigl\{\nu'(\vartheta_{\nu+h})+h'(\vartheta_{\nu+h})-\nu'(\vartheta_\nu)\bigr\}J_{\nu+h,k}\\
    &\quad-a_\nu^\top\bigl\{k(\vartheta_{\nu+h})-k(\vartheta_\nu)\bigr\}.
  \end{align*}
  Hence, since $J_{\nu+h,k}(0)=J_{\nu,k}(0)=0$ and $a_\nu(T)=\nabla\mathcal E(\vartheta_\nu(T))$,
  \begin{align*}
    \nabla\mathcal E\bigl(\vartheta_\nu(T)\bigr)^\top\bigl\{J_{\nu+h,k}(T)-J_{\nu,k}(T)\bigr\}
    &=\int_0^T\frac{d}{ds}\Bigl[a_\nu^\top\bigl\{J_{\nu+h,k}-J_{\nu,k}\bigr\}\Bigr]\,ds\\
    &=-\int_0^Ta_\nu^\top\bigl\{\nu'(\vartheta_{\nu+h})+h'(\vartheta_{\nu+h})-\nu'(\vartheta_\nu)\bigr\}J_{\nu+h,k}\,ds\\
    &\quad-\int_0^Ta_\nu^\top\bigl\{k(\vartheta_{\nu+h})-k(\vartheta_\nu)\bigr\}\,ds.
  \end{align*}
  Combining this with the first expression in \Cref{lem:flow-first-order}(ii), at $\nu$ and at $\nu+h$, and with \eqref{eq:flow-second-derivative}, we obtain
  \begin{equation*}
    D\rho(\nu+h)[k]-D\rho(\nu)[k]-B_\nu[h,k]=R_1+R_2+R_3+R_4+R_5+R_6,
  \end{equation*}
  where
  \begin{align*}
    R_1&=\bigl\{\nabla\mathcal E\bigl(\vartheta_{\nu+h}(T)\bigr)-\nabla\mathcal E\bigl(\vartheta_\nu(T)\bigr)-\nabla^2\mathcal E\bigl(\vartheta_\nu(T)\bigr)J_{\nu,h}(T)\bigr\}^\top J_{\nu+h,k}(T),\\
    R_2&=-\int_0^Ta_\nu^\top\bigl\{\nu'(\vartheta_{\nu+h})-\nu'(\vartheta_\nu)-\nu''(\vartheta_\nu)[J_{\nu,h}]\bigr\}J_{\nu+h,k}\,ds,\\
    R_3&=-\int_0^Ta_\nu^\top\bigl\{h'(\vartheta_{\nu+h})-h'(\vartheta_\nu)\bigr\}J_{\nu+h,k}\,ds,\\
    R_4&=-\int_0^Ta_\nu^\top\bigl\{k(\vartheta_{\nu+h})-k(\vartheta_\nu)-k'(\vartheta_\nu)J_{\nu,h}\bigr\}\,ds,\\
    R_5&=\bigl\{\nabla^2\mathcal E\bigl(\vartheta_\nu(T)\bigr)J_{\nu,h}(T)\bigr\}^\top\bigl\{J_{\nu+h,k}(T)-J_{\nu,k}(T)\bigr\},\\
    R_6&=-\int_0^Ta_\nu^\top\bigl\{\nu''(\vartheta_\nu)[J_{\nu,h}]+h'(\vartheta_\nu)\bigr\}\bigl\{J_{\nu+h,k}-J_{\nu,k}\bigr\}\,ds.
  \end{align*}
  The terms $R_1$ to $R_4$ are first-order remainders, and $R_5$ and $R_6$ are products of two first-order changes. We show that each $R_i$ is $o(\|h\|_{\mathcal W})$, which proves \eqref{eq:flow-uniform-expansion}.

  \emph{Preliminary expansions.} Write $\delta\vartheta=\vartheta_{\nu+h}-\vartheta_\nu$. By \eqref{eq:flow-trajectory-bound} and \eqref{eq:sobolev-embedding}, $\delta\vartheta=O(\|h\|_{\mathcal W})$. The modulus of continuity $\omega_\nu$ of $\nu'$ satisfies $\omega_\nu(x)\leq x\sup_{\theta\in\Theta}\|\nu''(\theta)\|$, and $c(\nu)$ and $\sup_{\theta}\|\nu''(\theta)\|$ are bounded on $K$. Hence \eqref{eq:flow-linearization-error} gives $\delta\vartheta-J_{\nu,h}=o(\|h\|_{\mathcal W})$, and \eqref{eq:flow-linearization-continuity}, with the roles of $h$ and $k$ exchanged, gives $J_{\nu+h,k}-J_{\nu,k}=O(\|h\|_{\mathcal W})$. In particular, $J_{\nu+h,k}=O(1)$.

  \emph{Bound on $R_1$.} Since $\nabla^2\mathcal E$ is uniformly continuous on $\Theta$, $\nabla\mathcal E(\vartheta_{\nu+h}(T))-\nabla\mathcal E(\vartheta_\nu(T))-\nabla^2\mathcal E(\vartheta_\nu(T))\delta\vartheta(T)=o(\|h\|_{\mathcal W})$. Moreover, $\nabla^2\mathcal E(\vartheta_\nu(T))\{\delta\vartheta(T)-J_{\nu,h}(T)\}=o(\|h\|_{\mathcal W})$ by the preliminary expansions, and $J_{\nu+h,k}(T)=O(1)$.

  \emph{Bound on $R_2$.} The matrix in braces equals $\{\nu'(\vartheta_{\nu+h})-\nu'(\vartheta_\nu)-\nu''(\vartheta_\nu)[\delta\vartheta]\}+\nu''(\vartheta_\nu)[\delta\vartheta-J_{\nu,h}]$. The maps $\nu''$, $\nu\in K$, are equicontinuous on $\Theta$, so the first part is $o(\|\delta\vartheta\|_2)=o(\|h\|_{\mathcal W})$, and the second is $o(\|h\|_{\mathcal W})$ by the preliminary expansions. The factors $a_\nu$ and $J_{\nu+h,k}$ are $O(1)$.

  \emph{Bound on $R_3$.} By \eqref{eq:sobolev-holder}, $h'(\vartheta_{\nu+h})-h'(\vartheta_\nu)=O(\|h\|_{\mathcal W}\|\delta\vartheta\|_2^\alpha)=O(\|h\|_{\mathcal W}^{1+\alpha})$.

  \emph{Bound on $R_4$.} The vector in braces equals $\{k(\vartheta_{\nu+h})-k(\vartheta_\nu)-k'(\vartheta_\nu)\delta\vartheta\}+k'(\vartheta_\nu)\{\delta\vartheta-J_{\nu,h}\}$. The first part is $O(\|\delta\vartheta\|_2^{1+\alpha})$ by \eqref{eq:sobolev-holder}, and the second is $o(\|h\|_{\mathcal W})$ by \eqref{eq:sobolev-embedding} and the preliminary expansions.

  \emph{Bounds on $R_5$ and $R_6$.} By \eqref{eq:sobolev-embedding}, $\nu''(\vartheta_\nu)[J_{\nu,h}]+h'(\vartheta_\nu)=O(\|h\|_{\mathcal W})$, and $J_{\nu,h}(T)=O(\|h\|_{\mathcal W})$. Since $J_{\nu+h,k}-J_{\nu,k}=O(\|h\|_{\mathcal W})$, both $R_5$ and $R_6$ are $O(\|h\|_{\mathcal W}^2)$.

  \emph{Part~(i).}
  By \Cref{lem:sobolev-representation}(ii), $\rho$ is continuously differentiable on the open set $\mathcal O\cap\mathcal W$, which contains the segment $\{t\boldsymbol\mu(\Zsp):0\leq t\leq1\}$. By \Cref{lem:c2-convergence}, this segment is the image of $[0,1]$ under the continuous map $t\mapsto t\boldsymbol\mu(\Zsp)$ into $C^2(\Theta;\mathbb R^d)$, so it is a compact subset of $\mathcal O\cap C^2(\Theta;\mathbb R^d)$. Step~2 with $K$ equal to this segment gives the expansion and $D^2\rho(t\boldsymbol\mu(\Zsp))=B_{t\boldsymbol\mu(\Zsp)}$, and Step~1 shows that these forms are continuous in $t$.

  \emph{Part~(ii).}
  For $0\leq t\leq1$, $\|t\hat{\boldsymbol\mu}_n(\Zsp)-t\boldsymbol\mu(\Zsp)\|_{C^2}\leq\|\hat{\boldsymbol\mu}_n(\Zsp)-\boldsymbol\mu(\Zsp)\|_{C^2}$, which tends to zero almost surely by \Cref{lem:c2-convergence}. The set $\mathcal O\cap C^2(\Theta;\mathbb R^d)$ is open in $\|\cdot\|_{C^2}$, because $\mathcal O$ is open in the weaker norm of $C^1(\Theta;\mathbb R^d)$, and it contains the compact segment $\{t\boldsymbol\mu(\Zsp):0\leq t\leq1\}$. Hence there is $\eta>0$ such that every $\nu\in C^2(\Theta;\mathbb R^d)$ within $C^2$-distance $\eta$ of the segment lies in $\mathcal O$. With probability tending to one, the segment $\{t\hat{\boldsymbol\mu}_n(\Zsp):0\leq t\leq1\}$ therefore lies in $\mathcal O\cap C^2(\Theta;\mathbb R^d)$, and Step~2 gives $D^2\rho(t\hat{\boldsymbol\mu}_n(\Zsp))=B_{t\hat{\boldsymbol\mu}_n(\Zsp)}$. By Step~1 and the compactness of the segment, for every $\epsilon>0$ there is $\delta>0$ such that $\|B_\nu-B_{t\boldsymbol\mu(\Zsp)}\|\leq\epsilon$ whenever $0\leq t\leq1$ and $\|\nu-t\boldsymbol\mu(\Zsp)\|_{C^2}\leq\delta$. Taking $\nu=t\hat{\boldsymbol\mu}_n(\Zsp)$ gives the convergence in probability.
\end{proof}

\subsubsection{Proof of \texorpdfstring{\Cref{thm:shape-learning}}{the theorem}}
\label{app:sobolev-proof}

\begin{proof}[Proof of \Cref{thm:shape-learning}]
  By \Cref{lem:sobolev-representation}(ii), the empirical games, the Shapley density and SHAPE are the same whether the games are viewed on $C^1(\Theta;\mathbb R^d)$ or on $\mathcal W$. By \Cref{lem:sobolev-representation}(i) and \Cref{lem:sobolev}, both games, viewed on $\mathcal W$, satisfy \Cref{def:type-2}, and \Cref{prop:erm-conditions,prop:flow-conditions} show that they also satisfy \Cref{def:diagonal-smoothness} and the additional condition of \Cref{cor:confidence-intervals}. \Cref{thm:plug-in,cor:confidence-intervals} therefore apply, and \Cref{prop:erm-density,prop:flow-density} give the Shapley density.
\end{proof}

\section{Convergence of Data Shapley}
\label{app:data-shapley}

This appendix proves \Cref{thm:data-shapley-limit} and its extension to semivalues in \Cref{rem:semivalues}. \Cref{app:data-shapley-convergence} states a convergence theorem for general vector measure games, and \Cref{app:data-shapley-proofs} proves it. \Cref{app:data-shapley-limit-proof} verifies its conditions for penalized risk minimization and gradient flow.

We state the results of this appendix for general semivalues. Let $\xi$ be a probability measure on $[0,1]$. As in \Cref{rem:semivalues}, the semivalue of data point $i$ with weight $\xi$ and its population counterpart \eqref{eq:semivalue-density} are
\begin{equation}
  \phi_i^{U_n,\xi}=\int_0^1\mathbb E_{S_t}\bigl[U_n(S_t\cup\{i\})-U_n(S_t)\bigr]\,d\xi(t),
  \qquad
  \shd^{U,\xi}(z)=\int_0^1D\rho\bigl(t\boldsymbol\mu(\Zsp)\bigr)[g(z)]\,d\xi(t),
  \label{eq:semivalue-pair}
\end{equation}
where $S_t\subseteq[n]\setminus\{i\}$ contains each $j\neq i$ independently with probability $t$, as in \eqref{eq:owen}. Setting $\xi$ to the uniform distribution on $[0,1]$ gives the Shapley value $\phi_i^{U_n}$ and the Shapley density $\shd^U$, so each result below applies to Shapley values as a special case.

\subsection{A convergence theorem for vector measure games}
\label{app:data-shapley-convergence}

The empirical game \eqref{eq:empirical-game} requires the embedding $\boldsymbol\mu_n(S)$ of every subset $S\subseteq[n]$ to lie in the domain of $\rho$. Data Shapley evaluates $\rho$ at all of these embeddings, and many of them lie far from the segment $\{t\boldsymbol\mu(\Zsp):0\leq t\leq1\}$, on which the Shapley density evaluates $D\rho$. The following assumption controls $D\rho$ on a set that contains every subset embedding with probability tending to one, and it compares $D\rho$ there only with its values on the segment. A functional $p\colon\Vsp\to[0,\infty)$ is \emph{sublinear} if $p(v+w)\leq p(v)+p(w)$ and $p(av)=a\,p(v)$ for all $v,w\in\Vsp$ and $a\geq0$.

\begin{assumption}[Lipschitz derivative toward the segment on a budget set]
  \label{ass:budget-lipschitz}
  There are a closed convex cone $\mathcal K\subseteq\Vsp$ that contains $g(z)$ for every $z\in\Zsp$, continuous sublinear functionals $p_1,\ldots,p_J$ on $\Vsp$ with constants $B_j>\int_{\Zsp}p_j(g)\,d\mathbb P$, and a constant $L<\infty$ with the following property. The map $\rho$ is differentiable on an open set containing the \emph{budget set}
  \begin{equation}
    \mathcal C=\bigl\{m\in\mathcal K:\ p_j(m)\leq B_j\text{ for }j=1,\ldots,J\bigr\},
    \label{eq:budget-set}
  \end{equation}
  and
  \begin{equation}
    \bigl\|D\rho(m)-D\rho\bigl(t\boldsymbol\mu(\Zsp)\bigr)\bigr\|_{\Vsp^*}\leq L\bigl\|m-t\boldsymbol\mu(\Zsp)\bigr\|,
    \qquad m\in\mathcal C,\ 0\leq t\leq1.
    \label{eq:lipschitz-budget}
  \end{equation}
\end{assumption}

The cone records structure shared by all data points, such as the convexity of the loss, and the functionals $p_j$ bound the sizes of an embedding on which $D\rho$ depends. Both conditions pass from data points to subsets, because each $\boldsymbol\mu_n(S)$ is a nonnegative combination of the $g(z_j)$. \Cref{lem:budget-erm,lem:budget-flow} construct $\mathcal K$ and the $p_j$ for the two learning procedures.

\begin{lemma}[Budget sets contain the subset embeddings]
  \label{lem:budget-set}
  Under \Cref{ass:budget-lipschitz}, the set $\mathcal C$ is convex and contains the segment $\{t\boldsymbol\mu(\Zsp):0\leq t\leq1\}$. With probability tending to one as $n\to\infty$, it also contains $\boldsymbol\mu_n(S)$ for every $S\subseteq[n]$.
\end{lemma}

\begin{theorem}[Convergence of semivalues]
  \label{thm:data-shapley-convergence}
  Let $U=\rho\circ\boldsymbol\mu$ be a vector measure game that satisfies the condition of \Cref{def:shapley-density} and \Cref{def:type-2,ass:budget-lipschitz}. Then, for every probability measure $\xi$ on $[0,1]$, the following hold as $n\to\infty$.
  \begin{enumerate}[label=(\roman*)]
    \item $n\phi_i^{U_n,\xi}=\shd^{U,\xi}(z_i)+O_p(n^{-1/2})$ for each $i$.
    \item $\displaystyle\frac1n\sum_{i=1}^n\bigl\{n\phi_i^{U_n,\xi}-\shd^{U,\xi}(z_i)\bigr\}^2=O_p(n^{-1})$.
    \item For every bounded measurable function $h\colon\Zsp\to\mathbb R$,
      \[
        \sum_{i=1}^n\phi_i^{U_n,\xi}h(z_i)-\int_{\Zsp}h\,\shd^{U,\xi}\,d\mathbb P=O_p(n^{-1/2}).
      \]
  \end{enumerate}
\end{theorem}

For uniform $\xi$, parts~(i) and~(ii) are the conclusions of \Cref{thm:data-shapley-limit}, and part~(iii) with $h=\mathbf 1_{\mathcal S}$ gives \eqref{eq:fgsv-limit}. Unlike \Cref{thm:plug-in}, the theorem does not require $\rho$ to be twice differentiable, because the Lipschitz condition \eqref{eq:lipschitz-budget} already gives the rate $n^{-1/2}$.

\subsection{Proofs of \texorpdfstring{\Cref{lem:budget-set} and \Cref{thm:data-shapley-convergence}}{Lemma D.1 and Theorem D.1}}
\label{app:data-shapley-proofs}

\begin{proof}[Proof of \Cref{lem:budget-set}]
  The cone $\mathcal K$ is convex, and each set $\{m:p_j(m)\leq B_j\}$ is convex because $p_j$ is sublinear, so $\mathcal C$ is convex. By the Hahn--Banach theorem, each $p_j$ is the supremum of the continuous linear functionals $f\leq p_j$. For such $f$, $f(\boldsymbol\mu(\Zsp))=\int f(g)\,d\mathbb P\leq\int p_j(g)\,d\mathbb P$, and hence $p_j(t\boldsymbol\mu(\Zsp))=t\,p_j(\boldsymbol\mu(\Zsp))\leq\int p_j(g)\,d\mathbb P<B_j$ for $0\leq t\leq1$. Membership in $\mathcal K$ is the remaining condition in \eqref{eq:budget-set}, and since $\mathcal K$ is a cone, it suffices to show that $\boldsymbol\mu(\Zsp)\in\mathcal K$. Otherwise, the Hahn--Banach separation theorem gives a continuous linear functional $f$ and a constant $c$ with $f\geq c$ on $\mathcal K$ and $f(\boldsymbol\mu(\Zsp))<c$. Since $g(z)\in\mathcal K$ for every $z\in\Zsp$, this contradicts $f(\boldsymbol\mu(\Zsp))=\int f(g)\,d\mathbb P\geq c$. Hence $t\boldsymbol\mu(\Zsp)\in\mathcal C$ for $0\leq t\leq1$.

  Each $\boldsymbol\mu_n(S)$ is a nonnegative combination of points of $\mathcal K$ and therefore lies in $\mathcal K$. Since $p_j$ is sublinear and nonnegative,
  \begin{equation*}
    p_j\bigl(\boldsymbol\mu_n(S)\bigr)\leq\frac1n\sum_{k\in S}p_j\bigl(g(z_k)\bigr)\leq\frac1n\sum_{k=1}^np_j\bigl(g(z_k)\bigr)
  \end{equation*}
  for every $S\subseteq[n]$. Because $p_j$ is continuous and sublinear, $p_j(v)\leq c_j\|v\|$ for a constant $c_j$, so $p_j(g)$ is integrable. By the law of large numbers, the right-hand side converges almost surely to $\int p_j(g)\,d\mathbb P<B_j$, which proves the second claim.
\end{proof}

\begin{proof}[Proof of \Cref{thm:data-shapley-convergence}]
  Write $\boldsymbol\mu=\boldsymbol\mu(\Zsp)$, and let $E_n$ be the event that $\boldsymbol\mu_n(S)\in\mathcal C$ for every $S\subseteq[n]$, which has probability tending to one by \Cref{lem:budget-set}. On $E_n$, the empirical game $U_n$ is well defined. Since $\mathcal C$ is convex, it also contains the segment from $\boldsymbol\mu_n(S)$ to $\boldsymbol\mu_n(S\cup\{i\})=\boldsymbol\mu_n(S)+g(z_i)/n$ for every $S\subseteq[n]\setminus\{i\}$. The fundamental theorem of calculus therefore gives
  \begin{equation*}
    U_n(S\cup\{i\})-U_n(S)=\frac1n\int_0^1D\rho\Bigl(\boldsymbol\mu_n(S)+\frac sn g(z_i)\Bigr)[g(z_i)]\,ds.
  \end{equation*}
  By \eqref{eq:semivalue-pair} and this identity, on $E_n$,
  \begin{align*}
    n\phi_i^{U_n,\xi}-\shd^{U,\xi}(z_i)
    &=\int_0^1\mathbb E_{S_t}\bigl[nU_n(S_t\cup\{i\})-nU_n(S_t)\bigr]\,d\xi(t)-\int_0^1D\rho(t\boldsymbol\mu)[g(z_i)]\,d\xi(t)\\
    &=\int_0^1\mathbb E_{S_t}\biggl[\int_0^1\Bigl\{D\rho\Bigl(\boldsymbol\mu_n(S_t)+\frac sn g(z_i)\Bigr)-D\rho(t\boldsymbol\mu)\Bigr\}[g(z_i)]\,ds\biggr]\,d\xi(t).
  \end{align*}
  For $0\leq s\leq1$, the point $\boldsymbol\mu_n(S_t)+sg(z_i)/n$ lies on the segment from $\boldsymbol\mu_n(S_t)$ to $\boldsymbol\mu_n(S_t\cup\{i\})$, and hence in $\mathcal C$ on $E_n$. Therefore,
  \begin{align}
    \bigl|n\phi_i^{U_n,\xi}-\shd^{U,\xi}(z_i)\bigr|
    &\leq\|g(z_i)\|\int_0^1\mathbb E_{S_t}\biggl[\int_0^1\Bigl\|D\rho\Bigl(\boldsymbol\mu_n(S_t)+\frac sn g(z_i)\Bigr)-D\rho(t\boldsymbol\mu)\Bigr\|_{\Vsp^*}\,ds\biggr]\,d\xi(t)\nonumber\\
    &\leq L\|g(z_i)\|\int_0^1\mathbb E_{S_t}\biggl[\int_0^1\Bigl\|\boldsymbol\mu_n(S_t)-t\boldsymbol\mu+\frac sn g(z_i)\Bigr\|\,ds\biggr]\,d\xi(t)\nonumber\\
    &\leq L\|g(z_i)\|A_{n,i}+\frac Ln\|g(z_i)\|^2,
    \label{eq:semivalue-error}
  \end{align}
  where $A_{n,i}=\int_0^1\mathbb E_{S_t}\|\boldsymbol\mu_n(S_t)-t\boldsymbol\mu\|\,d\xi(t)$. The second inequality follows from \eqref{eq:lipschitz-budget}, and the third from the triangle inequality, $s\leq1$ and $\xi([0,1])=1$.

  We next bound $A_{n,i}$. In the rest of the proof, $a\lesssim b$ means that $a$ is at most $b$ times a factor that depends only on the type~2 constant of $\Vsp$ and on $\int\|g\|^2\,d\mathbb P$, and not on $t$, $n$ or $i$. By the definition of $S_t$, the indicators $\mathbf 1_{S_t}(j)$, $j\neq i$, are independent Bernoulli($t$) variables, independent of the sample. The pairs $(z_j,\mathbf 1_{S_t}(j))$, $j\neq i$, are therefore independent and identically distributed, and $\mathbb E\{\mathbf 1_{S_t}(j)\,g(z_j)\}=t\boldsymbol\mu$. Since $\boldsymbol\mu_n(S_t)=n^{-1}\sum_{j\neq i}\mathbf 1_{S_t}(j)\,g(z_j)$,
  \begin{equation*}
    \boldsymbol\mu_n(S_t)-t\boldsymbol\mu
    =\frac{n-1}n\Bigl\{\frac1{n-1}\sum_{j\neq i}\mathbf 1_{S_t}(j)\,g(z_j)-t\boldsymbol\mu\Bigr\}-\frac tn\,\boldsymbol\mu.
  \end{equation*}
  \Cref{lem:embedding-rate}, applied to these $n-1$ pairs and the function $(z,b)\mapsto b\,g(z)$, shows that the term in braces has second moment $\lesssim1/(n-1)$. This holds because each centred summand $\mathbf 1_{S_t}(j)\,g(z_j)-t\boldsymbol\mu$ has second moment at most $4\int\|g\|^2\,d\mathbb P$, by $\|\boldsymbol\mu\|^2\leq\int\|g\|^2\,d\mathbb P$. With $(a+b)^2\leq2a^2+2b^2$, this gives, for $n\geq2$,
  \begin{equation*}
    \mathbb E\|\boldsymbol\mu_n(S_t)-t\boldsymbol\mu\|^2
    \lesssim\frac1{n-1}+\frac1{n^2}
    \lesssim\frac1n.
  \end{equation*}
  Jensen's inequality then gives $\mathbb EA_{n,i}^2\lesssim1/n$. Moreover, $A_{n,i}$ depends only on the $z_j$ with $j\neq i$, so it is independent of $z_i$.

  \emph{Part~(i).} Since $\mathbb EA_{n,i}^2\lesssim1/n$, we have $A_{n,i}=O_p(n^{-1/2})$. Part~(i) follows from \eqref{eq:semivalue-error}, because $\|g(z_i)\|=O_p(1)$ and $E_n$ has probability tending to one.

  \emph{Part~(ii).} By \eqref{eq:semivalue-error} and the inequality $(a+b)^2\leq2a^2+2b^2$, on $E_n$,
  \begin{equation*}
    \frac1n\sum_{i=1}^n\bigl\{n\phi_i^{U_n,\xi}-\shd^{U,\xi}(z_i)\bigr\}^2
    \leq\frac{2L^2}n\sum_{i=1}^n\|g(z_i)\|^2A_{n,i}^2
    +\frac{2L^2}n\cdot\max_{1\leq i\leq n}\frac{\|g(z_i)\|^2}n\cdot\frac1n\sum_{i=1}^n\|g(z_i)\|^2.
  \end{equation*}
  Since $A_{n,i}$ is independent of $z_i$, $\mathbb E\{\|g(z_i)\|^2A_{n,i}^2\}=\int\|g\|^2\,d\mathbb P\cdot\mathbb EA_{n,i}^2\lesssim1/n$, so the first term is $O_p(n^{-1})$ by Markov's inequality. In the second term, the average of the $\|g(z_i)\|^2$ converges by the law of large numbers, and $\max_i\|g(z_i)\|^2/n\to0$ in probability, because $n\,\mathbb P(\|g\|^2>\varepsilon n)\leq\varepsilon^{-1}\int_{\{\|g\|^2>\varepsilon n\}}\|g\|^2\,d\mathbb P\to0$ for every $\varepsilon>0$. Hence the second term is $o_p(n^{-1})$.

  \emph{Part~(iii).} Write
  \begin{align*}
    \sum_{i=1}^n\phi_i^{U_n,\xi}h(z_i)-\int h\,\shd^{U,\xi}\,d\mathbb P
    &=\frac1n\sum_{i=1}^nh(z_i)\bigl\{n\phi_i^{U_n,\xi}-\shd^{U,\xi}(z_i)\bigr\}\\
    &\quad+\biggl\{\frac1n\sum_{i=1}^nh(z_i)\shd^{U,\xi}(z_i)-\int h\,\shd^{U,\xi}\,d\mathbb P\biggr\}.
  \end{align*}
  By the Cauchy--Schwarz inequality, the first term is at most $\sup|h|$ times the square root of the left-hand side of part~(ii), and hence $O_p(n^{-1/2})$. The second term is an average of independent mean-zero variables. By \eqref{eq:lipschitz-budget} with $m=s\boldsymbol\mu$, the map $t\mapsto D\rho(t\boldsymbol\mu)$ is Lipschitz, so $|\shd^{U,\xi}(z)|\leq\sup_{0\leq t\leq1}\|D\rho(t\boldsymbol\mu)\|_{\Vsp^*}\|g(z)\|$, and these variables have finite variance by \Cref{def:type-2}. Chebyshev's inequality shows that the second term is $O_p(n^{-1/2})$.
\end{proof}

\subsection{Proof of \texorpdfstring{\Cref{thm:data-shapley-limit}}{Theorem 1}}
\label{app:data-shapley-limit-proof}

\Cref{thm:data-shapley-limit} follows from \Cref{thm:data-shapley-convergence} once each learning procedure is a vector measure game that satisfies \Cref{def:shapley-density,def:type-2,ass:budget-lipschitz}. As in \Cref{app:sobolev-representation}, we represent both procedures as games on a Sobolev space $\mathcal W$. By \Cref{lem:sobolev-representation,lem:sobolev}, this representation satisfies the first two conditions and leaves the Shapley values $\phi_i^{U_n}$ and the Shapley density unchanged. The remaining condition, \Cref{ass:budget-lipschitz}, is verified in \Cref{lem:budget-erm} for PRM and in \Cref{lem:budget-flow} for gradient flow. We first fix notation and record bounds on elements of $\mathcal W$ that both proofs use.

Let $\Theta$, $r$ and $\mathcal O$ be as in \Cref{app:examples}, and let $\mathcal W=W^{2,p}(\Theta;\mathbb R^d)$ with $p\geq2$ and $p>d$. On $\mathcal W$, the embedding is $g(z)=\nabla_\theta\ell(z,\cdot)$, the map $\rho$ is restricted to $\mathcal O\cap\mathcal W$, and $C_{\mathcal W}$ denotes the constant in \eqref{eq:sobolev-embedding}. For gradient flow, we take $b=0$ in \Cref{ass:flow-loss}, as in \Cref{app:flow-game}. By \Cref{lem:c2-convergence}, $\boldsymbol\mu=\boldsymbol\mu(\Zsp)$ is twice continuously differentiable on $\Theta$, so $M_2=\sup_{\theta\in\Theta}\|\boldsymbol\mu''(\theta)\|$ is finite.

By \eqref{eq:sobolev-embedding}, $\sup_{\theta\in\Theta}\|k(\theta)\|_2$ and $\sup_{\theta\in\Theta}\|k'(\theta)\|_{\mathrm{op}}$ are at most $C_{\mathcal W}\|k\|_{\mathcal W}$ for every $k\in\mathcal W$. Since $\Theta$ is convex, the mean value inequality then gives, for $k\in\mathcal W$ and $\theta,\tilde\theta\in\Theta$,
\begin{equation}
  \|k(\theta)\|_2\leq C_{\mathcal W}\|k\|_{\mathcal W},
  \qquad
  \|k(\theta)-k(\tilde\theta)\|_2\leq C_{\mathcal W}\|k\|_{\mathcal W}\|\theta-\tilde\theta\|_2.
  \label{eq:evaluation-bounds}
\end{equation}

In the following proofs, $a\lesssim b$ means that $a$ is at most $b$ times a factor that depends only on $\lambda$, $T$, $r$, $C_{\mathcal W}$, $M_2$, the $B_j$ and $\mathcal E$, and not on $m$, $t$ or $k$.

\begin{lemma}[Budget set for penalized risk minimization]
  \label{lem:budget-erm}
  Under the conditions of \Cref{thm:data-shapley-limit} for the game of \Cref{exp:erm-game}, \Cref{ass:budget-lipschitz} holds on $\mathcal W$ with the following choices. $\mathcal K$ is the set of $m\in\mathcal W$ for which $m'(\theta)+m'(\theta)^\top$ is positive semidefinite for every $\theta\in\Theta$, $J=1$, $p_1(m)=\|m(\theta_0)\|_2$, and $\int\|\nabla_\theta\ell(z,\theta_0)\|_2\,d\mathbb P(z)<B_1<\lambda r$. Such a constant $B_1$ exists by \eqref{eq:erm-theta}.
\end{lemma}

\begin{proof}[Proof of \Cref{lem:budget-erm}]
  \emph{Cone and functional.} The set $\mathcal K$ is a convex cone, and it is closed because $m\mapsto m'(\theta)$ is continuous. The functional $p_1$ is a seminorm with $p_1\leq C_{\mathcal W}\|\cdot\|_{\mathcal W}$, so it is continuous. Every $g(z)$ lies in $\mathcal K$, because $\nabla_\theta^2\ell(z,\theta)$ is positive semidefinite by the convexity of $\ell$, and $\int p_1(g)\,d\mathbb P<B_1$ by the choice of $B_1$.

  \emph{Domain.} Let $m\in\mathcal C$. Since the symmetric part of $m'$ is positive semidefinite and $\Theta$ is convex, the mean value theorem gives $\langle m(\theta)-m(\tilde\theta),\theta-\tilde\theta\rangle\geq0$ for $\theta,\tilde\theta\in\Theta$. Hence $\kappa(m)\geq\lambda$ in \eqref{eq:erm-domain}, and $\|m(\theta_0)\|_2\leq B_1<\lambda r\leq r\kappa(m)$, so $m\in\mathcal O$.

  \emph{Lipschitz bound.} Let $m\in\mathcal C$ and $\nu=t\boldsymbol\mu$ with $0\leq t\leq1$. Since $\nu\in\mathcal C$, the previous step gives $\kappa(\nu)\geq\lambda$, so \Cref{lem:erm-first-order}(i) gives $\|G_m^{-1}\|\leq1/\lambda$ and $\|G_\nu^{-1}\|\leq1/\lambda$. Subtract the equations $m(\theta_m)+\lambda(\theta_m-\theta_0)=0$ and $\nu(\theta_\nu)+\lambda(\theta_\nu-\theta_0)=0$ and take the inner product with $\theta_m-\theta_\nu$. The monotonicity of $m$ then gives
  \begin{equation*}
    \lambda\|\theta_m-\theta_\nu\|_2^2\leq\bigl\langle\nu(\theta_\nu)-m(\theta_\nu),\theta_m-\theta_\nu\bigr\rangle,
    \qquad\text{so}\qquad
    \|\theta_m-\theta_\nu\|_2\leq\frac{C_{\mathcal W}}\lambda\|m-\nu\|_{\mathcal W}.
  \end{equation*}
  Since $G_m-G_\nu=(m-\nu)'(\theta_m)+\nu'(\theta_m)-\nu'(\theta_\nu)$, we have $\|G_m-G_\nu\|\leq C_{\mathcal W}\|m-\nu\|_{\mathcal W}+M_2\|\theta_m-\theta_\nu\|_2\lesssim\|m-\nu\|_{\mathcal W}$. Hence $\|G_m^{-1}-G_\nu^{-1}\|=\|G_m^{-1}(G_\nu-G_m)G_\nu^{-1}\|\lesssim\|m-\nu\|_{\mathcal W}$. By \Cref{lem:erm-first-order}(ii), for $k\in\mathcal W$,
  \begin{align*}
    D\rho(\nu)[k]-D\rho(m)[k]
    &=\bigl\{\nabla\mathcal E(\theta_m)-\nabla\mathcal E(\theta_\nu)\bigr\}^\top G_m^{-1}k(\theta_m)
    +\nabla\mathcal E(\theta_\nu)^\top\bigl\{G_m^{-1}-G_\nu^{-1}\bigr\}k(\theta_m)\\
    &\quad+\nabla\mathcal E(\theta_\nu)^\top G_\nu^{-1}\bigl\{k(\theta_m)-k(\theta_\nu)\bigr\}.
  \end{align*}
  Since $\nabla\mathcal E$ is bounded and Lipschitz on $\Theta$, the bounds above and \eqref{eq:evaluation-bounds} show that each term is $\lesssim\|m-\nu\|_{\mathcal W}\|k\|_{\mathcal W}$. This proves \eqref{eq:lipschitz-budget}.
\end{proof}

\begin{lemma}[Budget set for gradient flow]
  \label{lem:budget-flow}
  Under the conditions of \Cref{thm:data-shapley-limit} for the game of \Cref{exp:gradient-flow-game}, \Cref{ass:budget-lipschitz} holds on $\mathcal W$ with the following choices. $\mathcal K$ is the set of $m\in\mathcal W$ for which $m'(\theta)$ is symmetric for every $\theta\in\Theta$, $J=2$, and
  \begin{equation*}
    p_1(m)=\sup_{\theta\in\Theta}\bigl\{-f_m(\theta)\bigr\},
    \qquad
    p_2(m)=\sup_{\theta\in\Theta}\|m'(\theta)\|_{\mathrm{op}},
  \end{equation*}
  where $f_m(\theta)=\int_0^1m(\theta_0+s(\theta-\theta_0))^\top(\theta-\theta_0)\,ds$. The constants satisfy $\int\ell(z,\theta_0)\,d\mathbb P(z)<B_1<r^2/T$ and $B_2>\int\sup_{\theta\in\Theta}\|\nabla_\theta^2\ell(z,\theta)\|_{\mathrm{op}}\,d\mathbb P(z)$. Such a constant $B_1$ exists by \eqref{eq:flow-theta}.
\end{lemma}

\begin{proof}[Proof of \Cref{lem:budget-flow}]
  \emph{Cone and functionals.} Since $m\mapsto m'(\theta)$ is continuous, $\mathcal K$ is a closed linear subspace of $\mathcal W$, and in particular a closed convex cone. The functional $p_1$ is the supremum of the linear functionals $m\mapsto-f_m(\theta)$, each Lipschitz on $\mathcal W$ with constant $rC_{\mathcal W}$. Hence $p_1$ is sublinear and Lipschitz with the same constant, and $p_1(m)\geq-f_m(\theta_0)=0$. The functional $p_2$ is a seminorm with $p_2\leq C_{\mathcal W}\|\cdot\|_{\mathcal W}$. Every $g(z)$ lies in $\mathcal K$, because $\nabla_\theta^2\ell(z,\theta)$ is symmetric. It remains to check that $B_j>\int p_j(g)\,d\mathbb P$ for $j=1,2$. The fundamental theorem of calculus, applied to $s\mapsto\ell(z,\theta_0+s(\theta-\theta_0))$, gives $f_{g(z)}(\theta)=\ell(z,\theta)-\ell(z,\theta_0)$. Since $\ell\geq0$, we have $-f_{g(z)}(\theta)\leq\ell(z,\theta_0)$ for every $\theta\in\Theta$. Hence $p_1(g(z))\leq\ell(z,\theta_0)$, and $\int p_1(g)\,d\mathbb P<B_1$ by the choice of $B_1$. The second functional is $p_2(g(z))=\sup_{\theta\in\Theta}\|\nabla_\theta^2\ell(z,\theta)\|_{\mathrm{op}}$, which has a finite second moment by the moment condition of \Cref{thm:data-shapley-limit} with $R=r$. Its mean is therefore finite, and a constant $B_2$ as in the lemma exists.

  \emph{Domain.} Let $m\in\mathcal C$. Differentiating under the integral and using the symmetry of $m'$ gives, for $\theta\in\Theta$,
  \begin{align*}
    \nabla f_m(\theta)
    &=\int_0^1\Bigl\{m\bigl(\theta_0+s(\theta-\theta_0)\bigr)+s\,m'\bigl(\theta_0+s(\theta-\theta_0)\bigr)(\theta-\theta_0)\Bigr\}\,ds\\
    &=\int_0^1\frac{d}{ds}\Bigl\{s\,m\bigl(\theta_0+s(\theta-\theta_0)\bigr)\Bigr\}\,ds
    =m(\theta).
  \end{align*}
  Let $\vartheta$ be the solution on $[0,T]$ of the extended equation \eqref{eq:flow-extended-nu} with $\nu$ replaced by $m$, which exists by \Cref{lem:picard-lindelof}. As long as $\vartheta$ stays in $\Theta$, it solves $d\vartheta/d\tau=-m(\vartheta)$, so $df_m(\vartheta(\tau))/d\tau=-\|d\vartheta/d\tau\|_2^2$. Since $f_m(\theta_0)=0$, the Cauchy--Schwarz inequality gives
  \begin{equation*}
    \|\vartheta(\tau)-\theta_0\|_2^2
    \leq\tau\int_0^\tau\Bigl\|\frac{d\vartheta}{ds}\Bigr\|_2^2\,ds
    =-\tau f_m\bigl(\vartheta(\tau)\bigr)
    \leq Tp_1(m)\leq TB_1<r^2.
  \end{equation*}
  Hence $\vartheta$ never reaches the boundary of $\Theta$, it solves \eqref{eq:flow-learning-map}, and $m\in\mathcal O$ by \eqref{eq:flow-domain}.

  \emph{Lipschitz bound.} Let $m\in\mathcal C$ and $\nu=t\boldsymbol\mu$ with $0\leq t\leq1$, so that $\nu\in\mathcal C\subseteq\mathcal O$. Let $\vartheta_m$ and $\vartheta_\nu$ solve \eqref{eq:flow-learning-map}, and let $a_m$ and $a_\nu$ solve the adjoint equation \eqref{eq:flow-adjoint}. Both $m$ and $\nu$ are Lipschitz on $\Theta$ with constant $B_2$, because $p_2\leq B_2$ on $\mathcal C$. Gr\"onwall's inequality and \Cref{lem:flow-first-order}(i) give
  \begin{equation*}
    \max_{0\leq\tau\leq T}\|\vartheta_m(\tau)-\vartheta_\nu(\tau)\|_2\leq Te^{B_2T}C_{\mathcal W}\|m-\nu\|_{\mathcal W},
    \qquad
    \max_{0\leq s\leq T}\|a_\nu(s)\|_2\leq e^{B_2T}\sup_{\theta\in\Theta}\|\nabla\mathcal E(\theta)\|_2.
  \end{equation*}
  The difference $a_m-a_\nu$ solves
  \begin{align*}
    \frac{d}{ds}\bigl\{a_m(s)-a_\nu(s)\bigr\}&=m'\bigl(\vartheta_m(s)\bigr)^\top\bigl\{a_m(s)-a_\nu(s)\bigr\}+\Bigl\{m'\bigl(\vartheta_m(s)\bigr)-\nu'\bigl(\vartheta_\nu(s)\bigr)\Bigr\}^\top a_\nu(s),\\
    a_m(T)-a_\nu(T)&=\nabla\mathcal E\bigl(\vartheta_m(T)\bigr)-\nabla\mathcal E\bigl(\vartheta_\nu(T)\bigr).
  \end{align*}
  Since $\|m'(\vartheta_m)-\nu'(\vartheta_\nu)\|\leq C_{\mathcal W}\|m-\nu\|_{\mathcal W}+M_2\|\vartheta_m-\vartheta_\nu\|_2$ and $\nabla\mathcal E$ is Lipschitz on $\Theta$, Gr\"onwall's inequality applied backward from $s=T$ gives $\max_s\|a_m(s)-a_\nu(s)\|_2\lesssim\|m-\nu\|_{\mathcal W}$. By \Cref{lem:flow-first-order}(ii), for $k\in\mathcal W$,
  \begin{equation*}
    D\rho(\nu)[k]-D\rho(m)[k]
    =\int_0^T\Bigl[\bigl\{a_m(s)-a_\nu(s)\bigr\}^\top k\bigl(\vartheta_m(s)\bigr)+a_\nu(s)^\top\bigl\{k\bigl(\vartheta_m(s)\bigr)-k\bigl(\vartheta_\nu(s)\bigr)\bigr\}\Bigr]\,ds.
  \end{equation*}
  By \eqref{eq:evaluation-bounds} and the bounds above, the right-hand side is $\lesssim\|m-\nu\|_{\mathcal W}\|k\|_{\mathcal W}$, which proves \eqref{eq:lipschitz-budget}.
\end{proof}

\begin{proof}[Proof of \Cref{thm:data-shapley-limit}]
  By \Cref{lem:sobolev-representation} and \Cref{lem:sobolev}, the game on $\mathcal W$ satisfies \Cref{def:type-2}, and $\rho$ is continuously differentiable on the open set $\mathcal O\cap\mathcal W$, which contains the segment $\{t\boldsymbol\mu(\Zsp):0\leq t\leq1\}$. By \Cref{lem:sobolev-representation}(ii), the game on $\mathcal W$ has the same empirical games, and hence the same Data Shapley values, as well as the same Shapley density as the game on $C^1(\Theta;\mathbb R^d)$. \Cref{lem:budget-erm,lem:budget-flow} verify \Cref{ass:budget-lipschitz}. \Cref{thm:data-shapley-convergence} with uniform $\xi$ therefore gives \Cref{thm:data-shapley-limit}, and with general $\xi$ it gives the extension stated in \Cref{rem:semivalues}.
\end{proof}

\section{Proofs of the numerical error bounds}
\label{app:numerical-error}

This appendix proves \Cref{prop:erm-quadrature,prop:flow-discretization}. \Cref{app:numerical-tools} gives error bounds for Gauss--Legendre quadrature and a stability bound for Euler-type recursions. \Cref{app:numerical-erm,app:numerical-flow} combine these bounds with bounds on the derivatives of the fitted paths to prove the two propositions. We treat the fits and the linear systems in \Cref{alg:erm} as solved exactly, so that its numerical error is the error of the quadrature rule. We analyze \Cref{alg:flow} through the forward form \eqref{eq:flow-sum}, which gives the same values as its backward form \eqref{eq:flow-computed}--\eqref{eq:flow-backward}.

Let $\Theta$ be the parameter ball of \Cref{app:examples} for the procedure at hand. For $z'\in\Zsp$ and an integer $q\geq1$, let
\begin{equation*}
  \Lambda_q(z')=\max_{1\leq k\leq q}\sup_{\theta\in\Theta}\|\nabla_\theta^k\ell(z',\theta)\|_{\mathrm{op}},
  \qquad
  \hat\Lambda_q=\frac1n\sum_{j=1}^n\Lambda_q(z_j),
\end{equation*}
where $\|\cdot\|_{\mathrm{op}}$ denotes the operator norm of a multilinear form. Then $\sup_{\theta\in\Theta}\|\nabla^k\widehat L(\theta)\|_{\mathrm{op}}\leq\hat\Lambda_q$ for $k\leq q$, and $\hat\Lambda_q=O_p(1)$ by Markov's inequality whenever $\Lambda_q$ is integrable. For nonnegative $a$ and $b$, $a\lesssim b$ means that $a\leq Rb$ for a random variable $R=O_p(1)$ that does not depend on the evaluation point $z$, the sample index $j$, the number of nodes $m$, the step size $h$ or the step index $k$.

\subsection{Quadrature and Euler recursions}
\label{app:numerical-tools}

Let $s_1<\cdots<s_m$ and $\omega_1,\ldots,\omega_m$ be the Gauss--Legendre nodes and weights on $[0,1]$, and write $Q_m(F)=\sum_{k=1}^m\omega_kF(s_k)$ for a function $F$ on $[0,1]$.

\begin{lemma}[Gauss--Legendre quadrature]
  \label{lem:gauss-legendre}
  Let $F\colon[0,1]\to\mathbb R$.
  \begin{enumerate}[label=(\roman*)]
    \item If $F$ is $\nu+1$ times continuously differentiable for an integer $\nu\geq1$, then, for $m\geq\nu+1$,
    \[
      \Bigl|Q_m(F)-\int_0^1F(s)\,ds\Bigr|\leq m^{-\nu}\sup_{0\leq s\leq1}|F^{(\nu+1)}(s)|.
    \]
    \item If $F$ extends holomorphically to the open region bounded by the ellipse with foci $0$ and $1$ whose semiaxis lengths sum to $\eta/2$, for some $\eta>1$, and $|F|\leq M$ on this region, then
    \[
      \Bigl|Q_m(F)-\int_0^1F(s)\,ds\Bigr|\leq\frac{32M}{15(1-\eta^{-2})\eta^{2m}}.
    \]
  \end{enumerate}
\end{lemma}

\begin{proof}
  Let $f(x)=F((1+x)/2)$ for $-1\leq x\leq1$. The $m$-point Gauss rule on $[-1,1]$ applied to $f$ equals $2Q_m(F)$, and $\int_{-1}^1f(x)\,dx=2\int_0^1F(s)\,ds$, so the error of $Q_m(F)$ is half the error of the Gauss rule for $f$. Parts~(i) and~(ii) follow from \citet[Theorem~4.5]{trefethen2008gauss}, which bounds the error of this rule; in its notation, the rule has $n=m-1$.

  For part~(i), the derivative $f^{(\nu)}$ has the continuous derivative $f^{(\nu+1)}(x)=2^{-\nu-1}F^{(\nu+1)}((1+x)/2)$. Its Chebyshev-weighted variation, defined in \citet[equation~(4.5)]{trefethen2008gauss}, therefore satisfies
  \[
    \int_{-1}^1\frac{|f^{(\nu+1)}(x)|}{\sqrt{1-x^2}}\,dx\leq\pi\,2^{-\nu-1}\sup_{0\leq s\leq1}|F^{(\nu+1)}(s)|.
  \]
  The first bound of \citet[Theorem~4.5]{trefethen2008gauss}, with $k=\nu$, then bounds the error of $Q_m(F)$ by $2^{3-\nu}\sup|F^{(\nu+1)}|/\{15\nu(2m-1-\nu)^\nu\}$. This gives part~(i), because $2m-1-\nu\geq m$ for $m\geq\nu+1$ and $2^{3-\nu}\leq15\nu$.

  For part~(ii), $f$ is holomorphic and bounded by $M$ in the region bounded by the ellipse with foci $\pm1$ whose semiaxis lengths sum to $\eta$. The second bound of \citet[Theorem~4.5]{trefethen2008gauss} gives part~(ii).

\end{proof}

\begin{lemma}[Euler-type recursions]
  \label{lem:euler-recursion}
  Let $y$ be a continuously differentiable map from $[0,T]$ to a Euclidean space, let $h=T/N$ and $\tau_k=kh$, and let
  \[
    \mathrm{osc}_h(y')=\sup\bigl\{\|y'(\tau)-y'(\tau')\|_2:\ \tau,\tau'\in[0,T],\ |\tau-\tau'|\leq h\bigr\}.
  \]
  Suppose that $\tilde y_0=y(0)$ and $\tilde y_{i+1}=\tilde y_i+h(A_i\tilde y_i+b_i)$ for $0\leq i<k$, where the matrices $A_i$ satisfy $\|A_i\|_{\mathrm{op}}\leq a$. Then
  \[
    \|\tilde y_k-y(\tau_k)\|_2\leq e^{aT}\tau_k\max_{0\leq i<k}\bigl\{\|A_iy(\tau_i)+b_i-y'(\tau_i)\|_2+\mathrm{osc}_h(y')\bigr\}.
  \]
\end{lemma}

\begin{proof}
  Let $e_i=\tilde y_i-y(\tau_i)$, and let $\beta_i$ be the quantity in braces. Since $y(\tau_{i+1})=y(\tau_i)+hy'(\tau_i)+\int_{\tau_i}^{\tau_{i+1}}\{y'(s)-y'(\tau_i)\}\,ds$,
  \[
    e_{i+1}=(I+hA_i)e_i+h\bigl\{A_iy(\tau_i)+b_i-y'(\tau_i)\bigr\}-\int_{\tau_i}^{\tau_{i+1}}\bigl\{y'(s)-y'(\tau_i)\bigr\}\,ds,
  \]
  so $\|e_{i+1}\|_2\leq(1+ha)\|e_i\|_2+h\beta_i$. Since $e_0=0$, induction gives $\|e_k\|_2\leq h\sum_{i<k}(1+ha)^{k-1-i}\beta_i\leq e^{aT}kh\max_{i<k}\beta_i$.
\end{proof}

\subsection{Proof of \texorpdfstring{\Cref{prop:erm-quadrature}}{Proposition 4}}
\label{app:numerical-erm}

Let $\Theta$ and $r$ be as in \eqref{eq:erm-theta}. For $0\leq t\leq1$, let $\hat\theta_t$, $\widehat H_t$, $\widehat G_t$ and $\hat a_t$ be as in \eqref{eq:erm-plug-in}; the fit $\hat\theta_t$ is unique because the penalized empirical risk is strictly convex. Let $\Omega_n$ be the event that $n^{-1}\sum_{j=1}^n\|\nabla_\theta\ell(z_j,\theta_0)\|_2<\lambda r$, which has probability tending to one by the law of large numbers and \eqref{eq:erm-theta}. On $\Omega_n$, the argument of Step~1 in the proof of \Cref{prop:erm-vector-measure-game}, with $t\mathbb P_n$ in place of the restriction of $\mathbb P$ to a coalition, shows that $\hat\theta_t$ lies in the interior of $\Theta$ for every $t\in[0,1]$. The convexity of $\ell$ gives $\widehat G_t\succeq\lambda I$, so $\|\widehat G_t^{-1}\|_{\mathrm{op}}\leq1/\lambda$. By \eqref{eq:erm-plug-in},
\begin{equation*}
  \hat\shd_n(z)=\int_0^1f_n(t)\,dt,
  \qquad
  f_n(t)=-\hat a_t^\top\nabla_\theta\ell(z,\hat\theta_t).
\end{equation*}
\Cref{alg:erm} applies $Q_m$ after its change of variable $s\mapsto t(s)$, an increasing bijection of $[0,1]$ onto itself. Its output is $\tilde\shd_{mn}^{\mathrm{PRM}}(z)=Q_m(F_n)$, where $F_n(s)=f_n(t(s))t'(s)$, and $\int_0^1F_n(s)\,ds=\hat\shd_n(z)$. The function $s\mapsto t(s)$ is entire, and its derivatives on bounded sets are bounded by constants that depend only on the scale parameter of \Cref{alg:erm}.

\begin{lemma}[Smoothness of the penalized path]
  \label{lem:erm-path-smoothness}
  Let $q\geq1$ be an integer. Suppose that $\ell(z',\cdot)$ and $\mathcal E$ are $q+2$ and $q+1$ times continuously differentiable on $\Theta$, respectively, for every $z'\in\Zsp$, and that $\Lambda_{q+2}$ is integrable. Then, on $\Omega_n$, $f_n$ is $q$ times continuously differentiable on $[0,1]$, and $\sup_{0\leq t\leq1}|f_n^{(p)}(t)|\lesssim\Lambda_{q+1}(z)$ for $0\leq p\leq q$.
\end{lemma}

\begin{proof}
  The map $\Psi(t,\theta)=t\nabla\widehat L(\theta)+\lambda(\theta-\theta_0)$ is $q+1$ times continuously differentiable on $\mathbb R\times\Theta^\circ$, where $\Theta^\circ$ is the interior of $\Theta$. Moreover, $\Psi(t,\hat\theta_t)=0$, and the partial derivative of $\Psi$ in $\theta$ at $(t,\hat\theta_t)$ is the invertible matrix $\widehat G_t$. By the implicit function theorem and the uniqueness of $\hat\theta_t$, the path $t\mapsto\hat\theta_t$ is $q+1$ times continuously differentiable on $[0,1]$. Differentiating $\Psi(t,\hat\theta_t)=0$ once gives $\hat\theta_t'=-\widehat G_t^{-1}\nabla\widehat L(\hat\theta_t)$. Differentiating it $p\leq q+1$ times shows that $\widehat G_t\hat\theta_t^{(p)}$ is a sum, with coefficients that depend only on $p$, of terms $\nabla^i\widehat L(\hat\theta_t)[\hat\theta_t^{(p_1)},\ldots,\hat\theta_t^{(p_{i-1})}]$, possibly multiplied by $t$, with $i\leq p+1$ and $p_1,\ldots,p_{i-1}<p$. Since $\|\widehat G_t^{-1}\|_{\mathrm{op}}\leq1/\lambda$ and $\sup_{\Theta}\|\nabla^i\widehat L\|_{\mathrm{op}}\leq\hat\Lambda_{q+2}$ for $i\leq q+2$, induction on $p$ gives $\sup_t\|\hat\theta_t^{(p)}\|_2\lesssim1$ for $p\leq q+1$.

  Since $(\widehat G_t^{-1})'=-\widehat G_t^{-1}\widehat G_t'\widehat G_t^{-1}$ and $\widehat G_t=t\nabla^2\widehat L(\hat\theta_t)+\lambda I$, the chain rule and these bounds show that the derivatives of order at most $q$ of $\widehat G_t^{-1}$ and of $\hat a_t=\widehat G_t^{-1}\nabla\mathcal E(\hat\theta_t)$ are $\lesssim1$. They involve derivatives of $\widehat L$ of order at most $q+2$, which are bounded on $\Theta$ by $\hat\Lambda_{q+2}$, and derivatives of $\mathcal E$ of order at most $q+1$, which are bounded on $\Theta$ by continuity. Likewise, the derivatives of order at most $q$ of $\nabla_\theta\ell(z,\hat\theta_t)$ are $\lesssim\Lambda_{q+1}(z)$. The Leibniz rule applied to $f_n(t)=-\hat a_t^\top\nabla_\theta\ell(z,\hat\theta_t)$ completes the proof.
\end{proof}

\begin{proof}[Proof of \Cref{prop:erm-quadrature}(i)]
  Under the conditions of part~(i), \Cref{lem:erm-path-smoothness} applies with $q=\nu+1$. By the chain rule and the Leibniz rule, $F_n^{(\nu+1)}(s)$ is a combination of the derivatives $f_n^{(p)}(t(s))$ with $p\leq\nu+1$, whose coefficients are products of derivatives of $t(\cdot)$ on $[0,1]$. Hence $\sup_{0\leq s\leq1}|F_n^{(\nu+1)}(s)|\lesssim\Lambda_{\nu+2}(z)$ on $\Omega_n$, and \Cref{lem:gauss-legendre}(i) gives, on $\Omega_n$ and for $m\geq\nu+1$,
  \begin{equation}
    \bigl|\tilde\shd_{mn}^{\mathrm{PRM}}(z)-\hat\shd_n(z)\bigr|\lesssim\Lambda_{\nu+2}(z)\,m^{-\nu}.
    \label{eq:erm-numerical-error-smooth}
  \end{equation}
  Therefore $n^{1/2}|\tilde\shd_{mn}^{\mathrm{PRM}}(z)-\hat\shd_n(z)|\lesssim\Lambda_{\nu+2}(z)(n^{1/(2\nu)}/m)^\nu$ on $\Omega_n$. Since $\mathbb P(\Omega_n)\to1$, the numerical error is $o_p(n^{-1/2})$ whenever $m/n^{1/(2\nu)}\to\infty$.
\end{proof}

For part~(ii), we extend $f_n$ to complex $t$. Real vectors and multilinear forms act on $\mathbb C^d$ by complex linearity, and $\|w\|_2$ denotes the Hermitian norm of $w\in\mathbb C^d$.

\begin{lemma}[Analytic continuation of the penalized path]
  \label{lem:erm-path-analytic}
  Suppose that the conditions of \Cref{prop:erm-quadrature}(ii) hold, and let $\bar C=1+\int_{\Zsp}C\,d\mathbb P$ and $\hat C=n^{-1}\sum_{j=1}^nC(z_j)$. There is a constant $\delta>0$, depending only on $\lambda$, $\zeta$ and $\bar C$, with the following property. On $\Omega_n\cap\{\hat C\leq\bar C\}$, the function $f_n$ extends holomorphically to the set $N_\delta$ of complex numbers within distance $\delta$ of $[0,1]$, and
  \[
    |f_n(t)|\leq\frac{32\,C_{\mathcal E}\,C(z)}{\lambda\zeta^2},
    \qquad t\in N_\delta.
  \]
\end{lemma}

\begin{proof}
  \emph{Complex extensions.} Let $\theta_1\in\Theta$. Let $A$ be a real multilinear form, and insert $w=u+iv\in\mathbb C^d$, with $u,v\in\mathbb R^d$, into $l$ of its slots. Expanding by multilinearity writes the result as a sum of $2^l$ real forms, each multiplied by a power of $i$ and each with operator norm at most $\|A\|_{\mathrm{op}}\|w\|_2^l$, so the result has operator norm at most $2^l\|A\|_{\mathrm{op}}\|w\|_2^l$. Since $\|\nabla^{k+1}\widehat L(\theta_1)\|_{\mathrm{op}}\leq\hat C(k+1)!\,\zeta^{-k-1}$, the Taylor series
  \[
    \nabla\widehat L(\theta_1+w)=\sum_{k=0}^\infty\frac1{k!}\nabla^{k+1}\widehat L(\theta_1)[w,\ldots,w,\cdot\,]
  \]
  converges for $\|w\|_2<\zeta/2$ and defines a holomorphic map there. For real $w$ with $\theta_1+w\in\Theta$, Taylor's theorem and the same derivative bounds on the segment from $\theta_1$ to $\theta_1+w$ show that it agrees with $\nabla\widehat L$. Differentiating the series term by term and comparing with $\sum_{k\geq0}(k+1)2^{-k}=4$, $\sum_{k\geq0}(k+1)(k+2)2^{-k}=16$ and $\sum_{k\geq0}(k+1)(k+2)(k+3)2^{-k}=96$ gives, for $\|w\|_2\leq\zeta/4$,
  \[
    \|\nabla\widehat L(\theta_1+w)\|_2\leq\frac{4\hat C}{\zeta},
    \qquad
    \|\nabla^2\widehat L(\theta_1+w)\|_{\mathrm{op}}\leq\frac{16\hat C}{\zeta^2},
    \qquad
    \|\nabla^3\widehat L(\theta_1+w)\|_{\mathrm{op}}\leq\frac{96\hat C}{\zeta^3}.
  \]
  In the same way, $\nabla\mathcal E$ and $\nabla_\theta\ell(z,\cdot)$ extend holomorphically, with $\|\nabla\mathcal E(\theta_1+w)\|_2\leq4C_{\mathcal E}/\zeta$ and $\|\nabla_\theta\ell(z,\theta_1+w)\|_2\leq4C(z)/\zeta$ for $\|w\|_2\leq\zeta/4$.

  \emph{Local solutions.} Let $A_1=4\bar C/\zeta$, $A_2=16\bar C/\zeta^2$ and $A_3=96\bar C/\zeta^3$, and let
  \[
    \varepsilon=\min\Bigl\{\frac\zeta4,\frac{\lambda}{4A_3}\Bigr\},
    \qquad
    \delta=\min\Bigl\{\frac{\lambda}{4A_2},\frac{\lambda\varepsilon}{2A_1}\Bigr\}.
  \]
  Fix $t_0\in[0,1]$ and let $\theta_1=\hat\theta_{t_0}$. On $\{\hat C\leq\bar C\}$, the bounds above hold with $A_1$, $A_2$ and $A_3$. For complex $t$ with $|t-t_0|<\delta$ and $w\in\mathbb C^d$ with $\|w\|_2\leq\varepsilon$, let
  \[
    T_t(w)=-\widehat G_{t_0}^{-1}\Bigl[(t-t_0)\nabla\widehat L(\theta_1+w)+t_0\bigl\{\nabla\widehat L(\theta_1+w)-\nabla\widehat L(\theta_1)-\widehat H_{t_0}w\bigr\}\Bigr].
  \]
  Since $t_0\nabla\widehat L(\theta_1)+\lambda(\theta_1-\theta_0)=0$, a direct computation gives $\Psi(t,\theta_1+w)=\widehat G_{t_0}\{w-T_t(w)\}$, so $\theta_1+w$ solves $\Psi(t,\cdot\,)=0$ if and only if $w$ is a fixed point of $T_t$. The derivative of $T_t$ is $-\widehat G_{t_0}^{-1}[(t-t_0)\nabla^2\widehat L(\theta_1+w)+t_0\{\nabla^2\widehat L(\theta_1+w)-\nabla^2\widehat L(\theta_1)\}]$, whose operator norm is at most $(\delta A_2+\varepsilon A_3)/\lambda\leq1/2$. Moreover, $\|T_t(0)\|_2\leq\delta A_1/\lambda\leq\varepsilon/2$. Hence $T_t$ maps the closed ball $\{\|w\|_2\leq\varepsilon\}$ into itself and is a contraction there, so it has a unique fixed point $w_t$ in this ball. The iterates $T_t(T_t(\cdots T_t(0)))$ are holomorphic in $t$ and converge uniformly to $w_t$, so $t\mapsto\theta_1+w_t$ is holomorphic on $\{|t-t_0|<\delta\}$. For real $t\in[0,1]$ in this disc, $\|\hat\theta_t-\theta_1\|_2\leq\delta\sup_s\|\hat\theta_s'\|_2\leq\delta A_1/\lambda\leq\varepsilon/2$, because $\hat\theta_s'=-\widehat G_s^{-1}\nabla\widehat L(\hat\theta_s)$. Since $\hat\theta_t-\theta_1$ is also a fixed point of $T_t$, uniqueness gives $w_t=\hat\theta_t-\theta_1$.

  \emph{Extension along $[0,1]$.} For $|t-t_0|<\delta$, let $\widehat G_t=t\nabla^2\widehat L(\theta_1+w_t)+\lambda I$. Then
  \[
    \widehat G_t-\widehat G_{t_0}=(t-t_0)\nabla^2\widehat L(\theta_1+w_t)+t_0\bigl\{\nabla^2\widehat L(\theta_1+w_t)-\nabla^2\widehat L(\theta_1)\bigr\}
  \]
  has operator norm at most $\delta A_2+\varepsilon A_3\leq\lambda/2$. Since $\|\widehat G_{t_0}^{-1}\|_{\mathrm{op}}\leq1/\lambda$, the matrix $\widehat G_t$ is invertible with $\|\widehat G_t^{-1}\|_{\mathrm{op}}\leq2/\lambda$. Hence $f_n(t)=-\nabla\mathcal E(\theta_1+w_t)^\top\widehat G_t^{-1}\nabla_\theta\ell(z,\theta_1+w_t)$ is holomorphic on the disc, and the bounds of the first paragraph give $|f_n(t)|\leq(4C_{\mathcal E}/\zeta)(2/\lambda)(4C(z)/\zeta)$. The extensions obtained from different points $t_0$ agree on the intersections of their discs, by the identity theorem, because each intersection is connected and contains a real interval on which both extensions equal $f_n$. They therefore define a holomorphic extension of $f_n$ to $N_\delta$.
\end{proof}

\begin{proof}[Proof of \Cref{prop:erm-quadrature}(ii)]
  The event $\Omega_n\cap\{\hat C\leq\bar C\}$ has probability tending to one by the law of large numbers. On this event, let $\delta$ be as in \Cref{lem:erm-path-analytic}, let $\beta=\sup\{|t'(s)|:s\in\mathbb C,\ |s|\leq2\}$ and let $\delta'=\min\{1,\delta/\beta\}$. If $s$ lies within distance $\delta'$ of a point $s_0\in[0,1]$, then $|t(s)-t(s_0)|\leq\beta|s-s_0|<\delta$, so $t(s)\in N_\delta$. Hence $F_n(s)=f_n(t(s))t'(s)$ is holomorphic on the set of points within distance $\delta'$ of $[0,1]$, where $|F_n|\leq M_z=32\beta C_{\mathcal E}C(z)/(\lambda\zeta^2)$. Choose $\eta>1$ so close to one that the region bounded by the ellipse with foci $0$ and $1$ whose semiaxis lengths sum to $\eta/2$ lies within distance $\delta'$ of $[0,1]$. \Cref{lem:gauss-legendre}(ii) gives
  \begin{equation}
    \bigl|\tilde\shd_{mn}^{\mathrm{PRM}}(z)-\hat\shd_n(z)\bigr|\leq\frac{32M_z}{15(1-\eta^{-2})\eta^{2m}}.
    \label{eq:erm-numerical-error-analytic}
  \end{equation}
  The number $\eta$ depends only on $\lambda$, $\zeta$, $\bar C$ and the scale parameter of \Cref{alg:erm}. If $m\geq c\log n$ with $c>1/(4\log\eta)$, then $n^{1/2}\eta^{-2m}\leq n^{1/2-2c\log\eta}\to0$, so the numerical error is $o_p(n^{-1/2})$.
\end{proof}

\paragraph{Sample points and coalitions.}
The bounds \eqref{eq:erm-numerical-error-smooth} and \eqref{eq:erm-numerical-error-analytic} are linear in $\Lambda_{\nu+2}(z)$ and $C(z)$, respectively, and the events on which they hold do not depend on $z$. Applying them at the sample points and averaging gives $n^{-1}\sum_{j=1}^n|\tilde\shd_{mn}^{\mathrm{PRM}}(z_j)-\hat\shd_n(z_j)|\lesssim\hat\Lambda_{\nu+2}m^{-\nu}$ under part~(i) and $\lesssim\hat C\eta^{-2m}$ under part~(ii). Hence, under the same conditions on $m$, the computed coalition values $\tilde\Phi(\mathcal S)$ of \Cref{app:coalition-computation} satisfy $\tilde\Phi(\mathcal S)-\hat\Phi_n(\mathcal S)=o_p(n^{-1/2})$ for every $\mathcal S\in\mathcal B$.

\subsection{Proof of \texorpdfstring{\Cref{prop:flow-discretization}}{Proposition 5}}
\label{app:numerical-flow}

Under the conditions of \Cref{thm:data-shapley-limit}, $\mathcal E$ is twice continuously differentiable and $\Lambda_3$ is integrable. As in \Cref{app:flow-game}, we take $b=0$, so that $\ell\geq0$; this changes neither the flow nor \Cref{alg:flow}, which uses only derivatives of $\ell$. Write $\Lambda=\Lambda_3$ and $\hat\Lambda=\hat\Lambda_3$, so that $\sup_\Theta\|\nabla^k\widehat L\|_{\mathrm{op}}\leq\hat\Lambda$ for $k\leq3$.

Let $\Theta$ and $r$ be as in \eqref{eq:flow-theta}, and fix $r_1$ with $T\int_{\Zsp}\ell(z,\theta_0)\,d\mathbb P(z)<r_1^2<r^2$. Let $\Omega_n$ be the event that $T\widehat L(\theta_0)<r_1^2$, which has probability tending to one by the law of large numbers. On $\Omega_n$, Step~1 of the proof of \Cref{prop:flow-vector-measure-game}, with $\mathbb P_n$ in place of $\mathbb P$, shows that the gradient flow $\hat\theta$ on $\widehat L$ from $\theta_0$ exists on $[0,T]$, and \eqref{eq:flow-energy} shows that it stays within distance $r_1$ of $\theta_0$. By \Cref{prop:flow-density} with $\mathbb P_n$ in place of $\mathbb P$, as in \Cref{sec:estimation},
\begin{equation*}
  \hat\shd_n(z)=\int_0^Tq(\tau)\,d\tau,
  \qquad
  q(\tau)=\frac1\tau\nabla\mathcal E\bigl(\hat\theta(\tau)\bigr)^\top\hat J_z(\tau),
\end{equation*}
where $\hat J_z$ solves \eqref{eq:flow-sensitivity} with $\bar\theta$ and $\bar H$ replaced by $\hat\theta$ and $\widehat H(\tau)=\nabla^2\widehat L(\hat\theta(\tau))$.

\emph{Bounds on the continuous paths.} The flow gives $\|\hat\theta'\|_2\leq\hat\Lambda$ and $\|\hat\theta''\|_2=\|\widehat H\hat\theta'\|_2\leq\hat\Lambda^2$. Gr\"onwall's inequality applied to \eqref{eq:flow-sensitivity} gives $\|\hat J_z(\tau)\|_2\leq\tau\Lambda(z)e^{\hat\Lambda T}$. Differentiating \eqref{eq:flow-sensitivity} gives $\hat J_z''=-\nabla^3\widehat L(\hat\theta)[\hat\theta',\hat J_z]-\widehat H\hat J_z'-\nabla_\theta^2\ell(z,\hat\theta)\hat\theta'$. Hence, for $0\leq\tau\leq T$,
\begin{equation}
  \|\hat J_z(\tau)\|_2\lesssim\Lambda(z)\tau,
  \qquad
  \|\hat J_z'(\tau)\|_2\lesssim\Lambda(z),
  \qquad
  \|\hat J_z''(\tau)\|_2\lesssim\Lambda(z).
  \label{eq:flow-path-bounds}
\end{equation}

\emph{Euler errors.} Let $\tilde J_{z,0}=0$ and $\tilde J_{z,k+1}=\{I-h\nabla^2\widehat L(\tilde\theta_k)\}\tilde J_{z,k}-h\nabla_\theta\ell(z,\tilde\theta_k)$ be the discretized sensitivities of \Cref{alg:flow}, and let $e_k=\tilde\theta_k-\hat\theta(\tau_k)$. Suppose that $\tilde\theta_0,\ldots,\tilde\theta_{k-1}$ lie in $\Theta$. For $i<k$, let $A_i=-\int_0^1\nabla^2\widehat L(\hat\theta(\tau_i)+ue_i)\,du$ and $b_i=-\nabla\widehat L(\hat\theta(\tau_i))-A_i\hat\theta(\tau_i)$. Then \eqref{eq:gd-checkpoints} reads $\tilde\theta_{i+1}=\tilde\theta_i+h(A_i\tilde\theta_i+b_i)$, with $\|A_i\|_{\mathrm{op}}\leq\hat\Lambda$, $A_i\hat\theta(\tau_i)+b_i-\hat\theta'(\tau_i)=0$ and $\mathrm{osc}_h(\hat\theta')\leq\hat\Lambda^2h$. \Cref{lem:euler-recursion} gives $\|e_k\|_2\leq R_0\tau_kh/T$ with $R_0=e^{\hat\Lambda T}\hat\Lambda^2T$. On the event $\{R_0h<r-r_1\}$, whose probability tends to one as $h\to0$, induction on $k$ therefore shows that every $\tilde\theta_k$ lies in $\Theta$ and that
\begin{equation*}
  \|\tilde\theta_k-\hat\theta(\tau_k)\|_2\leq R_0\tau_kh/T\lesssim\tau_kh,
  \qquad0\leq k\leq N.
\end{equation*}
Next, apply \Cref{lem:euler-recursion} to $y=\hat J_z$ with $A_i=-\nabla^2\widehat L(\tilde\theta_i)$ and $b_i=-\nabla_\theta\ell(z,\tilde\theta_i)$. By \eqref{eq:flow-path-bounds},
\begin{equation*}
  \|A_i\hat J_z(\tau_i)+b_i-\hat J_z'(\tau_i)\|_2
  \leq\hat\Lambda\|e_i\|_2\|\hat J_z(\tau_i)\|_2+\Lambda(z)\|e_i\|_2
  \lesssim\Lambda(z)h,
\end{equation*}
and $\mathrm{osc}_h(\hat J_z')\leq h\sup_\tau\|\hat J_z''(\tau)\|_2\lesssim\Lambda(z)h$. Hence $\|\tilde J_{z,k}-\hat J_z(\tau_k)\|_2\lesssim\Lambda(z)\tau_kh$, and in particular $\|\tilde J_{z,k}\|_2\lesssim\Lambda(z)\tau_k$.

\emph{Quadrature error.} Since $1/k=h/\tau_k$, \eqref{eq:flow-sum} gives $\tilde\shd_{hn}^{\mathrm{GF}}(z)-\hat\shd_n(z)=D_1+D_2$, where
\begin{align*}
  D_1&=\sum_{k=1}^N\frac h{\tau_k}\Bigl\{\nabla\mathcal E(\tilde\theta_k)^\top\tilde J_{z,k}-\nabla\mathcal E\bigl(\hat\theta(\tau_k)\bigr)^\top\hat J_z(\tau_k)\Bigr\},
  \qquad
  D_2=\sum_{k=1}^Nh\,q(\tau_k)-\int_0^Tq(\tau)\,d\tau.
\end{align*}
Since $\nabla\mathcal E$ is bounded and Lipschitz on $\Theta$, the brace in $D_1$ is at most a multiple of $\|e_k\|_2\|\tilde J_{z,k}\|_2+\|\tilde J_{z,k}-\hat J_z(\tau_k)\|_2\lesssim\Lambda(z)\tau_kh$, so $|D_1|\lesssim\Lambda(z)Nh^2=\Lambda(z)Th$. For $D_2$, note that $\hat J_z(0)=0$, so $q(\tau)=\nabla\mathcal E(\hat\theta(\tau))^\top\int_0^1\hat J_z'(u\tau)\,du$. By \eqref{eq:flow-path-bounds} and $\|\hat\theta'\|_2\leq\hat\Lambda$, the function $q$ is Lipschitz on $(0,T]$ with constant $\lesssim\Lambda(z)$. Hence $|D_2|\leq\sum_{k=1}^N\int_{\tau_{k-1}}^{\tau_k}|q(\tau_k)-q(\tau)|\,d\tau\lesssim\Lambda(z)Th$. Combining the two bounds,
\begin{equation}
  \bigl|\tilde\shd_{hn}^{\mathrm{GF}}(z)-\hat\shd_n(z)\bigr|\lesssim\Lambda(z)\,h
  \label{eq:flow-numerical-error}
\end{equation}
on an event whose probability tends to one. If $h=o(n^{-1/2})$, the numerical error is therefore $o_p(n^{-1/2})$, which proves \Cref{prop:flow-discretization}.

\paragraph{Sample points and coalitions.}
The bound \eqref{eq:flow-numerical-error} is linear in $\Lambda(z)$, and the events on which it holds do not depend on $z$. Averaging it over the sample points gives $n^{-1}\sum_{j=1}^n|\tilde\shd_{hn}^{\mathrm{GF}}(z_j)-\hat\shd_n(z_j)|\lesssim\hat\Lambda h$, so $\tilde\Phi(\mathcal S)-\hat\Phi_n(\mathcal S)=o_p(n^{-1/2})$ for every $\mathcal S\in\mathcal B$ whenever $h=o(n^{-1/2})$.

\section{Computational details}
\label{app:computation}

\subsection{Change of variable for penalized risk minimization}
\label{app:change-of-variable}

By \eqref{eq:erm-plug-in}, SHAPE for penalized risk minimization is the integral over $t\in[0,1]$ of
\begin{equation*}
  f_n(t)=-\nabla\mathcal E(\hat\theta_t)^\top\bigl(t\widehat H_t+\lambda I\bigr)^{-1}\nabla_\theta\ell(z,\hat\theta_t).
\end{equation*}
This integrand can be very steep near $t=0$, which makes plain Gauss--Legendre quadrature inefficient. To see this, let $\gamma_1(t)\geq\cdots\geq\gamma_d(t)$ be the eigenvalues of $\widehat H_t$, with orthonormal eigenvectors $u_1(t),\ldots,u_d(t)$. Then
\begin{equation*}
  f_n(t)=-\sum_{k=1}^d\frac{\{u_k(t)^\top\nabla\mathcal E(\hat\theta_t)\}\{u_k(t)^\top\nabla_\theta\ell(z,\hat\theta_t)\}}{t\gamma_k(t)+\lambda}.
\end{equation*}
If the numerators and the eigenvalues are treated as roughly constant in $t$, with $\gamma_k(t)\approx\gamma_k$, the $k$th term depends on $t$ only through the factor $1/(t\gamma_k+\lambda)$. This factor is of order $1/\lambda$ near $t=0$ and decays like $1/(t\gamma_k)$ once $t\gtrsim\lambda/\gamma_k$, so it changes rapidly near $t=0$ when $\gamma_k\gg\lambda$. Specifically,
\begin{equation*}
  \frac{d^r}{dt^r}\,\frac{1}{t\gamma_k+\lambda}=(-1)^r\,r!\,\Bigl(\frac{\gamma_k}{t\gamma_k+\lambda}\Bigr)^r\frac{1}{t\gamma_k+\lambda},
  \qquad r\geq1,
\end{equation*}
so the $r$th derivative is $r!\{\gamma_k/(t\gamma_k+\lambda)\}^r$ times the value of the factor. This multiple equals $r!(\gamma_k/\lambda)^r$ at $t=0$ but is at most $r!$ at $t=1$. When $\gamma_k\gg\lambda$, the factor is therefore much steeper near $t=0$ than near $t=1$, and the gap widens with the order $r$. This steepness affects both parts of \Cref{prop:erm-quadrature}, driving the number of nodes needed to integrate the $k$th term to a given accuracy to grow like $(\gamma_k/\lambda)^{1/2}$.

The substitution
\begin{equation}
  t(s)=c\bigl(e^{Bs}-1\bigr),
  \qquad
  B=\log(1+1/c),
  \qquad 0\leq s\leq1,
  \label{eq:log-substitution}
\end{equation}
maps $[0,1]$ onto itself and places the nodes $t(s_1),\ldots,t(s_m)$ geometrically close to $t=0$. Since $t'(s)=B\{t(s)+c\}$, SHAPE becomes the integral over $s\in[0,1]$ of
\begin{equation*}
  F_n(s)=f_n(t(s))\,t'(s)
  =-\sum_{k=1}^d\bigl\{u_k(t)^\top\nabla\mathcal E(\hat\theta_t)\bigr\}\bigl\{u_k(t)^\top\nabla_\theta\ell(z,\hat\theta_t)\bigr\}\frac{B(t+c)}{t\gamma_k(t)+\lambda}\bigg|_{t=t(s)}.
\end{equation*}
Under the same simplification as above, the $k$th term therefore carries the factor $B\{t(s)+c\}/\{t(s)\gamma_k+\lambda\}$ in place of $1/(t\gamma_k+\lambda)$. Its derivative is
\begin{equation*}
  \frac{d}{ds}\,\frac{B\{t(s)+c\}}{t(s)\gamma_k+\lambda}
  =\frac{B(\lambda-c\gamma_k)}{t(s)\gamma_k+\lambda}\cdot\frac{B\{t(s)+c\}}{t(s)\gamma_k+\lambda}.
\end{equation*}
If $\lambda/c\geq\gamma_k$, the first fraction on the right lies between $0$ and $B$. The factor therefore increases in $s$, and its derivative is at most $B$ times its value. Repeated differentiation shows that its $r$th derivative is at most a constant depending only on $r$ times $B^r$ times its value. The steepness is now governed by $B=\log(1+1/c)$ instead of $\gamma_k/\lambda$.

Because $s\mapsto t(s)$ is analytic, $F_n$ has as many derivatives as $f_n$ and is analytic near $[0,1]$ whenever $f_n$ is. \Cref{prop:erm-quadrature} therefore holds for every $c>0$, and the choice of $c$ affects only its constants.

\subsection{Backward recursion for gradient flow}
\label{app:flow-backward}

We derive \eqref{eq:flow-computed}--\eqref{eq:flow-backward} from \eqref{eq:flow-sum}. The sensitivities in \eqref{eq:flow-sum} satisfy
\begin{equation*}
  \tilde J_{z,0}=0,
  \qquad
  \tilde J_{z,k+1}=\bigl\{I-h\nabla^2\widehat L(\tilde\theta_k)\bigr\}\tilde J_{z,k}-h\nabla_\theta\ell(z,\tilde\theta_k),
  \qquad k=0,\ldots,N-1.
\end{equation*}
Fix $z$ and write $A_k=I-h\nabla^2\widehat L(\tilde\theta_k)$ and $b_k=-h\nabla_\theta\ell(z,\tilde\theta_k)$, so that $\tilde J_{z,k+1}=A_k\tilde J_{z,k}+b_k$. Unrolling this recursion from $\tilde J_{z,0}=0$ gives
\begin{equation*}
  \tilde J_{z,k}=\sum_{i=0}^{k-1}A_{k-1}A_{k-2}\cdots A_{i+1}b_i,
  \qquad k=1,\ldots,N,
\end{equation*}
where the product is the identity for $i=k-1$. Substituting this into \eqref{eq:flow-sum} and exchanging the order of summation over the pairs $0\leq i<k\leq N$ gives
\begin{align*}
  \tilde\shd_{hn}^{\mathrm{GF}}(z)
  &=\sum_{k=1}^N\sum_{i=0}^{k-1}\frac1k\nabla\mathcal E(\tilde\theta_k)^\top A_{k-1}\cdots A_{i+1}b_i\\
  &=\sum_{i=0}^{N-1}\Bigl\{\sum_{k=i+1}^N\frac1kA_{i+1}\cdots A_{k-1}\nabla\mathcal E(\tilde\theta_k)\Bigr\}^\top b_i\\
  &=\sum_{i=0}^{N-1}\xi_i^\top b_i,
\end{align*}
where the second equality uses the symmetry of each $A_k$, and
\begin{equation*}
  \xi_i=\sum_{k=i+1}^N\frac1kA_{i+1}A_{i+2}\cdots A_{k-1}\nabla\mathcal E(\tilde\theta_k),
  \qquad i=0,\ldots,N,
\end{equation*}
with the product equal to the identity for $k=i+1$, and $\xi_N=0$ because the sum is then empty. Since $b_i=-h\nabla_\theta\ell(z,\tilde\theta_i)$, the last display is \eqref{eq:flow-computed}. Separating the term $k=i+1$ from the sum defining $\xi_i$ gives
\begin{equation*}
  \xi_i
  =\frac1{i+1}\nabla\mathcal E(\tilde\theta_{i+1})+A_{i+1}\sum_{k=i+2}^N\frac1kA_{i+2}\cdots A_{k-1}\nabla\mathcal E(\tilde\theta_k)
  =A_{i+1}\xi_{i+1}+\frac1{i+1}\nabla\mathcal E(\tilde\theta_{i+1}),
\end{equation*}
which, together with $\xi_N=0$, is the recursion \eqref{eq:flow-backward}. The vectors $\xi_i$ do not depend on $z$, so a single backward pass serves all evaluation points.

\subsection{Coalition values and variance estimates}
\label{app:variance-computation}
\label{app:coalition-computation}

The computed value of a coalition is $\tilde\Phi(\mathcal S)=n^{-1}\sum_{j:\,z_j\in\mathcal S}\tilde\shd(z_j)$, where $\tilde\shd$ is the output of \Cref{alg:erm} or~\labelcref{alg:flow}. It requires no further computation, and its numerical error is the average of the numerical errors at the sample points in $\mathcal S$. The computed variance estimates are
\begin{equation*}
  \tilde\sigma^2(z)=\frac1n\sum_{j=1}^n\tilde\psi_z(z_j)^2,
  \qquad
  \tilde\sigma^2(\mathcal S)=\frac1n\sum_{j=1}^n\tilde\psi_{\mathcal S}(z_j)^2,
\end{equation*}
where $\tilde\psi_z$ and $\tilde\psi_{\mathcal S}$ are the computed versions of $\hat\psi_z$ and $\hat\psi_{\mathcal S}$ described below.

\subsubsection{Empirical influence functions as weight gradients}
\label{app:weight-gradient}

Replacing $\mathbb P$, $\boldsymbol\mu(\Zsp)$, $\shd^U$ and $\Phi^U$ in \eqref{eq:influence-function} by their empirical counterparts gives, for a target point $z$ and a coalition $\mathcal S$,
\begin{equation}
  \begin{aligned}
    \hat\psi_z(z_j)
    &=\int_0^1t\,D^2\rho\bigl(t\hat{\boldsymbol\mu}_n(\Zsp)\bigr)\bigl[g(z_j)-\hat{\boldsymbol\mu}_n(\Zsp),\,g(z)\bigr]\,dt,\\
    \hat\psi_{\mathcal S}(z_j)
    &=\mathbf 1_{\mathcal S}(z_j)\,\hat\shd_n(z_j)-\hat\Phi_n(\mathcal S)+\frac1n\sum_{i:\,z_i\in\mathcal S}\hat\psi_{z_i}(z_j).
  \end{aligned}
  \label{eq:empirical-influence}
\end{equation}
As noted after \eqref{eq:influence-function}, $\hat\psi_z(z_j)$ measures the change in SHAPE at $z$ when a small mass at $z_j$ is mixed into $\mathbb P_n$. To make this precise, give the sample points weights $w_1,\ldots,w_n$, so that the empirical embedding becomes $\hat{\boldsymbol\mu}_n(\Zsp)=\sum_{i=1}^nw_ig(z_i)$ and SHAPE becomes a function of the weights. SHAPE itself corresponds to $w_1=\cdots=w_n=1/n$, where all derivatives below are evaluated. Differentiating \eqref{eq:plug-in} with respect to $w_j$ under the integral gives
\begin{equation*}
  \frac{\partial\hat\shd_n(z)}{\partial w_j}
  =\int_0^1t\,D^2\rho\bigl(t\hat{\boldsymbol\mu}_n(\Zsp)\bigr)\bigl[g(z_j),\,g(z)\bigr]\,dt.
\end{equation*}
At equal weights, $\hat{\boldsymbol\mu}_n(\Zsp)=n^{-1}\sum_{i=1}^ng(z_i)$. Since $D^2\rho$ is linear in its first argument, the average of this derivative over $j$ is the integral with $g(z_j)$ replaced by $\hat{\boldsymbol\mu}_n(\Zsp)$. Subtracting it gives
\begin{equation}
  \hat\psi_z(z_j)=\frac{\partial\hat\shd_n(z)}{\partial w_j}-\frac1n\sum_{i=1}^n\frac{\partial\hat\shd_n(z)}{\partial w_i}.
  \label{eq:weight-gradient}
\end{equation}
The right-hand side is the derivative of SHAPE as the weights move from $(1/n,\ldots,1/n)$ toward the point mass at $z_j$, which is the mixing described above. The empirical influence function can therefore be computed by differentiating SHAPE, or the algorithm that computes it, with respect to the weights.

For a coalition, the last term of $\hat\psi_{\mathcal S}(z_j)$ in \eqref{eq:empirical-influence} is $n^{-1}\sum_{i:\,z_i\in\mathcal S}\hat\psi_{z_i}(z_j)$. Because $D^2\rho$ is linear in its second argument, this equals the right-hand side of \eqref{eq:weight-gradient} with $g(z)$ replaced by $\hat{\boldsymbol\mu}_n(\mathcal S)=n^{-1}\sum_{i:\,z_i\in\mathcal S}g(z_i)$. For both learning procedures, this replacement amounts to replacing $\ell(z,\cdot)$ by $\widehat L_{\mathcal S}(\theta)=n^{-1}\sum_{i:\,z_i\in\mathcal S}\ell(z_i,\theta)$. The formulas below are stated for a target point. For a coalition, they are applied with this replacement, and the result is added to $\mathbf 1_{\mathcal S}(z_j)\hat\shd_n(z_j)-\hat\Phi_n(\mathcal S)$.

\subsubsection{Penalized risk minimization}
\label{app:variance-erm}

\paragraph{Explicit form.}
With weights, $\hat\theta_t$ minimizes $t\sum_{i=1}^nw_i\ell(z_i,\theta)+\frac\lambda2\|\theta-\theta_0\|_2^2$. Implicit differentiation of its first-order condition shows that the derivative of the integrand in \eqref{eq:erm-plug-in} with respect to $w_j$ is
\begin{equation*}
  t\bigl\{u_{z,t}^\top\nabla_\theta\ell(z_j,\hat\theta_t)+\hat a_t^\top\nabla_\theta^2\ell(z_j,\hat\theta_t)\,v_{z,t}\bigr\},
\end{equation*}
where $v_{z,t}=\widehat G_t^{-1}\nabla_\theta\ell(z,\hat\theta_t)$ and $u_{z,t}=\widehat G_t^{-1}\{\nabla^2\mathcal E(\hat\theta_t)v_{z,t}+\nabla_\theta^2\ell(z,\hat\theta_t)\hat a_t-t\,\nabla^3\widehat L(\hat\theta_t)[\hat a_t,v_{z,t},\cdot\,]\}$. Centering as in \eqref{eq:weight-gradient} replaces $\nabla_\theta\ell(z_j,\cdot)$ and $\nabla_\theta^2\ell(z_j,\cdot)$ by their deviations from $\nabla\widehat L$ and $\nabla^2\widehat L$. Hence $\hat\psi_z(z')=\int_0^1\hat\Gamma_t(z,z')\,dt$, with
\begin{equation}
  \hat\Gamma_t(z,z')
  =t\Bigl\{u_{z,t}^\top\bigl(\nabla_\theta\ell(z',\hat\theta_t)-\nabla\widehat L(\hat\theta_t)\bigr)
  +\hat a_t^\top\bigl(\nabla_\theta^2\ell(z',\hat\theta_t)-\widehat H_t\bigr)v_{z,t}\Bigr\}.
  \label{eq:erm-gamma}
\end{equation}
Write $\hat\Gamma_t(\mathcal S,z')$ for $\hat\Gamma_t(z,z')$ with $\ell(z,\cdot)$ replaced by $\widehat L_{\mathcal S}$ in $v_{z,t}$ and $u_{z,t}$.

\paragraph{Numerical approximation.}
With the nodes $t_k$ and weights $\bar\omega_k$ of \Cref{alg:erm}, the computed influence functions are
\begin{equation*}
  \tilde\psi_z(z_j)=\sum_{k=1}^m\bar\omega_k\,\hat\Gamma_{t_k}(z,z_j),
  \qquad
  \tilde\psi_{\mathcal S}(z_j)=\mathbf 1_{\mathcal S}(z_j)\,\tilde\shd(z_j)-\tilde\Phi(\mathcal S)+\sum_{k=1}^m\bar\omega_k\,\hat\Gamma_{t_k}(\mathcal S,z_j).
\end{equation*}
For each target, this reuses the $m$ fits of \Cref{alg:erm} and adds, at each node, two linear solves for $v_{z,t_k}$ and $u_{z,t_k}$, a third-order directional derivative of $\widehat L$ and two forward-mode passes over the data.

\subsubsection{Gradient flow}
\label{app:variance-flow}

\paragraph{Explicit form.}
With weights, the empirical risk is $\widehat L=\sum_{i=1}^nw_i\ell(z_i,\cdot)$, and the flow $\hat\theta$ and the sensitivities $\hat J_z$ depend on $w$. Differentiating the flow equation with respect to $w_j$ gives $\partial\hat\theta(\tau)/\partial w_j=\hat J_{z_j}(\tau)$. Differentiating the sensitivity equation gives $\partial\hat J_z(\tau)/\partial w_j=\hat K_{z,z_j}(\tau)$, where the second-order sensitivity $\hat K_{z,z'}$ solves $\hat K_{z,z'}(0)=0$ and
\begin{equation*}
  \begin{aligned}
    \frac{d\hat K_{z,z'}(\tau)}{d\tau}
    ={}&-\nabla^2\widehat L\bigl(\hat\theta(\tau)\bigr)\hat K_{z,z'}(\tau)
    -\nabla^3\widehat L\bigl(\hat\theta(\tau)\bigr)\bigl[\hat J_{z'}(\tau),\hat J_z(\tau),\cdot\,\bigr]\\
    &-\nabla_\theta^2\ell\bigl(z',\hat\theta(\tau)\bigr)\hat J_z(\tau)
    -\nabla_\theta^2\ell\bigl(z,\hat\theta(\tau)\bigr)\hat J_{z'}(\tau).
  \end{aligned}
\end{equation*}
Differentiating the expression for $\hat\shd_n(z)$ in \Cref{sec:estimation} then gives
\begin{equation}
  \frac{\partial\hat\shd_n(z)}{\partial w_j}
  =\int_0^T\frac1\tau\Bigl\{\hat J_{z_j}(\tau)^\top\nabla^2\mathcal E\bigl(\hat\theta(\tau)\bigr)\hat J_z(\tau)+\nabla\mathcal E\bigl(\hat\theta(\tau)\bigr)^\top\hat K_{z,z_j}(\tau)\Bigr\}\,d\tau,
  \label{eq:flow-gamma}
\end{equation}
and $\hat\psi_z(z_j)$ follows by centering. Both $\hat K_{z,z'}$ and the integrand are symmetric in $z$ and $z'$. For a coalition, $\hat J_z$ and $\hat K_{z,z'}$ are computed with $\ell(z,\cdot)$ replaced by $\widehat L_{\mathcal S}$.

\paragraph{Numerical approximation.}
\Cref{alg:flow} discretizes these quantities in the same way as SHAPE. Differentiating \eqref{eq:gd-checkpoints} and the sensitivity recursion with respect to $w_j$ gives $\partial\tilde\theta_k/\partial w_j=\tilde J_{z_j,k}$ and $\partial\tilde J_{z,k}/\partial w_j=\tilde K_{z,z_j,k}$. Here $\tilde K_{z,z',0}=0$ and
\begin{equation*}
  \begin{aligned}
    \tilde K_{z,z',k+1}
    ={}&\bigl\{I-h\nabla^2\widehat L(\tilde\theta_k)\bigr\}\tilde K_{z,z',k}\\
    &-h\bigl\{\nabla^3\widehat L(\tilde\theta_k)[\tilde J_{z',k},\tilde J_{z,k},\cdot\,]+\nabla_\theta^2\ell(z',\tilde\theta_k)\tilde J_{z,k}+\nabla_\theta^2\ell(z,\tilde\theta_k)\tilde J_{z',k}\bigr\}.
  \end{aligned}
\end{equation*}
Hence
\begin{equation*}
  \frac{\partial\tilde\shd(z)}{\partial w_j}
  =\sum_{k=1}^N\frac1k\Bigl\{\tilde J_{z_j,k}^\top\nabla^2\mathcal E(\tilde\theta_k)\tilde J_{z,k}+\nabla\mathcal E(\tilde\theta_k)^\top\tilde K_{z,z_j,k}\Bigr\},
\end{equation*}
which is the discretization of \eqref{eq:flow-gamma} by the Euler scheme and the right-endpoint rule of \eqref{eq:flow-sum}.

The recursion for $\tilde K_{z,z_j,k}$ depends on $z_j$, so evaluating this derivative at all sample points in this form requires $n$ recursions. A backward form removes this dependence. Fix $z$, let $A_k=I-h\nabla^2\widehat L(\tilde\theta_k)$ as in \Cref{app:flow-backward}, and write
\begin{gather*}
  b_{j,k}=-h\nabla_\theta\ell(z_j,\tilde\theta_k),
  \qquad
  d_{j,k}=-h\nabla_\theta^2\ell(z_j,\tilde\theta_k)\tilde J_{z,k},\\
  M_k=-h\bigl\{\nabla^3\widehat L(\tilde\theta_k)[\tilde J_{z,k},\cdot,\cdot\,]+\nabla_\theta^2\ell(z,\tilde\theta_k)\bigr\},
\end{gather*}
where $M_k$ is a symmetric matrix. The two recursions then read
\begin{equation*}
  \tilde J_{z_j,k+1}=A_k\tilde J_{z_j,k}+b_{j,k},
  \qquad
  \tilde K_{z,z_j,k+1}=A_k\tilde K_{z,z_j,k}+M_k\tilde J_{z_j,k}+d_{j,k},
\end{equation*}
both starting from zero. Let $\xi_k$ be the vectors of \eqref{eq:flow-backward}, and define $\zeta_N=0$ and
\begin{equation*}
  \zeta_k=A_{k+1}\zeta_{k+1}+r_{k+1},
  \qquad
  r_k=\frac1k\nabla^2\mathcal E(\tilde\theta_k)\tilde J_{z,k}+M_k\xi_k,
  \qquad k=N-1,\ldots,0.
\end{equation*}
Then
\begin{align*}
  \frac{\partial\tilde\shd(z)}{\partial w_j}
  &=\sum_{k=1}^N\frac1k\Bigl\{\tilde J_{z_j,k}^\top\nabla^2\mathcal E(\tilde\theta_k)\tilde J_{z,k}+\nabla\mathcal E(\tilde\theta_k)^\top\tilde K_{z,z_j,k}\Bigr\}\\
  &=\sum_{k=1}^N\frac1k\tilde J_{z_j,k}^\top\nabla^2\mathcal E(\tilde\theta_k)\tilde J_{z,k}+\sum_{k=0}^{N-1}\xi_k^\top\bigl(M_k\tilde J_{z_j,k}+d_{j,k}\bigr)\\
  &=\sum_{k=1}^Nr_k^\top\tilde J_{z_j,k}+\sum_{k=0}^{N-1}\xi_k^\top d_{j,k}\\
  &=\sum_{k=0}^{N-1}\bigl(\zeta_k^\top b_{j,k}+\xi_k^\top d_{j,k}\bigr).
\end{align*}
The second equality unrolls the recursion for $\tilde K_{z,z_j,k}$ exactly as in \Cref{app:flow-backward}, with $M_k\tilde J_{z_j,k}+d_{j,k}$ in place of $b_k$. The third uses $\tilde J_{z_j,0}=0$, $\xi_N=0$ and the symmetry of $M_k$ and $\nabla^2\mathcal E$. The fourth unrolls the recursion for $\tilde J_{z_j,k}$ in the same way, with $r_k$ in place of $k^{-1}\nabla\mathcal E(\tilde\theta_k)$. Hence
\begin{equation*}
  \frac{\partial\tilde\shd(z)}{\partial w_j}
  =-h\sum_{k=0}^{N-1}\Bigl\{\zeta_k^\top\nabla_\theta\ell(z_j,\tilde\theta_k)+\xi_k^\top\nabla_\theta^2\ell(z_j,\tilde\theta_k)\tilde J_{z,k}\Bigr\},
\end{equation*}
in which $z_j$ enters only through the gradient and Hessian of its loss at the checkpoints. For each target, the computation requires one forward recursion for $\tilde J_{z,k}$, one backward recursion for $\zeta_k$, which reuses the vectors $\xi_k$ of \Cref{alg:flow}, and at each checkpoint one forward-mode pass over the data. Reverse-mode differentiation of $\tilde\shd(z)$ with respect to $w_1,\ldots,w_n$ performs the same computation automatically. The computed influence function $\tilde\psi_z(z_j)$ is the centered derivative. For a coalition, $\ell(z,\cdot)$ is replaced by $\widehat L_{\mathcal S}$ in $\tilde J_{z,k}$ and $M_k$, and $\mathbf 1_{\mathcal S}(z_j)\tilde\shd(z_j)-\tilde\Phi(\mathcal S)$ is added, as in \eqref{eq:empirical-influence}. The term $\nabla^3\widehat L$ in $M_k$ requires third derivatives of the loss.

\subsubsection{Upweighting}
\label{app:upweighting}

\paragraph{Explicit form.}
For any vector measure game, the derivatives in \eqref{eq:weight-gradient} can also be obtained from SHAPE itself, without second derivatives of $\rho$ or third derivatives of the loss. Let $\hat\shd_n^{(z,\varepsilon)}$ denote SHAPE computed with $\hat{\boldsymbol\mu}_n(\Zsp)$ replaced by $\hat{\boldsymbol\mu}_n(\Zsp)+\varepsilon g(z)$, that is, with an additional weight $\varepsilon$ on $z$. By the symmetry of $D^2\rho$,
\begin{equation*}
  \frac{d}{d\varepsilon}\hat\shd_n^{(z,\varepsilon)}(z_j)\Big|_{\varepsilon=0}
  =\int_0^1t\,D^2\rho\bigl(t\hat{\boldsymbol\mu}_n(\Zsp)\bigr)\bigl[g(z),g(z_j)\bigr]\,dt
  =\frac{\partial\hat\shd_n(z)}{\partial w_j},
\end{equation*}
so a single derivative in $\varepsilon$, evaluated at all sample points, gives the derivatives for all $j$. Likewise, multiplying the weights of the sample points in $\mathcal S$ by $1+\varepsilon$ adds $\varepsilon\hat{\boldsymbol\mu}_n(\mathcal S)$ to $\hat{\boldsymbol\mu}_n(\Zsp)$. The derivative of SHAPE at $z_j$ then gives the sum $n^{-1}\sum_{i:\,z_i\in\mathcal S}\partial\hat\shd_n(z_i)/\partial w_j$.

\paragraph{Numerical approximation.}
A central difference in $\varepsilon$ approximates either derivative from two additional computations of SHAPE, with an error of order $\varepsilon^2$. For gradient flow, each computation is one training run of \Cref{alg:flow}, and \Cref{sec:application} uses this approach for coalitions.

\section{Details on Simulation Study}
\label{app:simulations}
\label{app:sim-truth}

This appendix gives the explicit form of the population Shapley density of the two games in \Cref{sec:simulations}, which serves as the ground truth in the simulation study. Write the eigendecomposition of the signal covariance as $\mSigma_s=\sum_{j=1}^dv_j\vq_j\vq_j^\top$. Here $\vq_1,\ldots,\vq_d$ are orthonormal, $v_j$ are the signal variances of \Cref{sec:simulations}, and $v_j=0$ in the noise directions. Then $\mSigma=\sum_j\eta_j\vq_j\vq_j^\top$ with $\eta_j=v_j+\sigma_e^2$.

We view $\boldsymbol\Theta$ as a symmetric matrix with the Frobenius inner product, as in the ridge penalty of \Cref{sec:simulations}. For the Gaussian loss, $\nabla_{\boldsymbol\Theta}\ell(\vx,\boldsymbol\Theta)=\frac12(\vx\vx^\top-\boldsymbol\Theta^{-1})$. Since the second moment $t\mSigma$ of $t\mathbb P$ has the eigenvectors $\vq_j$, so do all fits along $\{t\mathbb P:0\leq t\leq1\}$. At a matrix $\boldsymbol\Theta=\sum_j\theta_j\vq_j\vq_j^\top$, the Hessian of the risk on $t\mathbb P$ maps $\vq_j\vq_j^\top$ to $\{t/(2\theta_j^2)\}\vq_j\vq_j^\top$, because the derivative of $\boldsymbol\Theta^{-1}$ in the direction $\vq_j\vq_j^\top$ is $-\theta_j^{-2}\vq_j\vq_j^\top$. The utility of \Cref{sec:simulations} is $\mathcal E(\boldsymbol\Theta)=-\sigma_e^4\operatorname{tr}(\boldsymbol\Theta\mSigma_s\boldsymbol\Theta)-\sigma_e^2\|\mI_d-\sigma_e^2\boldsymbol\Theta\|_F^2$, and its gradient at such a $\boldsymbol\Theta$ is $2\sigma_e^4\sum_j(1-\eta_j\theta_j)\vq_j\vq_j^\top$. Only the components along $\vq_j\vq_j^\top$ therefore enter the Shapley density.

\paragraph{Penalized risk minimization.}
By \eqref{eq:erm-first-order}, the fit on $t\mathbb P$ is $\boldsymbol\Theta_t=\sum_j\theta_j(t)\vq_j\vq_j^\top$, where $\theta_j(t)$ is the positive root of $2\lambda\theta^2+(t\eta_j-2\lambda\sigma_e^{-2})\theta-t=0$. Substituting into \Cref{prop:erm-density} gives
\begin{equation*}
  \shd^U(\vx)
  =\sum_{j=1}^d\int_0^1\frac{2\sigma_e^4\theta_j(t)^2\{\eta_j\theta_j(t)-1\}}{t+2\lambda\theta_j(t)^2}\Bigl\{(\vq_j^\top\vx)^2-\frac1{\theta_j(t)}\Bigr\}\,dt.
\end{equation*}

\paragraph{Gradient flow.}
By \eqref{eq:coalition-gradient-flow}, the flow on $\mathbb P$ is $\bar{\boldsymbol\Theta}(\tau)=\sum_j\bar\theta_j(\tau)\vq_j\vq_j^\top$, where $d\bar\theta_j/d\tau=(1-\eta_j\bar\theta_j)/(2\bar\theta_j)$ and $\bar\theta_j(0)=\sigma_e^{-2}$. In \Cref{prop:flow-density}, the component of the sensitivity $J_{\vx}(\tau)$ along $\vq_j\vq_j^\top$ is $\beta_j(\tau)(\vq_j^\top\vx)^2-\gamma_j(\tau)$, where $\beta_j(0)=\gamma_j(0)=0$ and
\begin{equation*}
  \frac{d\beta_j}{d\tau}=-\frac{\beta_j}{2\bar\theta_j^2}-\frac12,
  \qquad
  \frac{d\gamma_j}{d\tau}=-\frac{\gamma_j}{2\bar\theta_j^2}-\frac1{2\bar\theta_j}.
\end{equation*}
Hence
\begin{equation*}
  \shd^U(\vx)
  =\sum_{j=1}^d\int_0^T\frac{2\sigma_e^4\{1-\eta_j\bar\theta_j(\tau)\}}{\tau}\bigl\{\beta_j(\tau)(\vq_j^\top\vx)^2-\gamma_j(\tau)\bigr\}\,d\tau.
\end{equation*}

For PRM, $\theta_j(t)$ is explicit. For gradient flow, we solve the equations for $\bar\theta_j$, $\beta_j$ and $\gamma_j$ by an adaptive Runge--Kutta method of order 8. All integrals are evaluated by adaptive Gauss--Kronrod quadrature, and all relative tolerances are $10^{-12}$.

\section{Details of the Music Application}
\label{app:maestro}

\subsection{Data and pretraining}
\label{app:maestro-setup}

The held-out sets consist of up to 8 excerpts from each validation and test composition of Bach, Beethoven and Chopin that does not occur in the training split. The held-out and training sets therefore share no composition, and the pretraining pool shares no composer with either. The body of the network is pretrained by Adam with learning rate $10^{-4}$ and batch size 48 until the log-likelihood on a validation part of the pretraining pool has not improved for three epochs, and is then frozen.

\subsection{Standard errors and confidence intervals}
\label{app:maestro-inference}

The training excerpts are sampled in two stages, compositions first and then 48 excerpts from each, so excerpts of the same composition are dependent. We keep the excerpts as the players and the estimates of \Cref{sec:application} unchanged, and adjust their standard errors for clustering by composition. Let $z_{w1},\ldots,z_{w48}$ be the excerpts of composition $w$, let $n_{\mathrm c}=94$ be the number of compositions, and write $\bar f(w)=\frac1{48}\sum_{k=1}^{48}f(z_{wk})$ for the composition average of a function $f$. Every sample average then satisfies $n^{-1}\sum_{j=1}^nf(z_j)=n_{\mathrm c}^{-1}\sum_w\bar f(w)$. The composition averages are independent and identically distributed across compositions, with mean $\int f\,d\mathbb P$. The proof of \Cref{thm:plug-in} uses independence only through such sample averages, so it applies with the $n_{\mathrm c}$ compositions as independent units and gives
\begin{equation*}
  \hat\Phi_n(\mathcal S)-\Phi^U(\mathcal S)=\frac1{n_{\mathrm c}}\sum_w\bar\psi_{\mathcal S}(w)+o_p\bigl(n_{\mathrm c}^{-1/2}\bigr).
\end{equation*}
The asymptotic variance is therefore that of $\bar\psi_{\mathcal S}(w)$, which includes the covariances between excerpts of the same composition. The clustered standard error is
\begin{equation*}
  \widehat{\mathrm{se}}\bigl(\hat\Phi_n(\mathcal S)\bigr)=\frac1{n_{\mathrm c}}\Bigl\{\sum_w\bar{\hat\psi}_{\mathcal S}(w)^2\Bigr\}^{1/2},
\end{equation*}
in place of $n^{-1}\{\sum_j\hat\psi_{\mathcal S}(z_j)^2\}^{1/2}$, which treats the excerpts as independent.

The influence functions $\hat\psi_{\mathcal S}$ of the six group values are computed by the upweighting route of \Cref{app:upweighting}. For each group, this is a central difference between two runs of \Cref{alg:flow} in which the weights of the group's excerpts are multiplied by $1+0.05$ and $1-0.05$. This avoids the third derivatives of the loss that the exact route of \Cref{app:variance-flow} requires.

The relative value $\hat r_n(\mathcal S)=\hat\Phi_n(\mathcal S)/\{\mathbb P_n(\mathcal S)\hat\Phi_n(\Zsp)\}$ is a smooth function of three estimates, $\hat\Phi_n(\mathcal S)$, $\mathbb P_n(\mathcal S)$ and $\hat\Phi_n(\Zsp)$. Their influence functions are $\hat\psi_{\mathcal S}$, $\mathbf 1_{\mathcal S}-\mathbb P_n(\mathcal S)$ and $\hat\psi_{\Zsp}=\sum_{\mathcal S'}\hat\psi_{\mathcal S'}$, where the sum runs over the six groups, which partition the sample. The delta method combines them with the partial derivatives of $\hat r_n(\mathcal S)$ as coefficients:
\begin{equation*}
  \hat\psi_{r,\mathcal S}
  =\frac{\hat\psi_{\mathcal S}}{\mathbb P_n(\mathcal S)\,\hat\Phi_n(\Zsp)}
  -\frac{\hat r_n(\mathcal S)\{\mathbf 1_{\mathcal S}-\mathbb P_n(\mathcal S)\}}{\mathbb P_n(\mathcal S)}
  -\frac{\hat r_n(\mathcal S)\,\hat\psi_{\Zsp}}{\hat\Phi_n(\Zsp)}.
\end{equation*}
The last term accounts for the uncertainty of the normalization $\hat\Phi_n(\Zsp)$. The standard error of $\hat r_n(\mathcal S)$ is computed from the composition averages of $\hat\psi_{r,\mathcal S}$, as above. The confidence intervals and $p$-values in \Cref{sec:application} are Wald intervals at level $0.95$ and two-sided normal tests of $r(\mathcal S)=1$, each for one group and one held-out set.

\subsection{Musical similarity}
\label{app:maestro-results}

\begin{table}[t]
  \centering
  \caption{Jensen--Shannon divergence ($\times10^{3}$) between the event frequencies of each group and those of each held-out set, and the Spearman rank correlation across the six groups between minus the divergence and the relative value $\hat r_n(\mathcal S)$.}
  \label{tab:app-maestro-similarity}
  \small
  \begin{tabular}{lrrr}
\toprule
 & \multicolumn{3}{c}{Held-out set} \\ \cmidrule(lr){2-4}
Group & Bach & Beethoven & Chopin \\
\midrule
Bach & $18.5$ & $27.2$ & $41.8$ \\
Beethoven & $45.9$ & $7.8$ & $16.3$ \\
Chopin & $47.3$ & $17.7$ & $12.4$ \\
Liszt & $81.1$ & $40.8$ & $34.8$ \\
Schubert & $40.5$ & $12.1$ & $13.5$ \\
Schumann & $45.2$ & $11.0$ & $12.2$ \\
\midrule
Spearman correlation & $0.83$ & $0.60$ & $0.77$ \\
\bottomrule
\end{tabular}

\end{table}

To check whether the relative values reflect musical similarity, we compare each group with each held-out set by a measure that does not involve SHAPE. For a set of excerpts, let $f$ be the vector of relative frequencies of the 388 events over all its excerpts, with $1/2$ added to every count. \Cref{tab:app-maestro-similarity} reports the Jensen--Shannon divergence \citep{lin1991divergence} between the vectors $f$ of each group and of each held-out set, together with the Spearman rank correlation across the six groups between minus this divergence and the relative value. The correlations are $0.83$, $0.60$ and $0.77$ for held-out Bach, Beethoven and Chopin. Liszt, whose excerpts are the least similar to held-out Bach and Beethoven, also has the lowest relative value for these two sets. With six groups, these correlations are imprecise, and event frequencies ignore musical structure such as harmony and counterpoint, so we use them only as a rough check.

\spacingset{1.0}
\renewcommand{\refname}{References for the Appendix}
\makeatletter\@startbibunitorrelax\makeatother

\end{bibunit}

\end{document}